%% file: main.tex
\AddToHook{package/cleveref/before}{\RequirePackage{amsthm}}
\documentclass[numbers]{mhug}

\input{custom_commands}
\usepackage{setspace}
\usepackage{placeins}
\title{Don't Care About Encoders: Encoder-Agnostic Class-Incremental Cross-Modal Retrieval}

\author[1,2]{Andrei Radu}
\author[1]{Niccolò Biondi}
\author[2]{Ana Neacșu Nicolae}
\author[1]{Nicu Sebe}
\affiliation[1]{University of Trento, Italy}
\affiliation[2]{The National University of Science and Technology Politehnica Bucharest, Romania}

\reporttype{Accepted to ICLR 2027}
\date{}
\metadata[Contact]{\email{andrei\_radu.danila@upb.ro}}
\metadata[Code]{\url{https://github.com/andrei-radu/dcae}}
\metadata[Webpage]{\url{https://github.com/andrei-radu/dcae}}

\input{content/chapters/0_abstract}

\begin{document}
\maketitle

\input{content/chapters/1_intro_v2}
\input{content/chapters/2_works_v3}
\input{content/chapters/3_method_v5}
\input{content/chapters/4_implementation_v2}
\input{content/chapters/6_conclusions}

\bibliographystyle{plainnat}
\bibliography{cites}

\beginappendix
\crefalias{section}{appendix}
\crefalias{subsection}{appendix}
\AddToHook{cmd/section/before}{\FloatBarrier}
\input{content/chapters/999_appendix}

\end{document}

%% file: custom_commands.tex
\usepackage{subcaption}
\usepackage{multirow}
\usepackage{pifont}
\usepackage{bm}
\usepackage{array}
\usepackage{algorithm}
\usepackage{listings}

\definecolor{dcaeBlue}{HTML}{245580}
\definecolor{dcaeTeal}{HTML}{28756A}
\definecolor{dcaeInk}{HTML}{252B33}
\definecolor{dcaeBackground}{HTML}{F5F8FA}
\definecolor{dcaeBorder}{HTML}{D8E1E8}

\lstdefinestyle{dcaepseudo}{
    language=Python,
    basicstyle=\ttfamily\scriptsize\color{dcaeInk},
    commentstyle=\color{dcaeTeal}\itshape,
    keywordstyle=\color{dcaeBlue}\bfseries,
    backgroundcolor=\color{dcaeBackground},
    rulecolor=\color{dcaeBorder},
    frame=single,
    framerule=0.3pt,
    framesep=5pt,
    columns=fullflexible,
    keepspaces=true,
    showstringspaces=false,
    breaklines=true,
    aboveskip=0pt,
    belowskip=0pt
}

\definecolor{WineRed}{rgb}{0.5, 0.0, 0.13}
\definecolor{ForestGreen}{RGB}{34,139,34}
\newcommand{\cmark}{\textcolor{ForestGreen}{\ding{51}}}
\newcommand{\xmark}{\textcolor{WineRed}{\ding{55}}}

\newtheorem{definition}{Definition}[section]
\newtheorem{proposition}{Proposition}[section]

%% file: content/chapters/0_abstract.tex
\abstract{%
Real-world retrieval systems must continuously evolve to incorporate new semantic classes and upgraded backbone architectures while maintaining retrieval across modalities.
However, existing class-incremental learning (CIL) methods often assume fixed encoder architectures, while backward-compatible training typically focuses on unimodal scenarios.
To address this challenge, we propose \textit{Don't Care About Encoders} (DCAE), an encoder-agnostic framework designed for class-incremental cross-modal retrieval.
DCAE uses lightweight residual adapters on top of frozen backbone encoders to map feature vectors into a shared normalized representation space.
To promote geometric stability across modalities and encoder versions, we anchor representations to fixed class prototypes with simplex equiangular tight frame (ETF) geometry.
Our method further encourages preservation of backbone relationships through a relational matching loss and mitigates catastrophic forgetting via supervised contrastive distillation and replay.
Experimental results on audio-visual retrieval tasks demonstrate that DCAE outperforms the evaluated baselines in final retrieval accuracy, while compatibility matrices assess retrieval against old gallery embeddings without re-encoding the corresponding items.
}

%% file: content/chapters/1_intro_v2.tex
\section{Introduction}
\label{sec:intro}

A deployed retrieval system needs to improve without discarding what it has already indexed. As new semantic classes arrive, it should learn to retrieve them while retaining knowledge of earlier ones. This represents a central challenge of class-incremental learning
\citep{de2021continual,wang2025integrating}. Over time, stronger pretrained encoders become available, making encoder replacement a natural step toward improving representation quality. 
However, their new embeddings have to remain comparable with the ones already stored.
Adopting a new encoder can require re-encoding the accumulated archive, a cost that grows with gallery size and requires access to the original content. Backward-compatible representation learning addresses this issue by making updated queries directly comparable with previous gallery embeddings \citep{shen2021backward,biondi2023cores}.

Cross-modal retrieval makes this transition even more demanding. Modality encoders can originate from different pretrained models and improve at different rates, motivating replacements at different stages. An upgraded audio encoder, for example, should retrieve visual items indexed before the upgrade, while the system continues learning new classes. Retaining class discrimination is insufficient since representations can remain discriminative while changing their coordinates (\eg, by rotating). Likewise, alignment between the current modality encoders does not ensure compatibility with earlier galleries. Continual adaptation therefore has to preserve both previously acquired knowledge and the comparability of representations across modalities and model versions.

Existing approaches address different aspects of this evolving
retrieval problem. Continual cross-modal retrieval studies forgetting and changes in multimodal embedding spaces \citep{wang2021continual}; compatible lifelong learning and stationarity-based methods preserve {compatibility with earlier representations} during sequential updates \citep{biondi2023cl2r}, including encoder replacements \citep{biondi2024stationary,biondi2026stationary}; cross-modal backward-compatible training studies upgrades between vision-language models \citep{jang2025cross}. We address \emph{class-incremental cross-modal retrieval with encoder replacements}, where heterogeneous modality branches can adopt different pretrained encoders throughout a supervised learning sequence. The objective is to incorporate new classes and exploit improved encoders while retaining cross-modal retrieval against galleries produced by earlier system versions.

\begin{figure}[tbp]
    \centering
    \includegraphics[width=\linewidth]
        {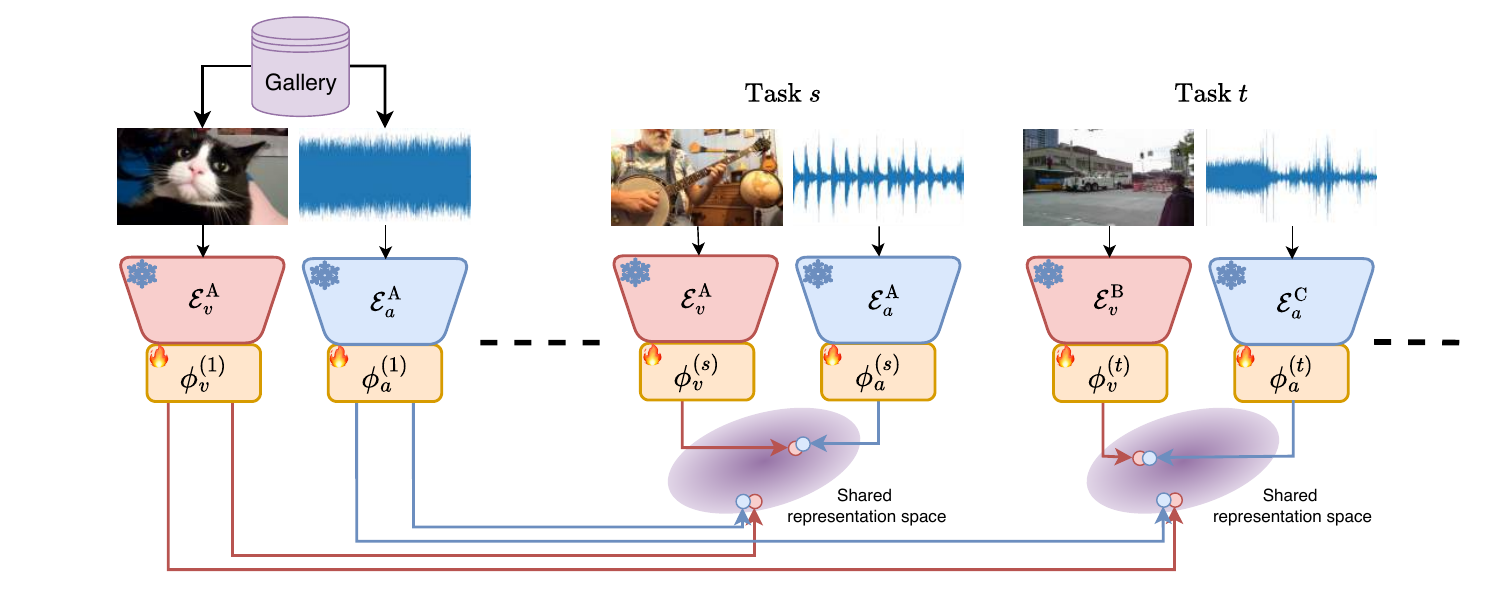}
    \caption{DCAE supports cross-modal retrieval across class
    increments and encoder replacements. Adapters over frozen
    backbones map modality-specific features into a shared representation space
    with fixed class prototypes. Updated queries are compared
    with gallery embeddings computed by earlier system versions,
    without re-encoding those gallery items.}
    \label{fig:teaser}
\end{figure}

We introduce \emph{Don't Care About Encoders} (DCAE), which organizes class-incremental cross-modal retrieval around a persistent geometric reference shared across modalities and encoder versions, as {shown} in \cref{fig:teaser}. DCAE fixes a set of class prototypes with Simplex-ETF geometry \citep{yang2022inducing,biondi2023cores} and learns lightweight adapters that map frozen backbone features into a shared representation space. The backbones can change, while the class reference used to train their adapters remains fixed. An encoder replacement therefore changes the mapping into the representation space without redefining its class anchors or re-encoding historical gallery items. This design separates the evolution of the feature extractors from the reference used to maintain cross-modal compatibility throughout the learning sequence.

The central challenge is to align heterogeneous representations with this reference while retaining the useful structure of each backbone and the knowledge acquired in earlier tasks.
Our geometric analysis establishes {sufficient conditions for backward compatibility in class-conditional expected cosine distance under imperfect prototype alignment}.
{DCAE trains toward this geometry by treating the mapping of backbone features into the shared representation space as a single placement problem. Fixed class prototypes provide common anchors across modalities and encoder versions, relational matching \citep{park2019relational} encourages preservation of the backbone's pairwise distances, and supervised contrastive distillation from stored replay embeddings \citep{Barletti_2022} encourages consistency with historical representations. Together, these objectives balance prototype alignment, preservation of backbone structure, and consistency across tasks, using the same geometric reference throughout the learning sequence.}

Our contributions are:
\begin{itemize}
    \item
    We formulate and evaluate supervised class-incremental cross-modal retrieval in which modality encoders can be replaced during the learning sequence and updated queries are evaluated against historical gallery representations.
    \item 
    We propose DCAE, which maps features from heterogeneous modality encoders into a shared representation space anchored by fixed class prototypes through lightweight adapters. Its training objective combines prototype alignment, {relational matching of backbone features, and supervised contrastive distillation from replay representations}. Our analysis establishes sufficient conditions under which the shared prototype geometry supports backward compatibility in {class-conditional} expected cosine distance.
    \item
    We evaluate DCAE on AVE-CI and VGGSound-CI, with an additional class-based image-text protocol derived from MSCOCO. DCAE improves final retrieval accuracy over the evaluated baselines, while compatibility matrices and ablations characterize its behavior across updates and its dependence on the training objectives and replay budget.
\end{itemize}

%% file: content/chapters/2_works_v3.tex
\section{Related Work}
\label{sec:related}

We address class-incremental cross-modal retrieval with encoder replacements. The objective is to incorporate new classes and exploit improved encoders while keeping updated queries comparable with historical gallery embeddings. We discuss continual learning, backward-compatible representation learning, and multimodal alignment in relation to this objective. \cref{tab:methods-comp} in \cref{supsec:comparison-novelty} summarizes {which methods cover cross-modality, class-incremental learning, and encoder replacement}.

\textbf{Continual learning}, particularly class-incremental learning, studies how to learn new classes while retaining knowledge of earlier ones, commonly through rehearsal and distillation~\citep{rebuffi2017icarl,li2017learning}. In multimodal recognition, AV-CIL preserves audio-visual knowledge across class increments~\citep{pian2023audio}. Retaining class discrimination, however, does not ensure that updated queries remain comparable with earlier gallery embeddings. \citet{wang2021continual} study continual cross-modal retrieval by distinguishing training, indexing, and querying. In unimodal retrieval, CL$^2$R preserves representation compatibility during sequential learning~\citep{biondi2023cl2r}, while IAM-CL$^2$R supports asynchronous encoder replacements with improved pretrained models, including changes of architecture~\citep{biondi2024stationary,biondi2026stationary}. These settings leave open how to preserve cross-modal retrieval against historical galleries when modality encoders are replaced during class-incremental learning. DCAE addresses this joint problem: heterogeneous modality branches can adopt improved pretrained encoders at different stages, while updated queries must remain comparable with gallery embeddings produced by earlier versions and other modalities.

\textbf{Backward-compatible representation learning}
makes updated queries directly comparable with previous gallery embeddings and has been studied predominantly in unimodal retrieval~\citep{shen2021backward}. CoReS uses fixed class geometry to encourage stationary representations across model updates~\citep{biondi2023cores}. Extensions beyond unimodal retrieval include the modality-change experiments of BT$^2$~\citep{zhou2023bt2} and, more recently, XBT, which studies upgrades between vision-language models through a learned projection and parameter-efficient adaptation~\citep{jang2025cross}. 
MKP-Adapter~\citep{byun2026multi} further learns backward-compatible mappings from pre-extracted multimodal embeddings while preserving the new model’s representation structure, without updating either backbone. 
Closely related in motivation, OrthAlign~\citep{sharut2026canonicalizing} {aligns} independently trained multimodal contrastive spaces through an SVD-based orthogonal map, including transfer across modalities and composition across models. 
XBT and MKP-Adapter target compatibility with an earlier model's embedding space, while OrthAlign aligns spaces learned by different models. 
DCAE instead learns mappings into {a shared representation space anchored by fixed class prototypes, which remain the same across} modalities and encoder versions as new classes arrive and modality encoders are replaced. Each encoder replacement changes the mapping into the representation space without redefining its class anchors or re-encoding historical gallery items.

\textbf{Multimodal Alignment} makes representations from different modalities comparable in a shared embedding space.
CLIP and CLAP learn shared embedding spaces for image--text and audio--text retrieval~\citep{radford2021clip,laion2023clap}, while ImageBind and LanguageBind align additional modalities using images and language as references, respectively~\citep{girdhar2023imagebind,zhu2023languagebind}. Alignment between the current modality encoders, however, does not ensure compatibility with earlier galleries after continual adaptation or encoder replacement. Fixed class references also have precedents in class-incremental learning: Neural Collapse Terminus uses Simplex-ETF geometry throughout incremental training~\citep{yang2023ncterminus}. 
DCAE learns lightweight adapters that map frozen backbone features into a shared representation space, with the same class prototypes used across modalities and encoder versions. The class prototypes, the backbone's pairwise geometry, and the embeddings stored for replay jointly {guide the learned representations}. Multimodal alignment and compatibility across model versions are thus addressed through the same placement problem against a persistent geometric reference.

%% file: content/chapters/3_method_v5.tex
\section{Problem Formulation}
\label{sec:problem-formulation}

Building on the criterion of \citet[Sec.~3.1]{jang2025cross}, we study class-incremental cross-modal retrieval in which modality-specific encoders may be replaced asynchronously.
Representations change as adapters learn new classes and as their frozen backbones are replaced.
Our goal is to keep updated queries comparable with historical gallery embeddings across modalities, without re-encoding the gallery.

At task $T^{(t)}$ in the sequence $\mathcal T=(T^{(1)},\ldots,T^{(N)})$, training introduces classes $\mathcal Y^{(t)}$, with $\mathcal Y^{(t)}\cap\mathcal Y^{(s)}=\emptyset$ for $t\ne s$.
We denote the training minibatch by $\mathcal B^{(t)}$ and the replay memory of past examples by $\mathcal M$.
Let $\mathcal E_m^{(t)}$ be the frozen backbone and $\phi_m^{(t)}$ the adapter for modality $m$ at step $t$.
Their composition $f_m^{(t)}=\phi_m^{(t)}\circ\mathcal E_m^{(t)}$ produces normalized representations $\bm z_{i,m}^{(t)}=f_m^{(t)}(x_i)\in{\mathcal Z}${, where $\mathcal Z\subseteq\mathbb S^{d-1}$ denotes the shared normalized representation space}.
Adapter updates can cause representation drift even with fixed backbones \citep{yu2020semantic,luo2025lada}; independent encoder replacements introduce another source of change.

Let $\mathcal Q^{(t)}$ denote queries of modality $m_q$ encoded by $f_{m_q}^{(t)}$, and $\mathcal G^{(s)}$ the gallery of modality $m_g$ encoded by $f_{m_g}^{(s)}$.
Query and gallery sets contain different samples from the evaluation classes, including classes not yet observed during training.
For $s<t$, compatibility compares the same query samples encoded at steps $s$ and $t$ against fixed gallery embeddings computed at step $s$.

\begin{definition}[Cross-modal backward compatibility]
\label{def:compatib-no-exp}
For fixed modalities $m_q,m_g$ and steps $s<t$, the mapping $f_{m_q}^{(t)}$ is backward compatible with $\mathcal G^{(s)}$ if, for every evaluated query--gallery pair $(x_i,x_j)$ with labels $(y_i,y_j)$,
\begin{align}
D_{\cos}\big(\bm z_{i,q}^{(t)},\bm z_{j,g}^{(s)}\big) &\le D_{\cos}\big(\bm z_{i,q}^{(s)},\bm z_{j,g}^{(s)}\big), && y_i=y_j, \label{eq:compat-same}\\
D_{\cos}\big(\bm z_{i,q}^{(t)},\bm z_{j,g}^{(s)}\big) &\ge D_{\cos}\big(\bm z_{i,q}^{(s)},\bm z_{j,g}^{(s)}\big), && y_i\ne y_j, \label{eq:compat-diff}
\end{align}
where $D_{\cos}(\bm u,\bm v)=1-\bm u^\top\bm v$ for unit vectors, and $q,g$ identify the query and gallery modalities.
Cross-modal backward compatibility requires these conditions for every considered modality pair.
\end{definition}

Fixed backbones restrict this setting to continual adapter updates; setting $m_q=m_g$ recovers the unimodal condition.
\Cref{sec:method} studies its class-conditional expectation relaxation and the learning objective that promotes it.
Notation is summarized in \cref{supsec:notations}.

\section{A Shared Class Geometry for Heterogeneous Encoders}
\label{sec:method}

DCAE maintains a common representation space as modality-specific adapters learn new classes and their frozen backbones are replaced. The adapters map backbone features toward the same fixed class prototypes, providing a reference shared across modalities and encoder versions. Learning must balance alignment with this reference against preservation of backbone structure and historical representations. We describe this geometric trade-off, use it to motivate the training objective, and characterize compatibility with historical galleries under imperfect alignment.

\subsection{Shared Simplex Geometry}

The requirements in \cref{eq:compat-same,eq:compat-diff} constrain every query--gallery pair: even an update that improves retrieval can increase some same-class distances or decrease some different-class distances. Following \citet{biondi2024stationary,biondi2026stationary}, we study their class-conditional expectation, averaging distances separately for each class pair. For the analysis, the trained encoders and adapters are fixed, and query and gallery items are sampled independently conditional on their labels. Expected cosine distance then depends only on the class means:
\begin{equation}
\mathbb E[D_{\cos}(\bm z_{c,q},\bm z_{j,g})] =1-\bm m_{c,q}^{\top}\bm m_{j,g}, \qquad \bm m_{y,a}=\mathbb E[\bm z_{y,a}],\quad a\in\{q,g\}.
\label{eq:factorization}
\end{equation}
For a fixed gallery distribution, compatibility in expectation depends on how an update changes the query class means.

To guide these changes consistently across modalities and encoder versions, we give the class means a shared reference. Independently learned simplex arrangements need not share an orientation \citep{Papyan_2020}, so following \citet{pernici2021regular,biondi2023cores,biondi2026stationary}, we fix $K$ unit prototypes $\{\bm\mu_y\}_{y=1}^{K}\subset\mathbb R^d$ with simplex equiangular tight frame (simplex-ETF) geometry:
\begin{equation}
\bm\mu_i^\top\bm\mu_j=-\gamma\quad(i\ne j), \qquad \gamma=\frac{1}{K-1},\qquad 2\le K\le d+1.
\label{eq:etf}
\end{equation}
We allocate enough prototypes for the learning sequence and assign each new class an unused prototype. This assignment remains fixed across modalities and encoder versions, allowing new classes to be introduced without changing earlier class anchors.

Fixing the prototypes does not enforce the learned class means to align exactly with them: each adapter is also trained to preserve backbone structure and information from earlier tasks. We account for this imperfect alignment by decomposing each mean into its prototype component and an orthogonal offset, suppressing domain and step indices:
\begin{equation}
\bm m_y=\alpha_y\bm\mu_y+\bm b_y, \qquad \alpha_y=\bm\mu_y^\top\bm m_y, \qquad \bm b_y\perp\bm\mu_y.
\label{eq:mean-decomp}
\end{equation}
Here $\alpha_y$ measures prototype alignment and $\bm b_y$ is the orthogonal offset of the class mean. Together with the within-class variation $\rho_y=\mathbb E\|\bm z-\bm m_y\|_2^2$, they satisfy the unit-normalization identity
\begin{equation}
\alpha_y^2+\|\bm b_y\|_2^2+\rho_y=1.
\label{eq:budget}
\end{equation}
For $\alpha_y\ge0$, increasing alignment leaves less room for $\|\bm b_y\|_2^2+\rho_y$. An aligned mean ($\bm b_y=\bm0$) can still retain within-class variation $\rho_y$, whereas $\alpha_y=1$ collapses the class onto its prototype. This trade-off motivates promoting alignment while preserving backbone structure and, across updates, encouraging consistency with historical class means.

\subsection{Learning the Shared Representation}
\label{sec:learning}

A trainable classification head supervises class predictions through cross-entropy. To encourage alignment with the fixed class prototypes, we additionally minimize {a prototype-alignment loss, the expected squared} distance between the adapter outputs and their corresponding class prototype:
\begin{equation}
\mathcal L_{\mathrm{ETF}} =\mathbb E_{(x_m,y)}\|\bm z_m^{(t)}-\bm\mu_y\|_2^2, \qquad \ell_y=\mathbb E\|\bm z_y-\bm\mu_y\|_2^2=2-2\alpha_y.
\label{eq:simplex-etf-loss}
\end{equation}
The identity $\ell_y=2-2\alpha_y$ directly connects this objective to the analysis in \cref{prop:compat}: reducing the loss for class $y$ increases its prototype alignment $\alpha_y$.

However, prototype attraction alone favors classwise collapse and can remove distinctions between samples of the same class \citep{laurent2024featurecollapse}. We therefore complement alignment with {a relational matching loss}, penalizing changes in backbone pairwise distances \citep{park2019relational}:
\begin{equation}
\mathcal L_{\mathrm{Rel}} =\frac{1}{n}\sum_m \left\|D(\mathrm Z_m^{(t)})-D(\mathrm H_m^{(t)})\right\|_{\mathrm F}^2.
\label{eq:rel-loss}
\end{equation}
Here the rows of $\mathrm H_m^{(t)}\in\mathbb R^{n\times d_{m,t}}$ and $\mathrm Z_m^{(t)}\in\mathbb R^{n\times d}$ contain normalized backbone features and adapter outputs, respectively, and $D$ is the pairwise Euclidean distance matrix. This loss discourages distortion of both within-class and between-class relationships. In particular, $\mathbb E\|\bm z_i-\bm z_j\|_2^2=2\rho_y$ for independent class-$y$ samples, so penalizing distortion of these distances encourages preservation of within-class variation $\rho_y$ (\cref{supsec:rel-variation}).

Alignment and structure preservation must also extend across tasks: learning new classes need not improve alignment for earlier ones, and encoder replacements introduce further changes in the source features. 
Replay memory $\mathcal M$ retains past examples and their labels.
Before training at step $t>1$, we compute their target representations
using the old model $f_m^{(t-1)}$, i.e., \mbox{\(
\widetilde{\bm z}_{i,m}
=
\operatorname{sg}\!\left(
f_m^{(t-1)}(x_{i,m})
\right),
\)}
where $(x_i,y_i)\in\mathcal M$ and $\operatorname{sg}$ denotes stop-gradient.
These targets are computed before any encoder replacement and remain
fixed throughout step $t$. The targets are refreshed before the next step.
Replay examples are processed by the current encoder--adapter pairs
to obtain $\bm z_{i,m}^{(t)}$.
We use the previous-step targets for supervised contrastive distillation:
\begin{equation}
\mathcal L_{\mathrm{SupCon},m} =-\mathbb E_{i,p}\log \frac{\exp((\bm z_{i,m}^{(t)})^\top\widetilde{\bm z}_{p,m}/\tau)} {\sum_{j\ne i}\exp((\bm z_{i,m}^{(t)})^\top\widetilde{\bm z}_{j,m}/\tau)}.
\label{eq:supcon-loss}
\end{equation}
Here $\tau>0$ is the temperature, and the expectation averages uniformly over replay anchors with another same-class example, then over their same-class positives $p\ne i$; the denominator includes all other replay examples in the minibatch. 
These positive-pair similarities encourage current representations to remain consistent with the previous step's same-class targets.
Their relation to changes in class means is given in \cref{supsec:supcon-drift}.

\begin{figure}[tbp]
\centering
\includegraphics[width=\linewidth]{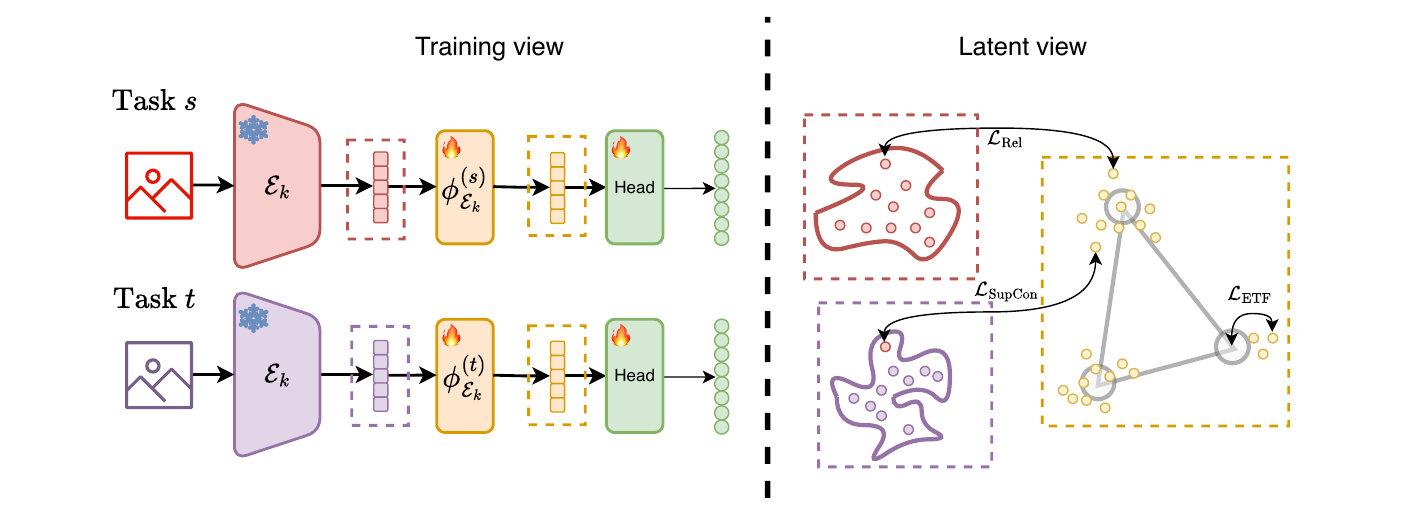}
\caption{DCAE across tasks $s<t$. Adapters map frozen backbone features into a shared representation space. Fixed simplex-ETF prototypes supply class anchors, while relational matching and {supervised contrastive distillation} provide structural and temporal supervision. Only the prototypes have fixed simplex geometry; the feature distributions are learned.}
\label{fig:method}
\end{figure}

With $\mathcal L_{\mathrm{SupCon}}$ denoting distillation aggregated over modalities, the complete objective is
\begin{equation}
\mathcal L=\mathcal L_{\mathrm{CE}} +\lambda_{\mathrm{ETF}}\mathcal L_{\mathrm{ETF}} +\lambda_{\mathrm{Rel}}\mathcal L_{\mathrm{Rel}} +\lambda_{\mathrm{SupCon}}\mathcal L_{\mathrm{SupCon}}.
\label{eq:full-loss}
\end{equation}
The loss weights balance prototype alignment, backbone structure, and historical consistency (\cref{fig:method}). At inference, only the backbone and adapter are used; the classification head is discarded.

\Cref{sec:detailed_overview} summarizes DCAE training, including when adapters are initialized or retained, how encoders are replaced, and how replay examples and targets are updated.

\subsection{Compatibility with Historical Galleries}

The objective encourages alignment with shared prototypes while retaining structure and historical information. We now relate the resulting class geometry to compatibility: for each query--gallery modality pair, the following proposition gives sufficient conditions under which alignment gains outweigh the effects of changes in orthogonal offsets. Its proof is given in \cref{supsec:compatibility}. 

\begin{proposition}[Cross-modal backward compatibility in {class-conditional} expectation]
\label{prop:compat}
Fix steps $s<t$ and query and gallery modalities $q,g$. For each class represented in the query and gallery evaluation sets, let $\bm m_c^{(r)}$ be its query mean at $r\in\{s,t\}$ and $\bar{\bm m}_j$ its gallery mean at $s$, using the same query input distribution at both steps. Decompose these means as in \cref{eq:mean-decomp}, using barred coefficients and offsets for the gallery. Assume:
\begin{enumerate}
\item[(i)] All domains share the unit prototypes in \cref{eq:etf}.
\item[(ii)] Representations have unit norm, and query and gallery items are independent conditional on their labels and the fixed trained encoders and adapters.
\item[(iii)] Query alignment does not decrease, $\Delta\alpha_c=\alpha_c^{(t)}-\alpha_c^{(s)}\ge0$, and gallery alignment is nonnegative, $\bar\alpha_j\ge0$, for all evaluated classes.
\end{enumerate}
Define $\Delta\bm b_c=\bm b_c^{(t)}-\bm b_c^{(s)}$, $\bar\varepsilon_j=\|\bar{\bm b}_j\|_2$, $\bar\rho_j=1-\|\bar{\bm m}_j\|_2^2$, and
\[
d_{cj}^{\,r}=\mathbb E[D_{\cos}(\bm z_{c,q}^{(r)},\bm z_{j,g}^{(s)})], \qquad \Delta d_{cj}=d_{cj}^{\,t}-d_{cj}^{\,s}.
\]
Then
\begin{align}
\Delta d_{cc} &\le-\Delta\alpha_c\bar\alpha_c +\|\Delta\bm b_c\|_2\bar\varepsilon_c,
\label{eq:prop-same}\\
\Delta d_{cj} &\ge\gamma\Delta\alpha_c\bar\alpha_j -\Delta\alpha_c\bar\varepsilon_j -\|\Delta\bm b_c\|_2\sqrt{1-\bar\rho_j}, \qquad j\ne c.
\label{eq:prop-diff}
\end{align}
Compatibility in class-conditional expectation holds if the upper bound in \cref{eq:prop-same} is nonpositive for every class and the lower bound in \cref{eq:prop-diff} is nonnegative for every different-class pair. If all relevant query and gallery offsets vanish, assumption (iii) suffices.
\end{proposition}

The bounds show why a shared simplex is useful: increasing query alignment $\alpha_c$ contributes to decreasing same-class distances and increasing different-class distances, because the corresponding prototype inner products are $1$ and $-\gamma$. Orthogonal offsets can counteract these gains, but their effect depends on the class pair. For the same class, query offset changes interact only with the gallery offset and have no effect when that gallery mean is aligned; for different classes, offsets can also project onto other prototype directions.

These effects explain the complementary roles of the losses: $\mathcal L_{\mathrm{ETF}}$ promotes alignment $\alpha_y$, $\mathcal L_{\mathrm{Rel}}$ encourages preservation of within-class variation $\rho_y$, and $\mathcal L_{\mathrm{SupCon}}$ encourages consistency of historical class means, including their orthogonal offsets $\bm b_y$. The proposition concerns expected distances rather than retrieval accuracy. Complementing this analysis, \cref{supsec:empirical-validation} examines the combined contribution of the additional losses {and replay} through {prototype alignment} across tasks.

%% file: content/chapters/4_implementation_v2.tex
\section{Experiments}
\label{sec:implementation}

\paragraph{Datasets.}
We run the main {experiments} on two well-established class-incremental audio-visual datasets, proposed by \citet{pian2023audio}. The first is based on AVE \citep{tian2018ave}, while the second one is based on {VGGSound} \citep{chen2020vggsound}.
{To evaluate DCAE on another modality pair, we additionally consider a class-based image--text protocol derived from MSCOCO 2014 \citep{lin2014mscoco}.} More details about the datasets can be found in \cref{supsec:datasets}.

\paragraph{Encoder replacements.}
{The audio-visual protocol begins with the image encoder from CLIP and the audio encoder from CLAP. We subsequently replace these branches with SigLIP~\citep{zhai2023sigmoid,tschannen2025siglip2} and M2D-CLAP~\citep{niizumi2025m2d}, respectively, and finally with the image and audio encoders from ImageBind. 
}
For AVE-CI, we apply the following encoder replacements: SigLIP replaces CLIP during Task 2 and onwards, M2D-CLAP replaces CLAP from Task 3, and ImageBind replaces both models for the final task. On VGGSound-CI, the same changes are applied at Task 4, Task 7 and Task 9, respectively. On MSCOCO, we apply a different strategy due to the nature of the dataset.
{We construct the class-incremental split by dividing all 80 classes among 4 tasks}, resulting in 20 classes per task.
{We retain images with a single annotated category to construct disjoint class-incremental tasks. The first two tasks use the CLIP image encoder and the CLAP text encoder, so that the initial branches come from different pretrained models. For the last two tasks, we replace them with the corresponding ImageBind encoders. As in the audio-visual protocol, adapters are trained on top of the frozen encoders in all tasks.}

\paragraph{Adapter architecture.}
We introduce a lightweight residual projection as our adapters on top of the frozen backbone encoders. Their main goal is to align the raw, heterogeneous embeddings to our shared geometrically structured representation space $\mathcal{Z}$. Concretely, given an input embedding $\bm{h}_{m}^{(t)} \in \mathbb{R}^{{d_{m,t}}}$, the adapter applies a two-layer MLP, with GELU activations, omitting the bias terms, and a residual skip connection, mapping $\bm{h}_{m}^{(t)}$ to $\bm{z}_m^{(t)} \in \mathcal{Z}$.
{We apply $\ell_2$-normalization after the residual addition to constrain adapter outputs to the unit hypersphere.
The fixed class prototypes have simplex-ETF geometry, while the learned representations are encouraged to align with them.}
We mathematically describe our adapter structure using \cref{eq:arch}.
{For backbone feature dimensions no larger than the shared dimension, we zero-pad the input features $\bm{h}_{m}^{(t)}$ obtaining $\bm{\bar h}_{m}^{(t)}$ of the required dimension. The residual connection allows the adapter to express its transformation as a correction to the padded backbone features, while relational matching discourages distortion of their pairwise distances.}
\begin{equation}
\label{eq:arch}
r_m^{(t)}(\bm{\bar h}_m^{(t)}) = W_2 \, \sigma(W_1 \bm{\bar h}_m^{(t)}), 
\quad
\bm{z}_m^{(t)} = \frac{\bm{\bar h}_m^{(t)} + r_m^{(t)}(\bm{\bar h}_m^{(t)})}{\|\bm{\bar h}_m^{(t)} + r_m^{(t)}(\bm{\bar h}_m^{(t)})\|_2}, 
\end{equation}
where $r_m^{(t)}(\cdot)$ denotes the residual MLP, $W_i$ represents the weight matrix associated with the $i^\text{th}$ layer and $\sigma$ is the activation function.
We fix the shared dimension $d$ to the largest backbone feature dimension used in the learning sequence, \ie ImageBind 1024-dim, and zero-pad smaller features to match it, with prototype capacity satisfying $K\le d+1$. We set $K$ to be the number of total classes for each dataset, \ie 28 for AVE-CI, 100 for VGGSound-CI and 80 for MSCOCO. Whenever an encoder is replaced, we initialize a fresh adapter without transferring the previous adapter's parameters.

\paragraph{Compared Methods.}
We compare our method with {representative methods for multimodal alignment, backward compatibility, and class-incremental learning}, such as: OrthAlign \citep{sharut2026canonicalizing}, XBT \citep{jang2025cross}, AV-CIL \citep{pian2023audio}, NC Terminus \citep{yang2023ncterminus}, MKP-Adapter \citep{byun2026multi}, IAM-CL$^2$R \citep{biondi2024stationary,biondi2026stationary}, NPT \citep{zhu2023understanding} and Omnivorous Vision Encoder \citep{kabra2026mixed}. We adapted all methods to our scenario, \ie class-incremental cross-modal retrieval with encoder replacements, as there are no available benchmarks for our proposed task.
All implementations are done using PyTorch.
{All methods use the same task splits, encoder replacement schedule, and replay memory size as DCAE, with method-specific hyperparameters following the original implementations.}
OrthAlign's method closely relates to our approach, as they also aim at aligning the embeddings of older backbones to newer ones, but focuses solely on the modalities of contrastive models and {uses orthogonal alignment}.
XBT introduces a two-step approach, \ie pre-training on text and fine-tuning on the other modality, using a contrastive objective, to obtain backward compatibility in a multi-modal scenario.
{AV-CIL addresses audio--visual class-incremental classification rather than retrieval, and thus focuses on an efficient fusion method rather than on aligning the embeddings.}
NC Terminus represents a solution for class incremental learning. We introduced it as a Simplex-based baseline to showcase our method improvements over simply using the Simplex-ETF structure in the same scenario.
MKP-Adapter proposes the training of an adapter for backwards compatibility using a multimodal large language model as query encoder and a multi-level knowledge preservation loss. 
IAM-CL$^2$R addresses compatible lifelong learning for unimodal retrieval, where the pretrained encoder can be replaced by an improved one. It learns stationary representations in the form of a fixed $d$-Simplex.
NPT encourages learned text representations to have ETF pairwise similarities and aligns image representations with them. These learned targets do not explicitly fix class coordinates across encoder replacements.
Finally, Omnivorous Vision Encoder combines cross-modal alignment with anchoring to a frozen teacher, by processing visual modalities through a shared encoder.

All previously mentioned baselines are evaluated on the same class-incremental splits, encoder-replacement schedule, and query–gallery protocol. The evaluation builds on public datasets and extends the established AVE-CI and VGGSound-CI splits with encoder replacements and retrieval against historical galleries. We dedicate \cref{supsec:baseline-adaptations} for specifying each baseline's adaptation and its required changes, since the original methods address different subsets of our novel setting.

\paragraph{Evaluation protocol.}
{The performance of all evaluated methods is measured} following prior works {\citep{ramanujan2022forward,zhou2023bt2,biondi2023cores}}. We adopt two different scenarios for our evaluation: audio-to-image and image-to-audio retrieval, using the query and gallery set, formally defined in \cref{sec:problem-formulation}. {We measure retrieval performance using the top-1 Cumulative Matching Characteristic (CMC@1), the proportion of queries whose highest-ranked gallery item has the same class label with items ranked by cosine distance.} We construct several compatibility matrices to {measure retrieval performance across query and gallery system versions}. For all tasks, we encode the samples from the full query and gallery sets, not just the ones corresponding to the current task. A detailed view of all the {retrieval compatibility} matrices is available in \cref{supsec:cmc-ave,supsec:cmc-vgg,supsec:cmc-coco}.
We also report several aggregation metrics, which are extracted from the more comprehensive view of the {compatibility} matrix. 
More specifically, we report the Final Accuracy (FA), \ie the CMC@1 for the last task, Average Accuracy (AA) and Average Compatibility (AC)
proposed by \citet{biondi2023cores}, while ACA is an extension, first proposed by \citet{biondi2026stationary}. 
{AC and ACA summarize empirical retrieval compatibility across system versions. These metrics assess retrieval performance rather than satisfaction of the pairwise distance inequalities or their class-conditional expectation relaxation.} 
Additionally, we {report} $\text{AA}_\tau$, representing {the AA computed over the first $\tau$ steps}.
To assess instance-level cross-modal correspondences beyond class-level retrieval, we also report FA, AA, AC, and ACA computed using the recall at rank 10, denoted by R@10, in \cref{supsec:instance-metrics}.

\subsection{Comparative study}
\input{content/tables/metrics-comp-ave}

We present a comparative analysis of our proposed method (DCAE) against the baseline models. The audio-visual tasks are presented in \cref{tab:results-ave}, while the visual-language ones are in \cref{tab:text-image-retrieval}.
{Results in \cref{tab:results-ave,tab:text-image-retrieval} are averaged over three independent runs.}
Several ablation studies are available in \cref{supsec:ablation}, including for each component, their associated $\lambda$ from \cref{eq:full-loss}, replay buffer size, and batch size for the $\mathcal{L}_\text{SupCon}$. Moreover, the Appendix contains the performances of the encoders alone, both in CIL and in a non-CIL scenario, in \cref{supsec:cmc-ave} for the AVE dataset, in \cref{supsec:cmc-vgg} for the VGGSound one and in \cref{supsec:cmc-coco} for MSCOCO.

\begin{figure}[tbp]
    \centering
    \includegraphics[width=\linewidth]{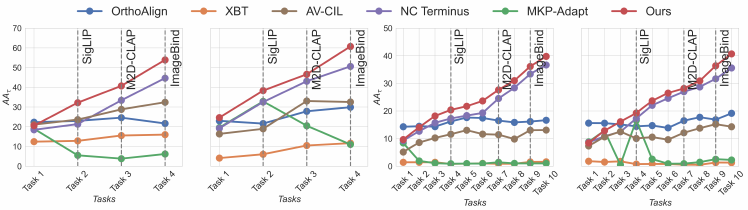}
    \begin{tabular}{p{0.22\textwidth} p{0.22\textwidth} p{0.22\textwidth} p{0.22\textwidth}}
        \centering \small{(a) A2I on AVE-CI} & \centering \small{(b) I2A on AVE-CI} & \centering \small{(c) A2I on VGGSound-CI} & \centering \small{(d) I2A on VGGSound-CI}
    \end{tabular}
    \caption{Plots of $\text{AA}_\tau$ for each individual task. The vertical lines show the task at which the encoder is replaced, accompanied by the name of the new encoder.}
    \label{fig:cmc-comp-graph-aa}
\end{figure}

For the audio-visual datasets, DCAE {obtains the highest FA, AA, AC, and ACA among the evaluated methods} in both retrieval directions. 
{The strongest baseline in final accuracy is NC Terminus, which also uses fixed simplex-ETF class prototypes. On AVE-CI, DCAE improves mean final accuracy over NC Terminus by 9.09 percentage points for audio-to-image retrieval and 11.21 points for image-to-audio retrieval. On VGGSound-CI, DCAE achieves AC values of 1.00 and 0.93, compared with the highest baseline values of 0.79 and 0.82, respectively. These results show improvements in both final retrieval accuracy and empirical retrieval compatibility under the evaluated encoder-replacement schedules.} Moreover, \cref{fig:cmc-comp-graph-aa} shows the $\text{AA}_\tau$ obtained at each task, for the first run of each method.
On MSCOCO-CI, DCAE achieves the highest FA, AC and ACA for both Image-to-Text and Text-to-Image. However, OrthAlign achieves the highest AA in both directions, but without retaining any compatibility, showing decreasing accuracy as tasks progress.

\subsection{Ablation studies}
\input{content/tables/main_ablation}

\Cref{tab:ablation-comp} examines the contributions of DCAE's training objectives and residual architecture on AVE-CI. Consistent with the role of stationary representations in compatibility~\citep{biondi2024stationary,biondi2026stationary}, ETF alignment provides a persistent geometric reference across modalities and encoder versions, increasing AC from $0.17/0.00$ to $0.50/0.83$ for audio-to-image/image-to-audio retrieval. Building on this, supervised contrastive distillation and relational matching raise ACA from $12.91/34.12$ to $20.60/41.02$, while the residual block further increases it to $34.32/45.37$. These gains support jointly learning prototype alignment, preservation of backbone relationships, and consistency with historical representations to improve retrieval against previous galleries.

The controlled loss ablation in \cref{tab:ablation-comp-indiv} of \cref{supsec:ablation} reinforces this finding: with the residual architecture and training conditions held fixed, the complete objective achieves the highest AC in both directions, demonstrating benefits beyond ETF alignment alone. Further analyses of loss weights, replay budget, batch size, and number of vertices are also provided in \cref{supsec:ablation}.

%% file: content/tables/metrics-comp-ave.tex
\begin{table}[tb]
\centering
\caption{Comparison between previous methods and our new approach for audio-video retrieval. Best results are highlighted in \textbf{bold}.}
\label{tab:results-ave}
\resizebox{\linewidth}{!}{%
\begin{tabular}{clcccccccc}
\toprule
& \multirow{2}{*}{Method}
& \multicolumn{4}{c}{Audio-to-Image}
& \multicolumn{4}{c}{Image-to-Audio} \\
\cmidrule(lr){3-6}
\cmidrule(lr){7-10}
& & FA $\uparrow$ & AA $\uparrow$ & AC $\uparrow$ & ACA $\uparrow$
& FA $\uparrow$ & AA $\uparrow$ & AC $\uparrow$ & ACA $\uparrow$ \\
\midrule

\multirow{9}{*}{\rotatebox[origin=c]{90}{AVE-CI}}
& OrthAlign
& 20.41$_{\pm0.00}$ & 22.87$_{\pm0.00}$ & 0.50$_{\pm0.00}$ & 15.03$_{\pm0.00}$
& 24.91$_{\pm0.00}$ & 26.93$_{\pm0.00}$ & 0.67$_{\pm0.00}$ & 22.88$_{\pm0.00}$ \\

& XBT
& 6.91$_{\pm9.06}$ & 16.03$_{\pm0.99}$ & 0.11$_{\pm0.19}$ & 1.48$_{\pm2.55}$
& 10.52$_{\pm3.96}$ & 12.06$_{\pm2.31}$ & 0.39$_{\pm0.10}$ & 4.57$_{\pm0.65}$ \\

& AV-CIL
& 54.19$_{\pm2.90}$ & 24.43$_{\pm3.49}$ & 0.00$_{\pm0.00}$ & 0.00$_{\pm0.00}$
& 59.42$_{\pm2.10}$ & 25.78$_{\pm2.35}$ & 0.17$_{\pm0.00}$ & 6.34$_{\pm0.95}$ \\

& NC Terminus
& 68.38$_{\pm4.30}$ & 30.74$_{\pm5.61}$ & 0.39$_{\pm0.25}$ & 12.62$_{\pm10.53}$
& 73.08$_{\pm5.04}$ & 40.22$_{\pm7.45}$ & 0.61$_{\pm0.34}$ & 23.55$_{\pm18.43}$ \\

& MKP-Adapter
& 12.14$_{\pm1.00}$ & 8.84$_{\pm2.24}$ & 0.17$_{\pm0.17}$ & 2.06$_{\pm2.46}$
& 13.63$_{\pm4.60}$ & 15.41$_{\pm3.61}$ & 0.28$_{\pm0.10}$ & 6.28$_{\pm1.05}$ \\

& IAM-CL$^2$R
& 27.71$_{\pm1.42}$ & 22.95$_{\pm0.18}$ & 0.72$_{\pm0.35}$ & 16.26$_{\pm8.09}$
& 33.93$_{\pm1.09}$ & 25.35$_{\pm0.62}$ & 0.50$_{\pm0.00}$ & 14.18$_{\pm0.30}$ \\

& NPT
& 66.23$_{\pm1.28}$ & 33.48$_{\pm1.23}$ & 0.67$_{\pm0.17}$ & 23.14$_{\pm7.25}$
& 68.40$_{\pm1.84}$ & 40.16$_{\pm0.50}$ & 0.89$_{\pm0.10}$ & 33.20$_{\pm3.71}$ \\

& Omniv. VE
& 43.61$_{\pm3.15}$ & 37.86$_{\pm1.66}$ & 0.56$_{\pm0.25}$ & 23.70$_{\pm10.15}$
& 46.28$_{\pm3.58}$ & 37.93$_{\pm1.41}$ & 0.17$_{\pm0.17}$ & 6.98$_{\pm6.86}$ \\

& \textbf{DCAE} (ours)
& \textbf{77.47}$_{\pm0.62}$ & \textbf{41.57}$_{\pm0.71}$ & \textbf{0.83}$_{\pm0.16}$ & \textbf{30.95}$_{\pm4.61}$
& \textbf{84.29}$_{\pm1.34}$ & \textbf{48.52}$_{\pm0.47}$ & \textbf{0.94}$_{\pm0.09}$ & \textbf{41.48}$_{\pm4.90}$ \\

\midrule
\multirow{9}{*}{\rotatebox[origin=c]{90}{VGG-CI}}
& OrthAlign
& 14.19$_{\pm0.00}$ & 16.33$_{\pm0.00}$ & 0.53$_{\pm0.00}$ & 11.15$_{\pm0.00}$
& 15.68$_{\pm0.00}$ & 16.50$_{\pm0.00}$ & 0.44$_{\pm0.00}$ & 8.94$_{\pm0.00}$ \\

& XBT
& 0.87$_{\pm0.81}$ & 7.46$_{\pm5.44}$ & 0.09$_{\pm0.15}$ & 0.15$_{\pm0.27}$
& 1.28$_{\pm0.46}$ & 4.69$_{\pm3.21}$ & 0.33$_{\pm0.06}$ & 1.72$_{\pm1.23}$ \\

& AV-CIL
& 30.37$_{\pm2.40}$ & 10.40$_{\pm1.39}$ & 0.24$_{\pm0.09}$ & 3.02$_{\pm1.37}$
& 31.23$_{\pm2.43}$ & 10.91$_{\pm1.50}$ & 0.20$_{\pm0.12}$ & 2.63$_{\pm1.36}$ \\

& NC Terminus
& 64.36$_{\pm7.28}$ & 25.66$_{\pm3.33}$ & 0.47$_{\pm0.06}$ & 16.87$_{\pm3.55}$
& 61.33$_{\pm4.92}$ & 26.37$_{\pm2.26}$ & 0.54$_{\pm0.19}$ & 17.86$_{\pm5.54}$ \\

& MKP-Adapter
& 1.00$_{\pm0.01}$ & 1.38$_{\pm0.34}$ & 0.22$_{\pm0.06}$ & 0.33$_{\pm0.17}$
& 1.70$_{\pm1.33}$ & 2.41$_{\pm0.83}$ & 0.21$_{\pm0.22}$ & 0.94$_{\pm1.00}$ \\

& IAM-CL$^2$R
& 23.52$_{\pm0.50}$ & 13.24$_{\pm0.13}$ & 0.79$_{\pm0.01}$ & 11.19$_{\pm0.16}$
& 25.24$_{\pm0.67}$ & 12.28$_{\pm0.12}$ & 0.64$_{\pm0.04}$ & 9.20$_{\pm0.42}$ \\

& NPT
& 37.81$_{\pm4.47}$ & 16.04$_{\pm1.09}$ & 0.78$_{\pm0.07}$ & 11.78$_{\pm1.25}$
& 44.18$_{\pm1.77}$ & 19.40$_{\pm0.12}$ & 0.82$_{\pm0.10}$ & 15.44$_{\pm2.25}$ \\

& Omniv. VE
& 24.60$_{\pm0.33}$ & 25.82$_{\pm0.82}$ & 0.44$_{\pm0.06}$ & 12.96$_{\pm2.18}$
& 21.51$_{\pm2.02}$ & 20.20$_{\pm1.45}$ & 0.21$_{\pm0.03}$ & 5.25$_{\pm1.27}$ \\

& \textbf{DCAE} (ours)
& \textbf{67.35}$_{\pm0.69}$ & \textbf{28.90}$_{\pm0.92}$ & \textbf{1.00}$_{\pm0.00}$ & \textbf{28.45}$_{\pm0.91}$
& \textbf{64.25}$_{\pm0.98}$ & \textbf{30.23}$_{\pm0.73}$ & \textbf{0.93}$_{\pm0.08}$ & \textbf{26.68}$_{\pm3.69}$ \\

\bottomrule
\end{tabular}%
}
\end{table}

\begin{table}[tbp]
\centering
\caption{Comparison on MSCOCO 2014 CIL.
Best results are highlighted in \textbf{bold}.}
\label{tab:text-image-retrieval}
\resizebox{\linewidth}{!}{%
\begin{tabular}{clcccccccc}
\toprule
& \multirow{2}{*}{Method}
& \multicolumn{4}{c}{Image-to-Text}
& \multicolumn{4}{c}{Text-to-Image} \\
\cmidrule(lr){3-6}
\cmidrule(lr){7-10}
& & FA $\uparrow$ & AA $\uparrow$ & AC $\uparrow$ & ACA $\uparrow$
& FA $\uparrow$ & AA $\uparrow$ & AC $\uparrow$ & ACA $\uparrow$ \\
\midrule

\multirow{9}{*}{\rotatebox[origin=c]{90}{MSCOCO-CI}}
& OrthAlign
& 42.36$_{\pm0.00}$ & \textbf{35.52}$_{\pm0.00}$ & 0.00$_{\pm0.00}$ & 0.00$_{\pm0.00}$
& 38.62$_{\pm0.00}$ & \textbf{34.31}$_{\pm0.00}$ & 0.00$_{\pm0.00}$ & 0.00$_{\pm0.00}$ \\

& XBT
& 36.30$_{\pm4.62}$ & 31.71$_{\pm1.04}$ & 0.11$_{\pm0.10}$ & 3.59$_{\pm3.11}$
& 29.53$_{\pm7.01}$ & 27.90$_{\pm2.02}$ & 0.33$_{\pm0.17}$ & 10.23$_{\pm4.05}$ \\

& AV-CIL
& 41.56$_{\pm1.50}$ & 17.28$_{\pm0.24}$ & 0.28$_{\pm0.19}$ & 6.96$_{\pm2.26}$
& 43.75$_{\pm0.70}$ & 16.40$_{\pm0.65}$ & 0.00$_{\pm0.00}$ & 0.00$_{\pm0.00}$ \\

& NC Terminus
& 43.55$_{\pm1.75}$ & 16.78$_{\pm1.04}$ & 0.56$_{\pm0.35}$ & 10.14$_{\pm3.27}$
& 35.79$_{\pm15.19}$ & 16.19$_{\pm4.14}$ & 0.22$_{\pm0.25}$ & 5.48$_{\pm6.02}$ \\

& MKP-Adapter
& 17.25$_{\pm1.13}$ & 9.12$_{\pm0.41}$ & 0.22$_{\pm0.19}$ & 1.62$_{\pm1.40}$
& 9.29$_{\pm4.09}$ & 5.50$_{\pm0.87}$ & 0.11$_{\pm0.19}$ & 0.47$_{\pm0.81}$ \\

& IAM-CL$^2$R
& 9.05$_{\pm0.23}$ & 8.83$_{\pm0.08}$ & 0.50$_{\pm0.33}$ & 4.44$_{\pm2.96}$
& 10.18$_{\pm0.26}$ & 9.70$_{\pm0.10}$ & 0.44$_{\pm0.19}$ & 4.37$_{\pm1.77}$ \\

& NPT
& 44.60$_{\pm3.46}$ & 16.87$_{\pm3.74}$ & 0.39$_{\pm0.38}$ & 7.59$_{\pm7.96}$
& 42.55$_{\pm2.33}$ & 14.57$_{\pm0.34}$ & 0.61$_{\pm0.10}$ & 7.13$_{\pm2.22}$ \\

& Omniv. VE
& 43.98$_{\pm1.59}$ & 24.96$_{\pm0.67}$ & 0.89$_{\pm0.10}$ & 26.08$_{\pm1.22}$
& 43.25$_{\pm1.40}$ & 21.45$_{\pm1.44}$ & 0.89$_{\pm0.10}$ & 24.83$_{\pm1.86}$ \\

& DCAE (ours)
& \textbf{50.88}$_{\pm0.22}$ & 27.59$_{\pm1.15}$ & \textbf{1.00}$_{\pm0.00}$ & \textbf{27.24}$_{\pm1.64}$
& \textbf{52.24}$_{\pm1.05}$ & 27.87$_{\pm0.99}$ & \textbf{0.94}$_{\pm0.10}$ & \textbf{25.21}$_{\pm1.98}$ \\

\bottomrule
\end{tabular}%
}
\end{table}

%% file: content/tables/main_ablation.tex
\begin{table}[tb]
\centering
\caption{Ablation studies for each
component of our method. Ablations are done on AVE-CI.}
\label{tab:ablation-comp}
\resizebox{\linewidth}{!}{%
\begin{tabular}{lcccccccc}
\toprule
\multirow{2}{*}{Configuration}
& \multicolumn{4}{c}{Audio-to-Image}
& \multicolumn{4}{c}{Image-to-Audio} \\
\cmidrule(lr){2-5}
\cmidrule(lr){6-9}
& FA $\uparrow$
& AA $\uparrow$
& AC $\uparrow$
& ACA $\uparrow$
& FA $\uparrow$
& AA $\uparrow$
& AC $\uparrow$
& ACA $\uparrow$ \\
\midrule

CE only
& 74.94
& 27.79
& 0.17
& 3.09
& 82.60
& 32.83
& 0.00
& 0.00 \\

\hspace{5pt} + ETF alignment
($\mathcal{L}_{\text{ETF}}$)
& 75.52
& 34.68
& 0.50
& 12.91
& 83.67
& 44.14
& 0.83
& 34.12 \\

\hspace{5pt} + Sup. Con. Distil.
($\mathcal{L}_{\text{SupCon}}$)
& 75.21
& 35.36
& 0.50
& 16.79
& 83.73
& 46.27
& 0.83
& 37.18 \\

\hspace{5pt} + Relational matching
($\mathcal{L}_{\text{Rel}}$)
& 76.31
& 38.51
& 0.67
& 20.60
& 77.01
& 46.02
& 1.00
& 41.02 \\

\hspace{5pt} + Residual block
(full DCAE)
& 78.01
& 41.78
& 0.83
& 34.32
& 84.85
& 49.28
& 1.00
& 45.37 \\

\bottomrule
\end{tabular}%
}
\end{table}

%% file: content/chapters/6_conclusions.tex
\section{Conclusion}

{We introduced DCAE, a framework for class-incremental cross-modal retrieval with encoder replacements. Lightweight residual adapters map frozen backbone features into a shared normalized representation space, where fixed simplex-ETF class prototypes provide a common reference across modalities and encoder versions. Relational matching encourages preservation of backbone relationships, while supervised contrastive distillation and replay encourage consistency with historical representations. Our analysis gives sufficient conditions for backward compatibility in class-conditional expected cosine distance under imperfect prototype alignment. Experiments on AVE-CI, VGGSound-CI, and a class-based MSCOCO protocol show higher final retrieval accuracy than the evaluated baselines, while compatibility matrices assess retrieval against previous galleries. The limitations and future directions are discussed in \cref{supsec:limitations}. These findings support organizing evolving encoders around a persistent geometric reference to maintain comparability with previously indexed representations.}

%% file: content/chapters/999_appendix.tex
\section{Notations}
\label{supsec:notations}
The notations used in this work are summarized in \cref{tab:notation}.
\input{content/tables/notations}

\section{Comparison with Existing Methods}
\label{supsec:comparison-novelty}

\cref{tab:methods-comp} positions DCAE with respect to the methods discussed in \cref{sec:related} along the three axes of our setting. \textit{Cross Modality} indicates that the method operates on data from more than one modality, \eg audio--visual or image--text. \textit{Class Incremental} indicates sequential learning over disjoint class sets, with at most a bounded replay memory of earlier tasks. \textit{Encoder Replacement} indicates that the encoder can be replaced by a different pretrained model, possibly with a different architecture, while embeddings computed by the previous model remain in use; sequential fine-tuning of the same encoder does not satisfy this criterion. Each method listed in \cref{tab:methods-comp} covers at most two of the three axes; DCAE addresses all three jointly.

 \input{content/tables/methods_comp}

\section{Compatibility Analysis}
\label{supsec:proofs}

\subsection{Relational Distortion and Within-Class Variation}
\label{supsec:rel-variation}

For two independent inputs from class $y$, let $d_z=\|\bm z_i-\bm z_j\|_2$ and $d_h=\|\bm h_i-\bm h_j\|_2$, using paired, normalized adapter and backbone representations for each input.
Define the population relational distortion $\eta_y^2=\mathbb E[(d_z-d_h)^2]$ and the backbone within-class variation $\rho_y^{\mathcal H}$.
For independent unit-normalized samples,
\[
\mathbb E[d_z^2] =2\mathbb E\|\bm z\|_2^2-2\|\mathbb E[\bm z]\|_2^2=2\rho_y, \qquad \mathbb E[d_h^2]=2\rho_y^{\mathcal H}.
\]
Consequently,
\begin{align}
|\rho_y-\rho_y^{\mathcal H}| &=\frac12\left|\mathbb E[(d_z-d_h)(d_z+d_h)]\right| \nonumber\\
&\le\frac12\eta_y\sqrt{\mathbb E[(d_z+d_h)^2]} \nonumber\\
&\le\eta_y\sqrt{\rho_y+\rho_y^{\mathcal H}} \le\sqrt2\,\eta_y.
\label{eq:proof-rel-variation}
\end{align}
The inequalities use Cauchy--Schwarz, $(a+b)^2\le2a^2+2b^2$, and $\rho_y,\rho_y^{\mathcal H}\le1$.
Thus small within-class relational distortion limits changes in within-class variation.
The minibatch loss estimates distortion over its sampled pairs.

\subsection{Supervised Contrastive Distillation and Changes in Class Means}
\label{supsec:supcon-drift}

Suppress the modality index and let $\widetilde{\bm m}_y=\mathbb E[\widetilde{\bm z}_y]$ be the stored target mean for class $y$.
Under independent class-conditional sampling, the expected positive similarity is $A_y=\mathbb E[(\bm z_y^{(t)})^\top\widetilde{\bm z}_y] =(\bm m_y^{(t)})^\top\widetilde{\bm m}_y$.
With tildes also denoting stored-target alignment, offset, and variation,
\begin{align}
\|\bm m_y^{(t)}-\widetilde{\bm m}_y\|_2^2 &=2-\rho_y^{(t)}-\widetilde\rho_y-2A_y \nonumber\\
&=(\alpha_y^{(t)}-\widetilde\alpha_y)^2 +\|\bm b_y^{(t)}-\widetilde{\bm b}_y\|_2^2.
\label{eq:supcon-drift}
\end{align}
The first equality uses $\|\bm m\|_2^2=1-\rho$; the second follows from orthogonality to the shared prototype.
For fixed $\rho_y^{(t)}$ and $\widetilde\rho_y$, increasing $A_y$ reduces mean displacement.
This explains the role of positive similarities without identifying the full contrastive objective with mean-distance minimization.
At each incremental step, the stored targets define the previous-step reference distribution.

\subsection{Proof of the Compatibility Proposition}
\label{supsec:compatibility}

We prove \cref{prop:compat} for fixed steps $s<t$ and modalities $q,g$.
Query means at both steps are defined on the same class-conditional input distributions, and the gallery distribution and its step-$s$ mapping remain fixed.
Evaluated classes need not have been used for training at step $s$.
Each evaluated class is associated with the same prototype at both steps, including when assessing the earlier mapping before that class was introduced for training.

\begin{proof}
Conditional independence gives
\begin{equation}
d_{cj}^{\,r} =1-\mathbb E[\bm z_{c,q}^{(r)}]^\top \mathbb E[\bm z_{j,g}^{(s)}] =1-(\bm m_c^{(r)})^\top\bar{\bm m}_j, \qquad r\in\{s,t\}.
\label{eq:proof-factorization}
\end{equation}
Since the gallery mean is unchanged,
\begin{align}
\Delta d_{cj} &=-(\bm m_c^{(t)}-\bm m_c^{(s)})^\top\bar{\bm m}_j \nonumber\\
&=-\Delta\alpha_c\bar\alpha_j\bm\mu_c^\top\bm\mu_j -\Delta\alpha_c\bm\mu_c^\top\bar{\bm b}_j -\Delta\bm b_c^\top\bar{\bm m}_j.
\label{eq:prop-identity}
\end{align}
The three terms are the prototype-alignment contribution and its interactions with the gallery and query offsets.

For $j=c$, both $\bar{\bm b}_c$ and $\Delta\bm b_c=\bm b_c^{(t)}-\bm b_c^{(s)}$ are orthogonal to $\bm\mu_c$.
Therefore,
\begin{align}
\Delta d_{cc} &=-\Delta\alpha_c\bar\alpha_c -\Delta\bm b_c^\top\bar{\bm b}_c \nonumber\\
&\le-\Delta\alpha_c\bar\alpha_c +\|\Delta\bm b_c\|_2\bar\varepsilon_c,
\end{align}
by Cauchy--Schwarz, proving \cref{eq:prop-same}.

For $j\ne c$, the simplex inner product is $-\gamma$, so
\begin{equation}
\Delta d_{cj} =\gamma\Delta\alpha_c\bar\alpha_j -\Delta\alpha_c\bm\mu_c^\top\bar{\bm b}_j -\Delta\bm b_c^\top\bar{\bm m}_j.
\end{equation}
Since $\Delta\alpha_c\ge0$ and $\|\bm\mu_c\|_2=1$,
\begin{align}
-\Delta\alpha_c\bm\mu_c^\top\bar{\bm b}_j &\ge-\Delta\alpha_c|\bm\mu_c^\top\bar{\bm b}_j| \ge-\Delta\alpha_c\bar\varepsilon_j,\\
-\Delta\bm b_c^\top\bar{\bm m}_j &\ge-\|\Delta\bm b_c\|_2\|\bar{\bm m}_j\|_2.
\end{align}
Unit normalization gives $\bar\rho_j=\mathbb E\|\bm z_{j,g}^{(s)}-\bar{\bm m}_j\|_2^2 =1-\|\bar{\bm m}_j\|_2^2$.
Combining these inequalities proves \cref{eq:prop-diff}.

A nonpositive same-class upper bound implies $d_{cc}^{\,t}\le d_{cc}^{\,s}$; a nonnegative different-class lower bound implies $d_{cj}^{\,t}\ge d_{cj}^{\,s}$.
Applying these conditions to every evaluated class pair establishes compatibility in class-conditional expectation.

When all relevant query offsets at $s,t$ and gallery offsets at $s$ vanish, \cref{eq:prop-identity} reduces to
\begin{equation}
\Delta d_{cc}=-\Delta\alpha_c\bar\alpha_c\le0, \qquad \Delta d_{cj}=\gamma\Delta\alpha_c\bar\alpha_j\ge0 \quad(j\ne c),
\end{equation}
under assumption (iii).
\end{proof}

\paragraph{Finite galleries.}
The proof also applies to a fixed finite gallery when its class means are empirical means and items are sampled uniformly and independently of the query within each class.
In particular, averaging over all pairs from two fixed class sets gives the mean-inner-product identity exactly.
This empirical statement does not require the estimated means to equal the corresponding population means.

\paragraph{Prototype capacity.}
For $\Delta\alpha_c>0$, the different-class sufficient condition is equivalently
\begin{equation}
\bar\varepsilon_j+ \frac{\|\Delta\bm b_c\|_2}{\Delta\alpha_c}\sqrt{1-\bar\rho_j} \le\frac{\bar\alpha_j}{K-1}.
\label{eq:proof-capacity-condition}
\end{equation}
With alignment and offset statistics fixed, larger prototype capacity $K$ reduces the offset effects that this bound can tolerate.
This concerns the sufficient bound: the signed interactions in \cref{eq:prop-identity} can still yield compatibility when the bound is inconclusive.
For $\Delta\alpha_c=0$, use \cref{eq:prop-diff} directly.

\section{Effect of the Training Objective on Class Geometry}
\label{supsec:empirical-validation}

We compare full DCAE with a baseline trained using
$\mathcal L_{\mathrm{CE}}+\lambda_{\mathrm{ETF}}\mathcal L_{\mathrm{ETF}}$
on the seven classes introduced in Task~1 of AVE-CI.
The baseline disables $\mathcal L_{\mathrm{Rel}}$ and
$\mathcal L_{\mathrm{SupCon}}$ while retaining classification
supervision and prototype attraction.
Our aim is to characterize how the training objective affects
the concentration of previously learned classes across updates.

For normalized query representations, we compute the mean
resultant length
\begin{equation}
\widehat R_{c,q}^{(t)}
=
\left\|\widehat{\bm m}_{c,q}^{(t)}\right\|_2,
\qquad
\widehat{\bm m}_{c,q}^{(t)}
=
\frac{1}{N_{c,q}^{(t)}}
\sum_{n=1}^{N_{c,q}^{(t)}} \bm z_{n,c,q}^{(t)},
\label{eq:empirical-mean-length}
\end{equation}
where $N_{c,q}^{(t)}$ is the number of evaluated query samples
of class $c$.
The individual representations have unit norm; the empirical
class mean is not subsequently normalized.
With within-class variation computed on the same samples using
divisor $N_{c,q}^{(t)}$, we have
$\widehat\rho_{c,q}^{(t)}=1-(\widehat R_{c,q}^{(t)})^2$.
Thus, larger $\widehat R$ indicates greater class concentration
and lower within-class variation.

Applying the class-mean decomposition in \cref{eq:mean-decomp}
to the empirical means gives
\begin{equation}
(\widehat R_{c,q}^{(t)})^2
=
(\widehat\alpha_{c,q}^{(t)})^2
+
\left\|\widehat{\bm b}_{c,q}^{(t)}\right\|_2^2.
\label{eq:empirical-concentration-decomp}
\end{equation}
Whereas $\widehat\alpha$ measures the projection onto the
assigned prototype, $\widehat R$ combines the magnitudes of
the prototype-aligned and orthogonal components of the class
mean.
We therefore use $\widehat R$ to characterize overall class
concentration independently of the direction of the class mean.
This statistic also permits comparison with the original
backbone embeddings, which are not trained against the
assigned prototypes.

\begin{table}[tbp]
\centering
\small
\setlength{\tabcolsep}{4pt}
\caption{Class concentration $\widehat R_{c,q}$ for the seven Task~1 classes of AVE-CI. Original denotes normalized backbone embeddings. $\Delta_{2-1}$ and $\Delta_{2-\mathrm{orig}}$ compare Task~2 with Task~1 and Original, respectively.}
\label{tab:class-geometry-ablation}
\begin{tabular}{lrrrrrrr}
\toprule
Class ID & \multicolumn{1}{c}{1} & \multicolumn{1}{c}{2} & \multicolumn{1}{c}{3} & \multicolumn{1}{c}{4} & \multicolumn{1}{c}{5} & \multicolumn{1}{c}{6} & \multicolumn{1}{c}{7}\\
\midrule
Original & 0.8513 & 0.7350 & 0.8688 & 0.8262 & 0.8013 & 0.7313 & 0.8074\\
\midrule
\multicolumn{8}{l}{\textit{DCAE (full objective)}}\\
Task 1 & 0.8894 & 0.7809 & 0.8925 & 0.8045 & 0.8184 & 0.7667 & 0.7250\\
Task 2 & 0.9436 & 0.8886 & 0.9119 & 0.8845 & 0.9053 & 0.8648 & 0.8461\\
$\Delta_{2-1}$ & $+0.0542$ & $+0.1077$ & $+0.0194$ & $+0.0800$ & $+0.0869$ & $+0.0981$ & $+0.1211$\\
$\Delta_{2-\mathrm{orig}}$ & $+0.0923$ & $+0.1536$ & $+0.0431$ & $+0.0583$ & $+0.1040$ & $+0.1335$ & $+0.0387$\\
\midrule
\multicolumn{8}{l}{\textit{CE + ETF}}\\
Task 1 & 0.9610 & 0.8858 & 0.8525 & 0.9062 & 0.8261 & 0.8763 & 0.8188\\
Task 2 & 0.8361 & 0.7050 & 0.6783 & 0.7964 & 0.7351 & 0.6906 & 0.7247\\
$\Delta_{2-1}$ & $-0.1249$ & $-0.1808$ & $-0.1742$ & $-0.1098$ & $-0.0910$ & $-0.1857$ & $-0.0941$\\
$\Delta_{2-\mathrm{orig}}$ & $-0.0152$ & $-0.0300$ & $-0.1905$ & $-0.0298$ & $-0.0662$ & $-0.0407$ & $-0.0827$\\
\bottomrule
\end{tabular}
\end{table}

From Task~1 to Task~2, full DCAE increases concentration for all
seven classes, whereas the CE + ETF baseline decreases it for
every class (\cref{tab:class-geometry-ablation}).
The full objective also exceeds the Original values at Task~2,
while the baseline falls below them.
This comparison supports the combined contribution of
$\mathcal L_{\mathrm{Rel}}$ and $\mathcal L_{\mathrm{SupCon}}$
to maintaining concentrated representations of previously
learned classes across this transition, beyond classification
supervision and prototype attraction.
It does not isolate the two losses individually.

These results characterize changes in class concentration.
An increase in $\widehat R$ does not by itself imply improved
prototype alignment or compatibility with old galleries,
and therefore does not establish the alignment and offset
conditions of \cref{prop:compat}.

\section{Additional Implementation Details}
\label{supsec:implement-details}

\subsection{Detailed dataset description}
\label{supsec:datasets}

We run several experiments on two audio-visual datasets, namely AVE \citep{tian2018ave} and VGGSound \citep{chen2020vggsound}. We used the class-incremental (CI) versions for both datasets, selecting the number of tasks and classes per task as proposed in \citet{pian2023audio}. The AVE-CI dataset consists of 4,134 videos, each of 10 seconds, for an approximate total of 11.5 hours of audio-visual data. It contains 28 events, divided into 4 tasks, with 7 classes per task. The VGGSound-CI is a subset of the original VGGSound, with 100 classes divided into 10 tasks, resulting in 10 classes for each task. It consists of almost 60,000 10-second videos, from which, per class, 50 samples are selected for validation and another 50 for testing. For both datasets, we consider the training split for our class-incremental learning, from which we partition 10\% as validation during the training phase. The original validation and test splits are used to define the query and gallery sets, respectively. 

For the vision-language experiments, we used MSCOCO \citep{lin2014mscoco}, which contains 82,783 training and 40,504 validation images, each paired with five human-written captions and annotated with object instances from 80 categories. Since most COCO images contain objects from several categories, we keep only the images whose instance annotations belong to a single category. The resulting dataset keeps all 80 classes, divided into 4 tasks with 20 classes per task, ordered by the original category IDs. We kept the first caption of each sample for the language branch.

\subsection{Detailed overview of our proposed method}
\label{sec:detailed_overview}

For all experiments, we employ the following frozen pre-trained backbones: for CLIP, we use the \texttt{CLIP-ViT-B32}, while the CLAP version is \texttt{CLAP-HTSAT-Fused}. For SigLIP, we use the \texttt{SigLIP2-B32-256}~\citep{tschannen2025siglip2}, and M2D-CLAP is set to the most recent version at the time of writing, which is \texttt{M2D-CLAP-ViT-B-\allowbreak 80x1001p16x16\allowbreak p16kpBpTI-\allowbreak 2025}. Finally, we use the \texttt{ImageBind-Huge} version of the model. For all backbone encoders, we precompute the embeddings and save them to disk in order to reduce the computation overhead of training the adapters. 

For each task training, we use the Adam optimizer with a learning rate of $10^{-4}$ and train for up to 250 epochs, using an early stopping mechanism if the validation loss plateaus for more than 25 epochs. We use a batch size of 64 for all of our experiments, which are conducted on a single NVIDIA RTX A6000 with 48 GB of VRAM. A full run on AVE-CI takes around 1.25 hours to complete, while on VGGSound-CI it takes approximately 3 hours to complete.

The objective function for our method is weighted as described in \cref{supsec:ablation-loss}. Additionally, we define 3 oracles, composed of encoder combinations, \ie CLIP and CLAP, SigLIP and M2D-CLAP, and finally, ImageBind.
For the oracles, we do not impose constraints and let them train only for the classification task, taking the embeddings right after they pass through the adapter. The results for the oracles are available in \cref{tab:results-oracle}.

\paragraph{Pseudocode.}

\Cref{alg:dcae-training} summarizes the training procedure. The variables \texttt{E}, \texttt{phi}, \texttt{mu}, and \texttt{M} correspond to $\mathcal E_m^{(t)}$, $\phi_m^{(t)}$, $\{\boldsymbol\mu_y\}_{y=1}^{K}$, and $\mathcal M$, respectively. The shared dimension $d$ and the $K$ prototypes remain fixed, with $d_{m,t}\le d$ and $K\le d+1$.

\begin{algorithm}[t]
\caption{DCAE training with encoder replacement.}
\label{alg:dcae-training}
\begin{lstlisting}[style=dcaepseudo]
def swap_encoder(E_new, d):
    E = freeze(E_new)       # Keep encoder weights fixed.
    phi = fresh_adapter(d)  # New weights; pad inputs to d.
    return E, phi

def continual_train(tasks, schedule, d, K, budget):
    E, phi, M = {}, {}, empty_memory()
    mu = fixed_simplex_ETF(K, d)  # Keep prototypes fixed.

    for t, D_t in enumerate(tasks, start=1):
        # Before replacing an encoder, compute replay targets
        # with the previous step's encoder and adapter.
        targets = {}
        if not M.empty():
            with no_grad():  # Targets do not change during training.
                for m in modalities:
                    H_prev = E[m](M.inputs(m))
                    targets[m] = phi[m](H_prev)

        for m in modalities:
            if t == 1 or schedule.replaces(t, m):
                E[m], phi[m] = swap_encoder(
                    schedule[t, m], d)
            # Otherwise keep the existing encoder and adapter.

        # Preserve all earlier class-to-prototype assignments.
        assign_unused_prototypes(mu, D_t.new_classes)

        for B_new in training_batches(D_t):
            # Combine new examples with replay examples.
            R = sample_replay(M)
            B = concatenate(B_new, R)
            # Both use the current encoders and adapters.
            H = {m: E[m](B.inputs(m)) for m in modalities}
            Z = {m: phi[m](H[m]) for m in modalities}
            # Full loss: only the SupCon term uses stored targets.
            # R.ids selects the targets of this replay batch.
            L = DCAE_loss(H, Z, B.labels,
                          mu, targets, R.ids)
            update_adapters_and_classification_heads(L)

        # Select examples to replay in the next task.
        M = update_memory(M, D_t, budget)

    return E, phi  # Classification heads are not used at inference.
\end{lstlisting}
\end{algorithm}

Before each task, we pass replay examples through the previous step's encoder and adapter and store the resulting representations as targets. We compute these targets before replacing any encoder or updating any adapter, and keep them fixed throughout the task. The classification, prototype-alignment, and relational losses use both new and replay examples. Supervised contrastive distillation uses only replay examples: it compares their current representations with stored targets, using other examples of the same class as positives. New examples have no previous-step targets in this procedure. The losses are combined as in \cref{eq:full-loss}. Targets are refreshed before the next task. There is no replay distillation in the first task or when the replay batch contains no same-class pairs. Adapter initialization follows \cref{sec:implementation}. The loop includes the training epochs and early stopping described above; encoder features are precomputed as described in this subsection. Class prototypes and historical gallery embeddings remain unchanged.

\input{content/tables/oracles}

\subsection{Other methods adaptation}
\label{supsec:baseline-adaptations}
Because none of the previous works is intended for our specific task, we dedicate this section to describing the necessary adaptations for each one. 
To ensure faithful reproduction of the baselines, we retained the original configuration of each baseline and only applied modifications when strictly necessary to match our novel protocol, which is fixed in terms of data split and encoder replacement, as described in \cref{sec:implementation}.
For OrthAlign \citep{sharut2026canonicalizing}, we use the training set to compute the parameters of their proposed ProcrustesAligner and apply them to obtain the final embeddings for the query and the gallery before doing the retrieval protocol. The training examples fit the alignment map, which is computed from scratch at every task, for each pair of old-new aligner. 
For XBT \citep{jang2025cross}, we first pre-trained using their proposed method, \ie LoRA on the backbone encoder with additional soft prompts, on the \texttt{Youtube-8M\_AudioSetCaps}\footnote{\url{https://huggingface.co/datasets/baijs/AudioSetCaps/tree/main/Dataset}} texts. After this step, we apply the same CIL setup, where we allow their specific adapter to train as described in their paper, \ie one epoch where only the normalization layers can be updated. For each query and gallery combination, \eg audio and image or image and audio, we only upgrade the query side.
For AV-CIL \citep{pian2023audio}, the only modification is represented by the change of task, as the model was initially intended only for audio-visual classification. While we followed their training strategy, we evaluated the trained model for retrieval. We extract the embeddings from the outputs of its two modality branches, taken before fusion.
We follow NC Terminus's fixed simplex-ETF terminus over the full label space, the misalignment loss and the distillation loss. When an encoder is replaced, the projection simply keeps training on the new embeddings since the fixed prototypes are the only thing that keeps the old and new models compatible. As proposed by the authors, we set the replay budget to 20 samples per class.
For MKP-Adapter, we follow their one adapter implementation, keeping their original architecture and specific losses. Similarly to XBT, we only adapt on the query side.
We adapted IAM-CL$^2$R to our scenario by extending the method to two modalities. For example, audio and vision have separate adapters but share the same d-Simplex, having the same target. The HOC loss is applied within each modality, and the two losses are averaged.
The adaptation of NPT keeps its two losses: language-modality collapse (LC) and multi-modality isomorphism (MI) with the default weights. The class-name text features from each encoder are passed through the shared prompt MLP. We replace their initial few-shot protocol with our replay buffer, to better adapt the method for our task.
Finally, we port Omnivorous Vision Encoder from the DINOv2 backbone to our respective encoders, at each step, which we use as the frozen teacher, with our modalities replacing the RGB, Depth and Segmentation. We use the proposed four trainable ViT blocks, shared by both modalities, with the role of RGB taken by the query modality.

\section{Ablations}
\label{supsec:ablation}

\subsection{Individual Loss Ablation}
\label{supsec:loss-individual-ablation}
\input{content/tables/individual-loss-ablations}

The individual loss ablations in \cref{tab:ablation-comp-indiv} provide additional insights into their respective contributions. ETF alignment plays a particularly important role in preserving cross-version compatibility, as removing it from the complete loss reduces AC from 0.83 to 0.50 and from 1.00 to 0.33 in the two retrieval directions, respectively. Relational matching and supervised contrastive distillation further strengthen compatibility, particularly in terms of ACA, while supervised contrastive distillation provides complementary improvements in retrieval performance.

\subsection{Loss Weights Ablation}
\label{supsec:ablation-loss}

We evaluate the impact of the different components of our loss function by conducting ablation studies for each of the weighting coefficients. The results can be consulted in \cref{tab:ablation-etf,tab:ablation-rel,tab:ablation-distil}.

The loss-weight ablations characterize the balance between prototype alignment, preservation of backbone relationships, and supervised contrastive distillation.
The ablated value range for $\lambda_\text{ETF}$ is selected to be high because we empirically observe that the value for $\mathcal{L}_\text{ETF}$ rapidly decreases during the first few steps. For all the main experiments, because we have the best, or second-best, value, we set $\lambda_\text{ETF} = 100$. For $\lambda_\text{Rel}$, we observe overall stability, with small improvements when increasing the value for this parameter. As such, following the results obtained in the I2A task, we choose $\lambda_\text{Rel}=1.0$ for the rest of the experiments.
Because of the massive drop in accuracy when reducing the replay memory size, we additionally studied the effects of the weight for our distillation loss, presented in \cref{tab:ablation-distil}, where higher weights cause performance degradation, most likely due to the model not being plastic enough to learn new classes effectively.

\input{content/tables/ablations}

\subsection{Dependency on buffer size}
\label{supsec:buffer-size}
\input{content/tables/buffer-size}

In real scenarios, maintaining a large replay buffer of raw data creates several problems for a large-scale retrieval system. The main issues are related to storage and privacy constraints, especially under stricter regulations. 
To assess dependence on retained data, we vary the replay budget
for both our method and XBT, available in \cref{tab:buffer-size}. Despite our drop in performance, which is expected in a replay-free scenario, our method still achieves the best results, some of which are higher than the replay-based method compared in the main manuscript, \cref{tab:results-ave}. Moreover, from these results, we can see that keeping only 100 samples as a fixed budget memory reduces the catastrophic forgetting problem. 

We would like to propose two
possible research directions
starting from this concern, and present them as possible future works: (i) storing vertex-adjacent synthetic features rather than samples, which the fixed geometry of the ETF makes more tractable, and (ii) the redesign of $\mathcal{L}_\text{SupCon}$ with a prototype-anchored distillation term, which would remove the retention requirements at the cost of intra-class structure.

\begin{figure}[tb]
    \centering
    \includegraphics[width=\linewidth]{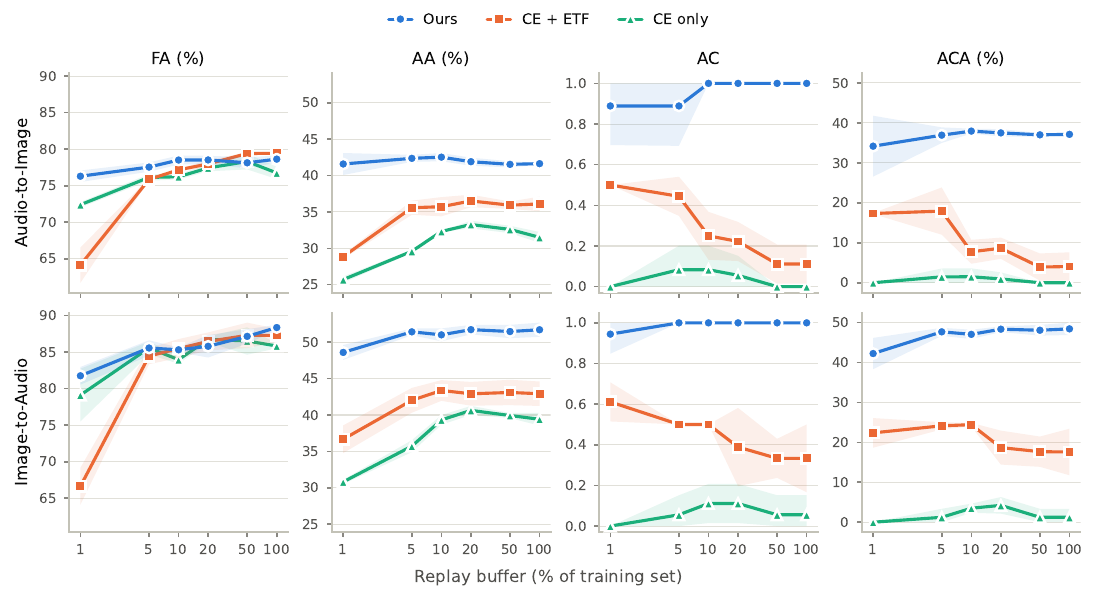}
    \caption{Replay buffer size ablation results for
    the full DCAE method, the CE + ETF baseline,
    and the CE-only baseline.}
    \label{fig:mem-buff-ablate-combined}
\end{figure}

We investigate the impact of replay buffer size on retrieval performance and backward compatibility using the AVE-CI dataset in \cref{fig:mem-buff-ablate-combined}. We compare our full DCAE method against two simplified configurations, CE-only and CE + ETF alignment, across both Audio-to-Image and Image-to-Audio retrieval. We vary the replay buffer from 1\% to 100\% of the training set and evaluate all configurations using FA, AA, AC, and ACA measured on CMC@1.

DCAE consistently achieves substantially higher AA, AC, and ACA across all memory budgets and both retrieval directions, demonstrating its robustness even with limited replay memory. Notably, DCAE reaches perfect compatibility (AC = 1.0) with only 10\% replay memory and maintains it as the buffer increases. Although CE + ETF achieves competitive FA at larger memory budgets, its compatibility deteriorates as memory increases, resulting in considerably lower ACA. These findings highlight that simply increasing replay memory or introducing ETF alignment is insufficient to preserve backward compatibility, emphasizing the importance of the complete DCAE formulation.

\subsection{Batch-Size Sensitivity of Supervised Contrastive Distillation}
\label{supsec:supcon-stability}
\input{content/tables/supcon-batchsize}

We evaluate sensitivity to training batch size because the supervised contrastive distillation loss depends on the
availability of same-class positives and on the composition of the replay examples in each minibatch. \Cref{tab:batchsize-abl} reports the final accuracy (FA) and average compatibility (AC) for several batch sizes.
The reported results show no monotonic decrease in FA as batch size is reduced. However, fixed class prototypes do not make the distillation objective independent of minibatch composition.

\subsection{Sensitivity to the number of Simplex-ETF vertices}
\label{supse:kdim_abl}
\input{content/tables/kdim-abl}

We conduct an additional ablation study to investigate the sensitivity of DCAE to the number of vertices in the predefined Simplex-ETF. Since AVE-CI comprises 28 classes, setting $K=28$ results in a simplex with exactly one vertex assigned to each class. However, increasing $K$ introduces unassigned vertices, which can accommodate additional classes in future incremental learning stages without modifying the predefined prototype structure. Our findings are illustrated in \cref{tab:k_ablation}.

The results demonstrate that DCAE is largely insensitive to the choice of $K$. For Audio-to-Image retrieval, FA (77.00–77.88), AA (42.41–42.74), AC (0.83–0.89), and ACA (31.39–33.92) exhibit only minor variations across the selected values.
Similarly, for Image-to-Audio retrieval, DCAE maintains perfect backward compatibility (AC = 1.00) across all evaluated configurations, while AA (49.29–50.61) and ACA (44.97–47.10) remain stable. These findings indicate that the Simplex-ETF can be configured with additional vertices to accommodate future classes, subject to the embedding dimensionality \(d\), without introducing a measurable degradation in retrieval performance or backward compatibility for previously observed classes.

\subsection{Instance-level Metrics}
\label{supsec:instance-metrics}
\input{content/tables/more-metrics-instance}

We complement our class-level evaluation with a finer-grained cross-modal retrieval based on recall at rank 10, denoted by R@10. Unlike class-level metrics, we define R@10 as an instance-level metric, \ie  it requires the corresponding ground-truth instance to appear among the top 10 retrieved results. We extend our incremental evaluation protocol to this setting by computing FA, AA, AC, and ACA using R@10 as the underlying retrieval metric, while preserving their original definitions.  As shown in \cref{tab:ave-r10-results}, DCAE consistently outperforms all baselines across both retrieval directions and all four metrics. In particular, DCAE achieves FA scores of 28.80 and 36.46, alongside ACA scores of 13.01 and 17.81 for Audio-to-Image and Image-to-Audio retrieval, respectively. These findings demonstrate that DCAE's improvements extend beyond class-level discrimination to fine-grained instance-level retrieval.

\section{Limitations}
\label{supsec:limitations}

While the DCAE framework demonstrates advancements under class-incremental cross-modal retrieval with encoder replacements, some limitations remain, offering possible future directions for research.

Firstly, we want to address the capacity of the Simplex-ETF prior, which is the core of our geometric stability. However, since the dimensionality of it directly affects the number of equidistant prototypes, \ie $K \leq d+1$, in scenarios involving extreme scale incremental learning, \eg thousands of classes, this parameter needs to increase proportionally to still maintain its property.

The dependence on backbone discriminability is another limitation of our work. DCAE adopts an approach based on keeping the backbone encoder frozen and training only lightweight adapters. 
Freezing the backbones avoids backbone fine-tuning, but the adapters depend on the information retained in the pretrained features, ultimately limiting the system's performance.
This is especially the case when considering our $\mathcal{L}_\text{Rel}$ loss, which represents a trade-off with $\mathcal{L}_\text{ETF}$ between the representation power of the encoder and the stability of the Simplex structure.

Finally, our best reported results use replay, although \cref{fig:mem-buff-ablate-combined} and \cref{tab:buffer-size} demonstrate strong performance with limited replay budgets. Retaining these examples introduces a storage requirement that may limit deployment under severe storage constraints. Replay uses only training examples; query and gallery items are excluded. Backward compatibility allows encoder upgrades without accessing or re-encoding the original gallery data, supporting deployments where users’ raw gallery items cannot be retained or reused. The remaining requirement is the ability to retain a bounded subset of training examples.

\section{CMC Matrices for AVE-CI}
\label{supsec:cmc-ave}

The non-incremental reference results on the AVE dataset are available in \cref{tab:non-cil-upperbounds}. We also present the zero-shot capabilities, where the backbone encoder performs the retrieval on its own, without any adapter on top. These results serve as a good approximation for the upper bounds inside the CIL context.
The detailed CMC matrices for all studied methods on the AVE-CI dataset are available in \cref{fig:clipclap-upperbound,fig:m2dclapsiglip-upperbound,fig:imagebind-upperbound,fig:swapenc-cmc,fig:gupta-cmc,fig:pian-cmc,fig:jang-cmc,fig:ncterm-cmc,fig:mkp-cmc,fig:iamcl2r-cmc,fig:npt-cmc,fig:omnivorous-cmc}. 

\input{content/tables/upper-bounds-non-cil-ave}
\input{content/chapters/supp/cmc-matrix-ave}

\section{CMC Matrices for VGGSound-CI}
\label{supsec:cmc-vgg}

The non-incremental reference results on the VGGSound dataset are available in \cref{tab:non-cil-upperbounds-vgg}, following the same protocol as for the AVE dataset. The detailed CMC matrices for all studied methods on the VGGSound-CI dataset are available in \cref{fig:clipclap-upperbound-vgg,fig:m2dclapsiglip-upperbound-vgg,fig:imagebind-upperbound-vgg,fig:swapenc-cmc-vgg,fig:gupta-cmc-vgg,fig:pian-cmc-vgg,fig:jang-cmc-vgg,fig:ncterm-cmc-vgg,fig:mkp-cmc-vgg,fig:iamcl2r-cmc-vgg,fig:npt-cmc-vgg,fig:omnivorous-cmc-vgg}. 

\input{content/tables/upper-bounds-non-cil-vgg}
\input{content/chapters/supp/cmc-matrix-vgg}

\section{{CMC Matrices for MSCOCO-CI}}
\label{supsec:cmc-coco}

The non-incremental reference results on the MSCOCO dataset are available in \cref{tab:non-cil-upperbounds-coco}. The detailed CMC matrices for all studied methods on the MSCOCO-CI dataset are available in 
\cref{fig:ours-cmc-coco,fig:gupta-cmc-coco,fig:pian-cmc-coco,fig:jang-cmc-coco,fig:ncterm-cmc-coco,fig:mkp-cmc-coco,fig:iamcl2r-cmc-coco,fig:npt-cmc-coco,fig:omnivorous-cmc-coco}.

\input{content/tables/upper-bound-non-cil-coco}
\input{content/chapters/supp/cmc-matrix-coco}

%% file: content/tables/notations.tex
\begin{table}[!ht]
\centering
\small
\caption{Summary of notation and definitions.}
\label{tab:notation}
\label{tab:notation-geometry}
\begin{tabular}{@{}>{\raggedright\arraybackslash}p{0.3\linewidth}>{\raggedright\arraybackslash}p{\dimexpr0.66\linewidth-2\tabcolsep\relax}@{}}
\toprule
\textbf{Symbol} & \textbf{Description} \\
\midrule
$x,x_m$ & Input and modality-specific input. \\
{$y,c,j$} & {Class labels in the geometric analysis.} \\
{$m,m_q,m_g$} & {Modality, query modality, and gallery modality.} \\
{$q,g,a$} & {Query/gallery identifiers; $a\in\{q,g\}$.} \\
{$\mathcal T,T^{(t)},N$} & {Task sequence, task $t$, and number of tasks.} \\
{$t,s,r, \tau$} & {Update steps, with $s<t$ and $r\in\{s,t\}$.} \\
{$\mathcal Y^{(t)}$} & {Classes introduced for training at task $t$.} \\
$\mathcal B^{(t)},\mathcal M$ & Training minibatch and replay memory. \\
{$\mathcal E_m^{(t)},\phi_m^{(t)}$} & {Frozen backbone and adapter for modality $m$ at step $t$.} \\
{$f_m^{(t)}$} & {Representation mapping $\phi_m^{(t)}(\mathcal E_m^{(t)})$.} \\
{$\mathcal Z\subseteq\mathbb S^{d-1}$} & {Shared representation space on the unit sphere.} \\
{$d,d_{m,t}$} & {Shared-space and backbone feature dimensions.} \\
{$\bm z_{i,m}^{(t)},\bm h, \bm{\bar{h}}$} & {Normalized adapter output, backbone feature and zero-padded backbone feature.} \\
{$\mathcal Q^{(t)},\mathcal G^{(s)}$} & {Query and gallery sets encoded at $t$ and $s$.} \\
$\mathbb E[\cdot]$ & Expectation operator. \\
$D_{\cos}$ & {Cosine distance: $1-\bm u^\top\bm v$ for unit vectors.} \\
{$\mathrm H_m^{(t)},\mathrm Z_m^{(t)},n$} & {Backbone/output feature matrices and row count.} \\
{$D(\cdot)$} & {Pairwise Euclidean distance matrix.} \\
{$K,\bm\mu_y$} & {Prototype capacity and fixed unit class prototype.} \\
$\gamma$ & {Simplex separation: $\bm\mu_c^\top\bm\mu_j=-\gamma=-1/(K-1)$ for $c\ne j$.} \\
{$\bm m_y, \bm m_{y,a}$} & {Class mean and domain-specific class mean.} \\
{$\alpha_y,\bm b_y$} & {Prototype alignment and orthogonal mean offset.} \\
{$\rho_y$} & {Within-class variation: $1-\|\bm m_y\|_2^2$.} \\
{$\ell_y$} & {Class-conditional prototype-alignment loss: $2-2\alpha_y$.} \\
{$\bm m_c^{(r)},\bar{\bm m}_j$} & {Query mean at $r$. Bars mark fixed gallery statistics.} \\
{$\Delta\alpha_c,\Delta\bm b_c$} & {Query alignment and offset changes from $s$ to $t$.} \\
{$\bar\varepsilon_j$} & {Gallery offset magnitude: $\|\bar{\bm b}_j\|_2$.} \\
{$d_{cj}^{\,r},\Delta d_{cj}$} & {Expected query--gallery distance and its change.} \\
{$\widetilde{\bm z}_{i,m},\widetilde{\bm m}_y$} & {Stored replay feature and class mean; tildes mark stored-target statistics.} \\
{$A_y$} & {Expected positive similarity: $(\bm m_y^{(t)})^\top\widetilde{\bm m}_y$.} \\
{$d_z,d_h$} & {Same-class distances in adapter/backbone spaces.} \\
{$\eta_y,\rho_y^{\mathcal H}$} & {Root mean squared relational distortion and backbone within-class variation.} \\
{$N_{c,q}^{(t)},\widehat{\bm m}_{c,q}^{(t)}$} & {Class sample count and empirical query mean.} \\
{$\widehat R_{c,q}^{(t)}$} & {Mean resultant length $\|\widehat{\bm m}_{c,q}^{(t)}\|_2$; hats mark empirical statistics.} \\
{$\mathcal L_{\mathrm{ETF}},\mathcal L_{\mathrm{Rel}},\mathcal L_{\mathrm{SupCon}}$} & {Prototype-alignment, relational matching, and supervised contrastive distillation losses.} \\
{$\lambda_{\mathrm{ETF}},\lambda_{\mathrm{Rel}},\lambda_{\mathrm{SupCon}}$} & {Auxiliary loss weights.} \\
{$\mathcal L_{\mathrm{CE}},\mathcal L$} & {Cross-entropy and complete objective.} \\
$r_m^{(t)}(\cdot)$ & Residual MLP \\
{$W_i,\sigma$} & {Layer-$i$ weight matrix and activation function.} \\
\bottomrule
\end{tabular}
\end{table}

%% file: content/tables/methods_comp.tex
\begin{table}[htbp]
\centering
\caption{Comparison with previous methods along the three axes of our setting. \xmark~denotes an absent criterion and \cmark~a present one. Methods evaluated in \cref{sec:implementation} are marked with $^\dagger$.}
\label{tab:methods-comp}
\begin{tabular}{lccc}
\toprule
\multirow{2}{*}{Method} & Cross & Class & Encoder \\
& Modality & Incremental & Replacement \\
\midrule
NPT$^\dagger$ \citep{zhu2023understanding} & \cmark & \xmark & \xmark \\
Omniv. VE$^\dagger$ \citep{kabra2026mixed} & \cmark & \xmark & \xmark \\
\citet{wang2021continual}                  & \cmark & \cmark & \xmark \\
AV-CIL$^\dagger$ \citep{pian2023audio}      & \cmark & \cmark & \xmark \\
DMC-OT \citep{chen2025preserving}           & \cmark & \cmark & \xmark \\
NC Terminus$^\dagger$ \citep{yang2023ncterminus} & \xmark & \cmark & \xmark \\
CL$^2$R \citep{biondi2023cl2r}              & \xmark & \cmark & \xmark \\
IAM-CL$^2$R$^\dagger$ \citep{biondi2024stationary,biondi2026stationary} & \xmark & \cmark & \cmark \\
BCT \citep{shen2021backward}                & \xmark & \xmark & \cmark \\
MixBCT \citep{liang2024mixbct}              & \xmark & \xmark & \cmark \\
XBT$^\dagger$ \citep{jang2025cross}         & \cmark & \xmark & \cmark \\
MKP-Adapter$^\dagger$ \citep{byun2026multi} & \cmark & \xmark & \cmark \\
OrthAlign$^\dagger$ \citep{sharut2026canonicalizing} & \cmark & \xmark & \cmark \\
\midrule
\textbf{DCAE (ours)}                        & \cmark & \cmark & \cmark \\
\bottomrule
\end{tabular}
\end{table}

%% file: content/tables/oracles.tex
\begin{table}[tbp]
\centering
\caption{Oracle results against our proposed method.} 
\label{tab:results-oracle}
\small
\resizebox{\linewidth}{!}{%
\begin{tabular}{clcccccccc}

\toprule
\multirow{3}{*}{Dataset} & \multirow{3}{*}{Method} & 
\multicolumn{4}{c}{Audio-to-Image} &
\multicolumn{4}{c}{Image-to-Audio}  \\
\cmidrule(lr){3-6} \cmidrule(lr){7-10}
& & FA $\uparrow$ & AA $\uparrow$ & AC $\uparrow$ & ACA $\uparrow$ & FA $\uparrow$ & AA $\uparrow$ & AC $\uparrow$ & ACA $\uparrow$  \\
\midrule

\multirow{4}{*}{\rotatebox[origin=c]{90}{AVE-CI}}
& Oracle 1 
& $30.70_{\pm0.50}$ & $22.53_{\pm0.34}$ & $0.50_{\pm0.10}$ & $16.55_{\pm2.12}$ 
& $48.44_{\pm0.55}$ & $30.83_{\pm0.26}$ & $0.33_{\pm0.17}$ & $10.97_{\pm3.85}$ \\

& Oracle 2 
& $63.47_{\pm1.35}$ & $43.92_{\pm0.05}$ & $0.83_{\pm0.00}$ & $33.25_{\pm0.37}$ 
& $68.41_{\pm1.97}$ & $42.66_{\pm0.24}$ & $0.89_{\pm0.10}$ & $34.68_{\pm5.00}$ \\

& Oracle 3 
& $70.31_{\pm1.64}$ & $55.00_{\pm0.97}$ & $1.00_{\pm0.00}$ & $56.96_{\pm1.45}$  
& $74.48_{\pm1.11}$ & $53.23_{\pm0.16}$ & $1.00_{\pm0.00}$ & $52.32_{\pm0.34}$ \\ 

& {DCAE} (ours)
& $77.47_{\pm0.62}$ & $41.57_{\pm0.71}$ & $0.83_{\pm0.16}$ & $30.95_{\pm4.61}$
& $84.29_{\pm1.34}$ & $48.52_{\pm0.47}$ & $0.94_{\pm0.09}$ & $41.48_{\pm4.90}$ \\

\midrule

\multirow{4}{*}{\rotatebox[origin=c]{90}{VGG-CI}}

& Oracle 1 
& $31.96_{\pm1.30}$ & $23.02_{\pm0.12}$ & $0.47_{\pm0.07}$ & $7.23_{\pm1.21}$
& $33.51_{\pm0.50}$ & $22.31_{\pm0.23}$ & $0.33_{\pm0.08}$ & $8.64_{\pm1.65}$ \\

& Oracle 2 
& $43.92_{\pm0.98}$ & $28.16_{\pm0.09}$ & $0.50_{\pm0.08}$ & $11.99_{\pm1.91}$
& $38.49_{\pm0.68}$ & $24.97_{\pm0.10}$ & $0.33_{\pm0.06}$ & $5.21_{\pm1.34}$ \\

& Oracle 3 
& $36.76_{\pm0.56}$ & $30.13_{\pm0.09}$ & $0.49_{\pm0.04}$ & $13.00_{\pm1.03}$
& $42.06_{\pm1.01}$ & $31.01_{\pm0.49}$ & $0.49_{\pm0.02}$ & $16.44_{\pm1.02}$ \\

& {DCAE} (ours)
& $67.35_{\pm0.69}$ & $28.90_{\pm0.92}$ & $1.00_{\pm0.00}$ & $28.45_{\pm0.91}$
& $64.25_{\pm0.98}$ & $30.23_{\pm0.73}$ & $0.93_{\pm0.08}$ & $26.68_{\pm3.69}$ \\

\bottomrule
\end{tabular}
}
\end{table}

%% file: content/tables/individual-loss-ablations.tex
\begin{table}[tb]
\centering
\caption{Ablation studies for our composed loss.
We use \xmark~to denote a removed loss component,
while \cmark~denotes a retained one. The ablations are done on the AVE-CI dataset.}
\label{tab:ablation-comp-indiv}
\resizebox{\linewidth}{!}{%
\begin{tabular}{ccccccccccc}
\toprule
\multicolumn{3}{c}{Components}
& \multicolumn{4}{c}{Audio-to-Image}
& \multicolumn{4}{c}{Image-to-Audio} \\
\cmidrule(lr){1-3}
\cmidrule(lr){4-7}
\cmidrule(lr){8-11}
$\mathcal{L}_{\text{ETF}}$
& $\mathcal{L}_{\text{Rel}}$
& $\mathcal{L}_{\text{SupCon}}$
& FA $\uparrow$
& AA $\uparrow$
& AC $\uparrow$
& ACA $\uparrow$
& FA $\uparrow$
& AA $\uparrow$
& AC $\uparrow$
& ACA $\uparrow$ \\
\midrule

\xmark & \xmark & \xmark
& 74.94
& 27.79
& 0.17
& 3.09
& 82.60
& 32.83
& 0.00
& 0.00 \\

\xmark & \xmark & \cmark
& 78.64 & 30.27 & 0.17 & 7.83
& 74.84 & 38.84 & 0.00 & 0.00 \\

\xmark & \cmark & \xmark
& 72.84 & 30.93 & 0.33 & 14.05
& 79.99 & 42.90 & 0.00 & 0.00 \\

\cmark & \xmark & \xmark
& 75.52
& 34.68
& 0.50
& 12.91
& 83.67
& 44.14
& 0.83
& 34.12 \\

\xmark & \cmark & \cmark
& 68.49 & 39.45 & 0.50 & 23.11
& 79.41 & 49.85 & 0.33 & 27.28 \\

\cmark & \xmark & \cmark
& 77.19 & 38.37 & 0.67 & 23.70
& 83.15 & 49.50 & 0.83 & 39.82 \\

\cmark & \cmark & \xmark
& 77.43 & 39.61 & 0.67 & 35.51
& 82.15 & 48.95 & 0.83 & 40.58 \\

\midrule
\cmark & \cmark & \cmark
& 78.01 & 41.78 & 0.83 & 34.32
& 84.85 & 49.28 & 1.00 & 45.37 \\

\bottomrule
\end{tabular}%
}
\end{table}

%% file: content/tables/ablations.tex
\begin{table}[tbp]
\centering
\caption{Ablation studies on the effect of the $\lambda_\text{ETF}$. All reported values represent the FA score.} 
\label{tab:ablation-etf}
\small
\begin{tabular}{ccccccccccc}
\toprule
$\lambda_\text{ETF}$ & 0.1 & 1 & 10 & 25 & 50 & 100 & 250 & 500 & 1000 & 5000 \\ 
\midrule
Audio-to-Image & 69.86 & 64.14 & 72.32 & 75.21 & 74.33 & \underline{76.68} & \textbf{76.79} & 75.65 & 74.47 & 74.49 \\

Image-to-Audio & 82.45 & 83.75 & 81.11 & 82.09 & \underline{84.36} & \textbf{85.55} & 83.58 & 82.85 & 82.76 & 82.67 \\

\bottomrule
\end{tabular}
\end{table}

\begin{table}[tbp]
\centering
\caption{Ablation studies on the effect of the $\lambda_\text{Rel}$. All reported values represent the FA score.} 
\label{tab:ablation-rel}
\small
\begin{tabular}{ccccccccccc}
\toprule
$\lambda_\text{Rel}$ & 0.1 & 0.2 & 0.3 & 0.4 & 0.5 & 0.6 & 0.7 & 0.8 & 0.9 & 1.0 \\ 
\midrule
Audio-to-Image & 76.16 & 76.46 & 76.04 & \underline{76.86} & \textbf{76.95} & 76.09 & 75.79 & 76.40 & 76.52 & 76.52 \\

Image-to-Audio & 84.64 & 84.43 & 84.77 & 83.76 & 79.47 & 84.00 & 84.79 & 83.67 & \textbf{85.71} & \underline{85.34} \\

\bottomrule
\end{tabular}
\end{table}

\begin{table}[tb]
\centering
\caption{Ablation studies on the effect of the $\lambda_\text{SupCon}$. All reported values represent the FA score.} 
\label{tab:ablation-distil}
\small
\begin{tabular}{ccccccccccc}
\toprule
$\lambda_\text{SupCon}$ & 0.1 & 0.2 & 0.3 & 0.4 & 0.5 & 0.6 & 0.7 & 0.8 & 0.9 & 1.0 \\ 

\midrule
Audio-to-Image & \textbf{76.95} & 70.38 & \underline{73.39} & 70.92 & 71.72 & 72.35 & 66.45 & 67.97 & 64.36 & 55.69 \\

Image-to-Audio & \textbf{85.83} & 77.89 & 82.51 & \underline{83.36} & 78.13 & 64.26 & 76.43 & 74.94 & 72.60 & 68.89 \\

\bottomrule
\end{tabular}
\end{table}

%% file: content/tables/buffer-size.tex
\begin{table}[tb]
\centering
\caption{Effect of the replay buffer size on AVE-CI. We compare exemplar-free training,
fixed-count buffers, and buffers sized proportionally to the task data.
$\dagger$ denotes the setting reported in \cref{tab:results-ave}.
}
\label{tab:buffer-size}
\small
\setlength{\tabcolsep}{8pt}
\begin{tabular}{lcccc}
\toprule
\multirow{2}{*}{Replay buffer} & \multicolumn{2}{c}{Audio-to-Image} & \multicolumn{2}{c}{Image-to-Audio} \\
\cmidrule(lr){2-3} \cmidrule(lr){4-5}
 & FA $\uparrow$ & AC $\uparrow$ & FA $\uparrow$ & AC $\uparrow$ \\
\midrule
& \multicolumn{4}{c}{\textit{XBT}} \\
\quad None                    & 18.82 & 0.33 & 17.21 & 0.50 \\
\quad 100 examples           & 18.36 & 0.33 & 16.58 & 0.33 \\
\quad 500 examples           & 17.68 & 0.50 & 19.39 & 0.50 \\
\quad 10\% of data$^\dagger$  & 17.37 & 1.00 & 15.09 & 0.83 \\
\midrule
& \multicolumn{4}{c}{\textit{DCAE (ours)}} \\
\quad None                    & 38.11 & 0.66 & 43.70 & 0.50 \\
\quad 100 examples           & 73.36 & 0.83 & 76.82 & 1.00 \\
\quad 500 examples           & 76.03 & 1.00 & 84.52 & 1.00 \\
\quad 10\% of data$^\dagger$  & {76.95} & 0.83 & {85.83} & 0.83 \\
\bottomrule
\end{tabular}
\end{table}

%% file: content/tables/supcon-batchsize.tex
\begin{table}[tb]
\centering
\caption{Effect of the training batch size on AVE-CI. $\dagger$ denotes the setting used in all other experiments.}
\label{tab:batchsize-abl}
\small
\setlength{\tabcolsep}{8pt}
\begin{tabular}{lcccc}
\toprule
\multirow{2}{*}{Batch size} & \multicolumn{2}{c}{Audio-to-Image} & \multicolumn{2}{c}{Image-to-Audio} \\
\cmidrule(lr){2-3} \cmidrule(lr){4-5}
 & FA $\uparrow$ & AC $\uparrow$ & FA $\uparrow$ & AC $\uparrow$ \\
\midrule
4            & 75.09 & 0.83 & 84.09 & 1.00 \\
16           & 76.58 & 1.00 & 83.85 & 0.66 \\
32           & 75.18 & 1.00 & 87.77 & 0.83 \\
64$^\dagger$ & 76.95 & 0.83 & 85.83 & 0.83 \\
\bottomrule
\end{tabular}
\end{table}

%% file: content/tables/kdim-abl.tex
\begin{table}[tb]
\centering
\caption{Ablation on the number of simplex vertices $K$. Experiments are run on the AVE-CI dataset.}
\label{tab:k_ablation}
\resizebox{\linewidth}{!}{%
\begin{tabular}{lcccccccc}
\toprule
\multirow{2}{*}{$K$}
& \multicolumn{4}{c}{Audio-to-Image}
& \multicolumn{4}{c}{Image-to-Audio} \\
\cmidrule(lr){2-5}
\cmidrule(lr){6-9}
& FA $\uparrow$ & AA $\uparrow$ & AC $\uparrow$ & ACA $\uparrow$
& FA $\uparrow$ & AA $\uparrow$ & AC $\uparrow$ & ACA $\uparrow$ \\
\midrule
28
& 77.03 $\pm$ 1.01 & 42.58 $\pm$ 2.36 & 0.83 $\pm$ 0.17 & 31.64 $\pm$ 8.12
& 82.96 $\pm$ 0.90 & 49.83 $\pm$ 1.74 & 1.00 $\pm$ 0.00 & 46.26 $\pm$ 2.20 \\

50
& 77.88 $\pm$ 1.18 & 42.72 $\pm$ 1.75 & 0.89 $\pm$ 0.10 & 33.92 $\pm$ 4.61
& 83.72 $\pm$ 1.05 & 50.61 $\pm$ 1.18 & 1.00 $\pm$ 0.00 & 47.10 $\pm$ 2.46 \\

100
& 77.06 $\pm$ 1.30 & 42.74 $\pm$ 1.82 & 0.83 $\pm$ 0.17 & 31.73 $\pm$ 8.02
& 84.69 $\pm$ 2.04 & 49.29 $\pm$ 0.76 & 1.00 $\pm$ 0.00 & 44.97 $\pm$ 0.90 \\

250
& 77.15 $\pm$ 1.38 & 42.48 $\pm$ 1.75 & 0.83 $\pm$ 0.17 & 31.39 $\pm$ 7.95
& 85.62 $\pm$ 0.34 & 49.65 $\pm$ 0.83 & 1.00 $\pm$ 0.00 & 45.45 $\pm$ 1.14 \\

500
& 77.33 $\pm$ 1.32 & 42.57 $\pm$ 1.65 & 0.89 $\pm$ 0.10 & 33.64 $\pm$ 4.49
& 85.38 $\pm$ 0.73 & 49.53 $\pm$ 0.71 & 1.00 $\pm$ 0.00 & 45.34 $\pm$ 0.97 \\

1024
& 77.00 $\pm$ 1.81 & 42.41 $\pm$ 1.88 & 0.89 $\pm$ 0.10 & 33.16 $\pm$ 4.41
& 85.56 $\pm$ 0.98 & 49.61 $\pm$ 0.80 & 1.00 $\pm$ 0.00 & 45.42 $\pm$ 1.23 \\
\bottomrule
\end{tabular}%
}
\end{table}

%% file: content/tables/more-metrics-instance.tex
\begin{table}[tb]
\centering
\caption{Comparison of incremental retrieval
performance on AVE-CI using instance-level R@10.
Best results are highlighted in \textbf{bold}.}
\label{tab:ave-r10-results}
\resizebox{\linewidth}{!}{%
\begin{tabular}{lcccccccc}
\toprule
\multirow{2}{*}{Method}
& \multicolumn{4}{c}{Audio-to-Image}
& \multicolumn{4}{c}{Image-to-Audio} \\
\cmidrule(lr){2-5}
\cmidrule(lr){6-9}
& FA $\uparrow$ & AA $\uparrow$ & AC $\uparrow$ & ACA $\uparrow$
& FA $\uparrow$ & AA $\uparrow$ & AC $\uparrow$ & ACA $\uparrow$ \\
\midrule

OrthAlign
& 11.25$_{\pm0.00}$ & 9.18$_{\pm0.00}$ & 0.00$_{\pm0.00}$ & 0.00$_{\pm0.00}$
& 17.17$_{\pm0.00}$ & 14.32$_{\pm0.00}$ & 0.06$_{\pm0.00}$ & 0.96$_{\pm0.00}$ \\

XBT
& 4.21$_{\pm0.24}$ & 2.25$_{\pm0.18}$ & 0.22$_{\pm0.10}$ & 1.65$_{\pm0.03}$
& 3.99$_{\pm0.10}$ & 2.03$_{\pm0.82}$ & 0.11$_{\pm0.10}$ & 0.89$_{\pm0.57}$ \\

AV-CIL
& 23.06$_{\pm0.68}$ & 12.62$_{\pm0.53}$ & 0.33$_{\pm0.29}$ & 5.09$_{\pm3.77}$
& 18.18$_{\pm0.17}$ & 7.45$_{\pm0.01}$ & 0.28$_{\pm0.10}$ & 1.68$_{\pm1.04}$ \\

NC Terminus
& 16.87$_{\pm1.46}$ & 8.40$_{\pm0.71}$ & 0.33$_{\pm0.00}$ & 3.10$_{\pm0.74}$
& 29.82$_{\pm0.92}$ & 17.03$_{\pm0.32}$ & 0.56$_{\pm0.19}$ & 8.96$_{\pm2.08}$ \\

MKP-Adapter
& 11.21$_{\pm2.95}$ & 6.15$_{\pm0.56}$ & 0.33$_{\pm0.00}$ & 2.01$_{\pm0.32}$
& 17.64$_{\pm7.01}$ & 12.28$_{\pm3.60}$ & 0.44$_{\pm0.25}$ & 6.21$_{\pm3.59}$ \\

IAM-CL$^2$R
& 7.52$_{\pm0.30}$ & 6.50$_{\pm0.07}$ & 0.50$_{\pm0.00}$ & 3.23$_{\pm0.07}$
& 10.43$_{\pm0.11}$ & 8.94$_{\pm0.25}$ & 0.28$_{\pm0.10}$ & 2.70$_{\pm0.90}$ \\

NPT
& 17.06$_{\pm0.39}$ & 9.03$_{\pm0.33}$ & 0.65$_{\pm0.10}$ & 8.20$_{\pm0.62}$
& 27.63$_{\pm1.75}$ & 15.38$_{\pm0.51}$ & 0.72$_{\pm0.10}$ & 10.27$_{\pm2.03}$ \\

Omniv. VE
& 21.18$_{\pm0.53}$ & 13.14$_{\pm0.50}$ & 0.61$_{\pm0.19}$ & 7.51$_{\pm2.34}$
& 29.82$_{\pm2.05}$ & 17.40$_{\pm0.32}$ & 0.78$_{\pm0.10}$ & 14.67$_{\pm1.19}$ \\

\midrule
\textbf{DCAE (ours)}
& \textbf{28.80}$_{\pm0.96}$ & \textbf{13.41}$_{\pm0.36}$ & \textbf{0.83}$_{\pm0.00}$ & \textbf{13.01}$_{\pm0.81}$
& \textbf{36.46}$_{\pm2.13}$ & \textbf{19.90}$_{\pm0.27}$ & \textbf{1.00}$_{\pm0.00}$ & \textbf{17.81}$_{\pm0.40}$ \\
\bottomrule
\end{tabular}%
}
\end{table}

%% file: content/tables/upper-bounds-non-cil-ave.tex
\begin{table}[htbp]
\centering
\caption{Upper bounds for non-CIL training on AVE} 
\label{tab:non-cil-upperbounds}
\begin{tabular}{lccc}
\toprule
Method & Retrieval & Zero-shot CMC@1 & Train CMC@1 \\
\midrule \midrule

\multirow{2}{*}{CLIP \& CLAP} 
& Audio-to-Image & 5.05 & 34.37 \\
& Image-to-Audio & 7.66 & 66.42 \\

\midrule 
\multirow{2}{*}{SigLIP \& M2D-CLAP} 
& Audio-to-Image & 0.94 & 72.17 \\
& Image-to-Audio & 2.89 & 78.22 \\

\midrule
\multirow{2}{*}{ImageBind} 
& Audio-to-Image & 67.15 & 76.52 \\
& Image-to-Audio & 80.72 & 80.17 \\

\bottomrule
\end{tabular}
\end{table}

%% file: content/chapters/supp/cmc-matrix-ave.tex
\begin{figure}[htb]
\begin{subfigure}{.5\textwidth}
  \centering
  \includegraphics[width=0.95\linewidth]{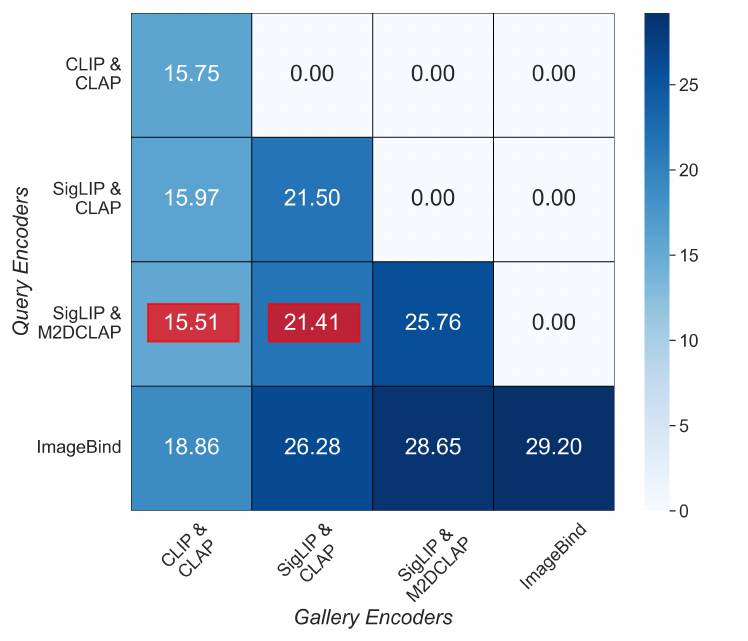}
  \caption{Audio-to-Image}
  \label{fig:cliclap-a2v}
\end{subfigure}%
\begin{subfigure}{.5\textwidth}
  \centering
  \includegraphics[width=0.95\linewidth]{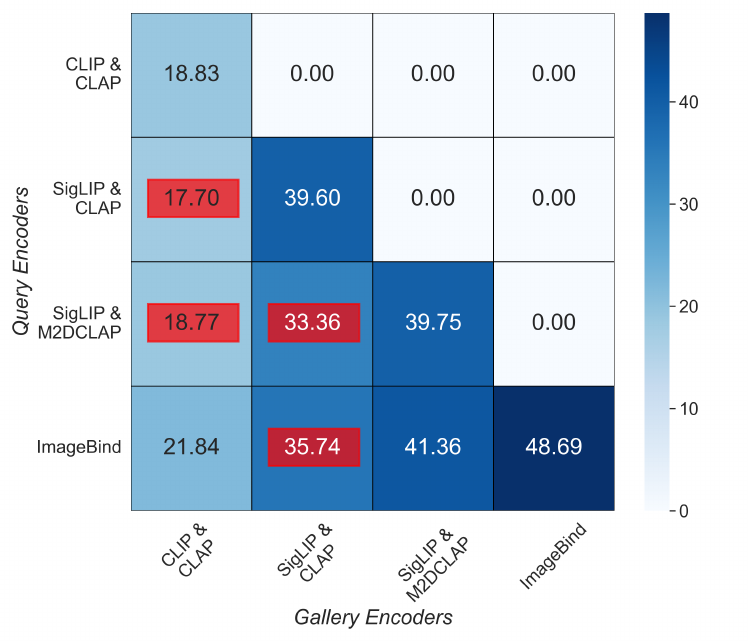}
  \caption{Image-to-Audio}
  \label{fig:clipclap-v2a}
\end{subfigure}
\caption{Reference results for CLIP and CLAP (Oracle 1) on AVE-CI}
\label{fig:clipclap-upperbound}
\end{figure}

\begin{figure}[htb]
\begin{subfigure}{.5\textwidth}
  \centering
  \includegraphics[width=0.95\linewidth]{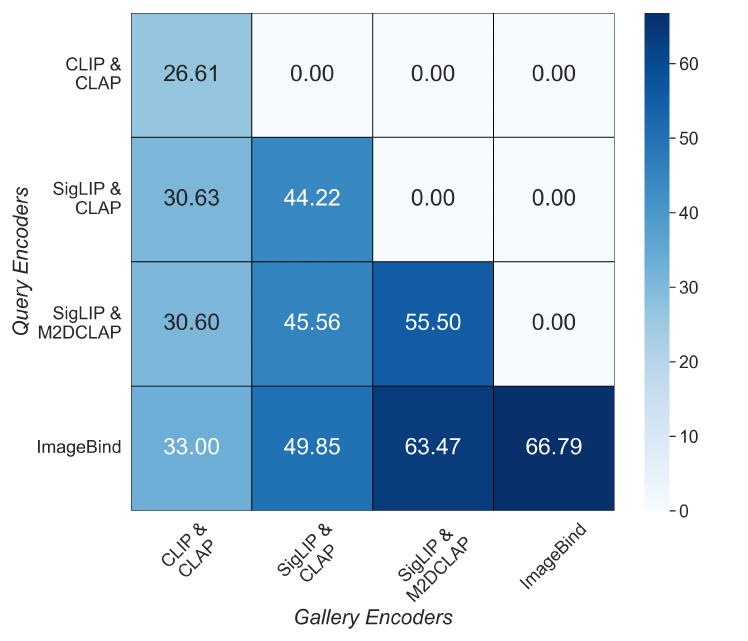}
  \caption{Audio-to-Image}
  \label{fig:m2dclapsiglip-a2v}
\end{subfigure}%
\begin{subfigure}{.5\textwidth}
  \centering
  \includegraphics[width=0.95\linewidth]{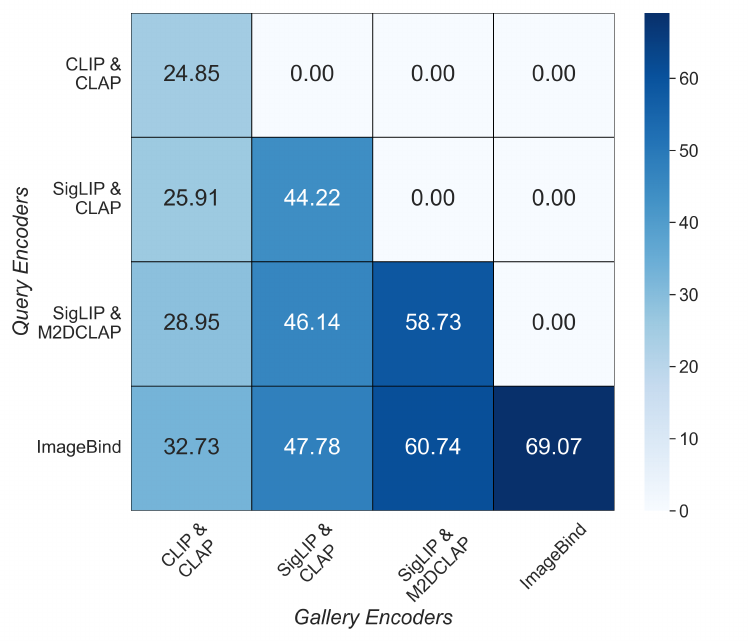}
  \caption{Image-to-Audio}
  \label{fig:m2dclapsiglip-v2a}
\end{subfigure}
\caption{Reference results for SigLIP and M2D-CLAP (Oracle 2) on AVE-CI}
\label{fig:m2dclapsiglip-upperbound}
\end{figure}

\begin{figure}[htb]
\begin{subfigure}{.5\textwidth}
  \centering
  \includegraphics[width=0.95\linewidth]{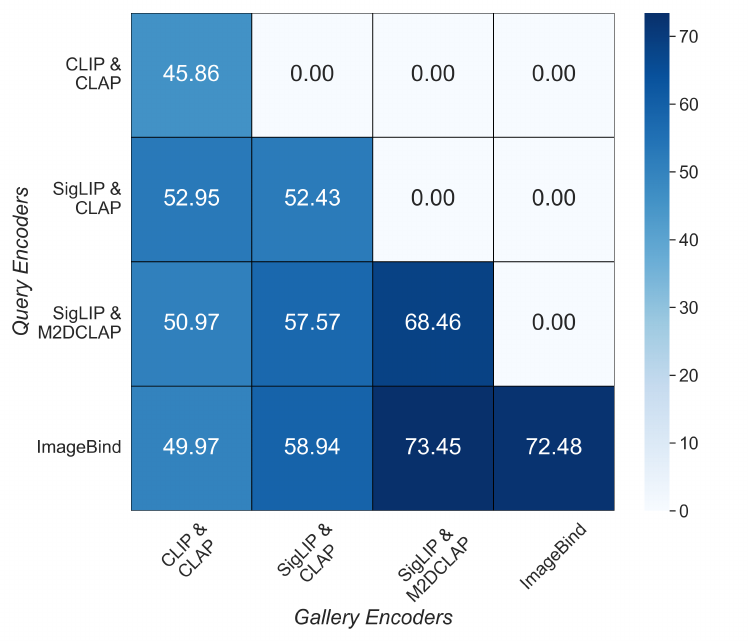}
  \caption{Audio-to-Image}
  \label{fig:imagebind-a2v}
\end{subfigure}%
\begin{subfigure}{.5\textwidth}
  \centering
  \includegraphics[width=0.95\linewidth]{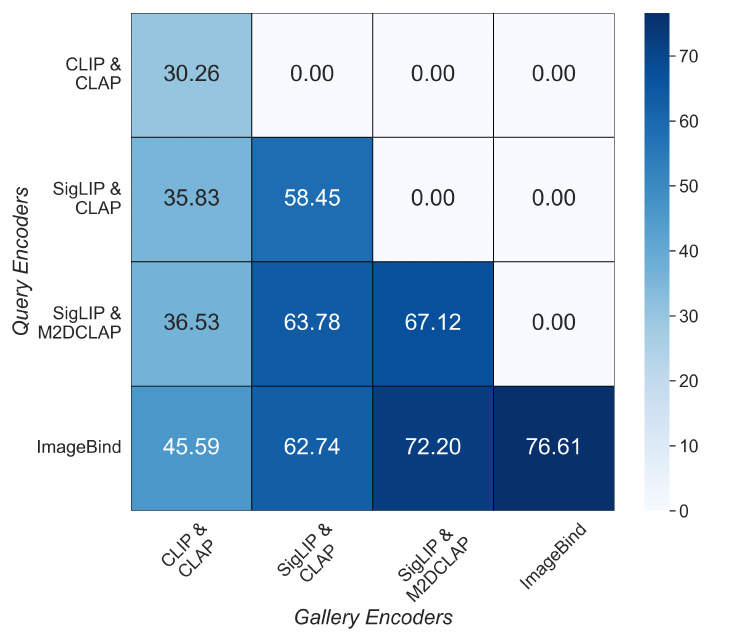}
  \caption{Image-to-Audio}
  \label{fig:imagebind-v2a}
\end{subfigure}
\caption{Reference results for ImageBind (Oracle 3) on AVE-CI}
\label{fig:imagebind-upperbound}
\end{figure}

\begin{figure}[htb]
\begin{subfigure}{.5\textwidth}
  \centering
  \includegraphics[width=0.95\linewidth]{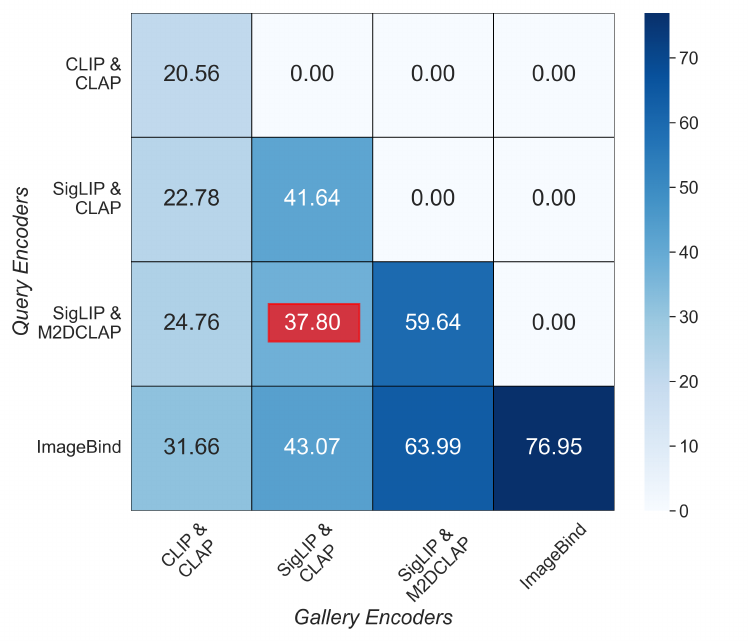}
  \caption{Audio-to-Image}
  \label{fig:swapenc-a2v}
\end{subfigure}%
\begin{subfigure}{.5\textwidth}
  \centering
  \includegraphics[width=0.95\linewidth]{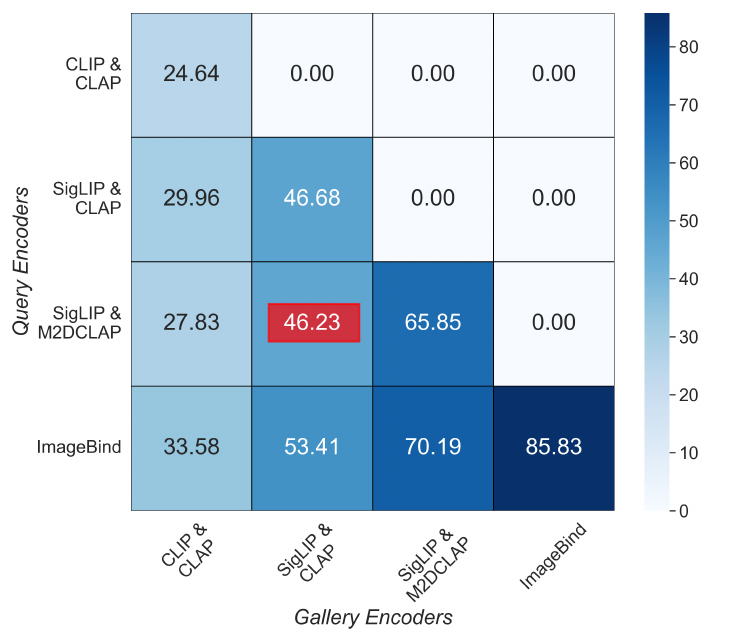}
  \caption{Image-to-Audio}
  \label{fig:swapenc-v2a}
\end{subfigure}
\caption{Result of DCAE (ours) on AVE-CI}
\label{fig:swapenc-cmc}
\end{figure}

\begin{figure}[htb]
\begin{subfigure}{.5\textwidth}
  \centering
  \includegraphics[width=0.95\linewidth]{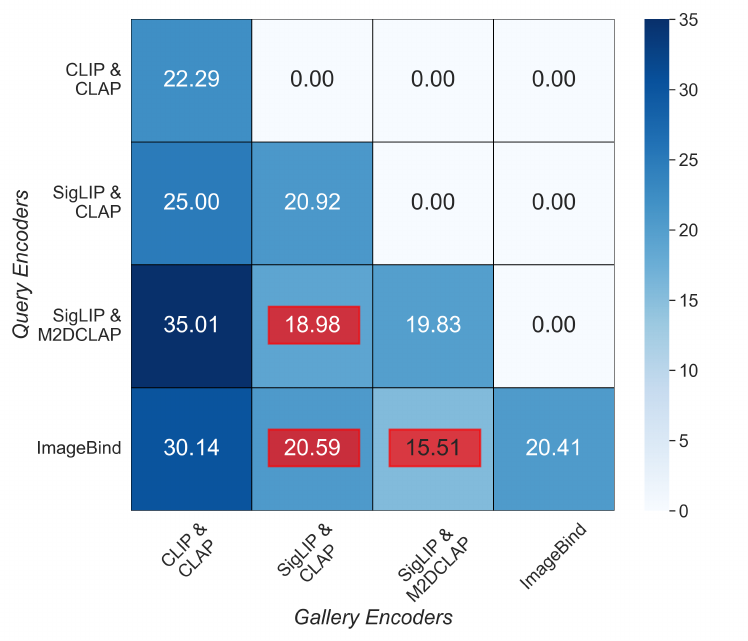}
  \caption{Audio-to-Image}
  \label{fig:gupta-a2v}
\end{subfigure}%
\begin{subfigure}{.5\textwidth}
  \centering
  \includegraphics[width=0.95\linewidth]{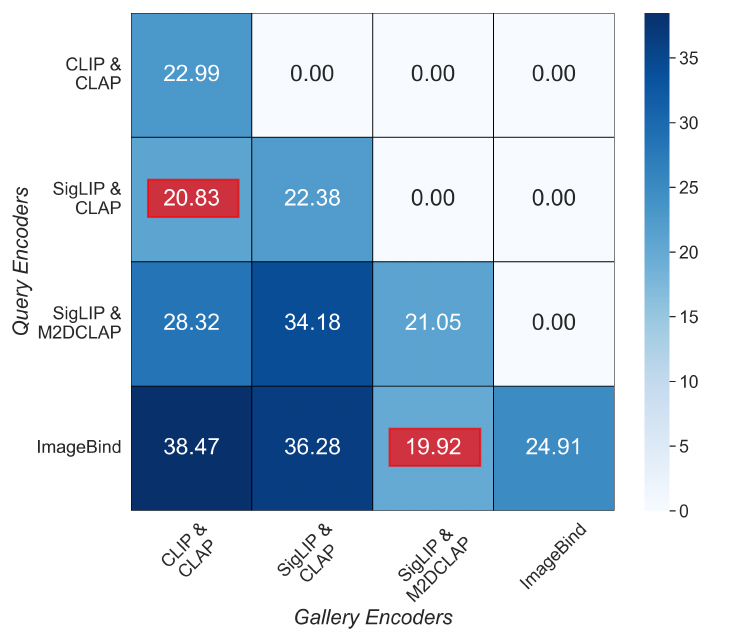}
  \caption{Image-to-Audio}
  \label{fig:gupta-v2a}
\end{subfigure}
\caption{Result of \citet{sharut2026canonicalizing} on AVE-CI}
\label{fig:gupta-cmc}
\end{figure}

\begin{figure}[htb]
\begin{subfigure}{.5\textwidth}
  \centering
  \includegraphics[width=0.95\linewidth]{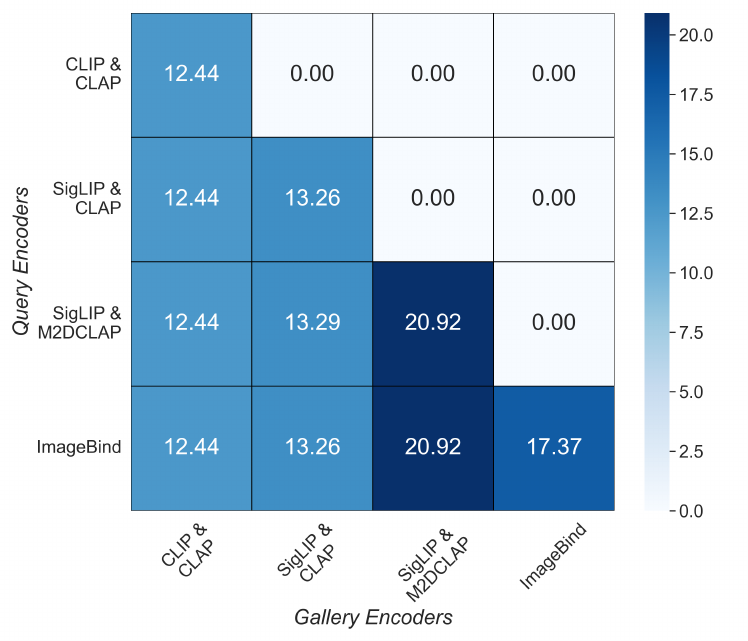}
  \caption{Audio-to-Image}
  \label{fig:jang-a2v}
\end{subfigure}%
\begin{subfigure}{.5\textwidth}
  \centering
  \includegraphics[width=0.95\linewidth]{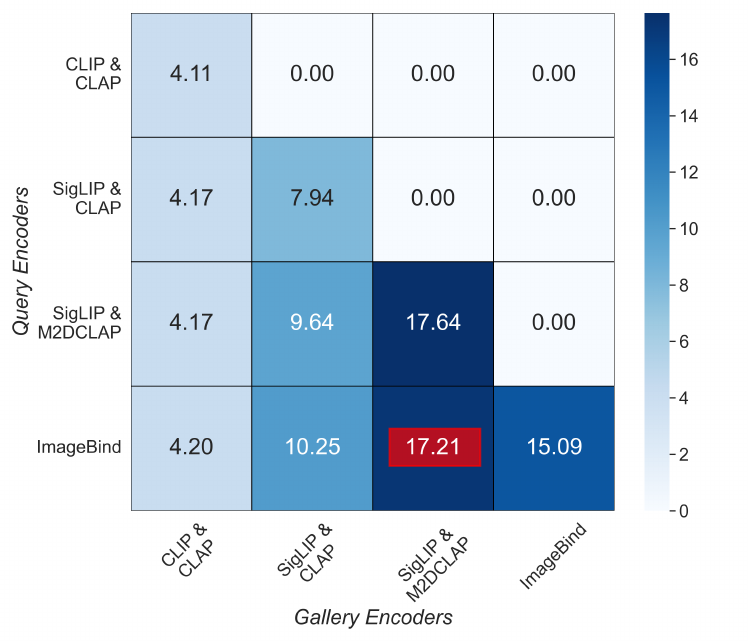}
  \caption{Image-to-Audio}
  \label{fig:jang-v2a}
\end{subfigure}
\caption{Result of \citet{jang2025cross} on AVE-CI}
\label{fig:jang-cmc}
\end{figure}

\begin{figure}[htb]
\begin{subfigure}{.5\textwidth}
  \centering
  \includegraphics[width=0.95\linewidth]{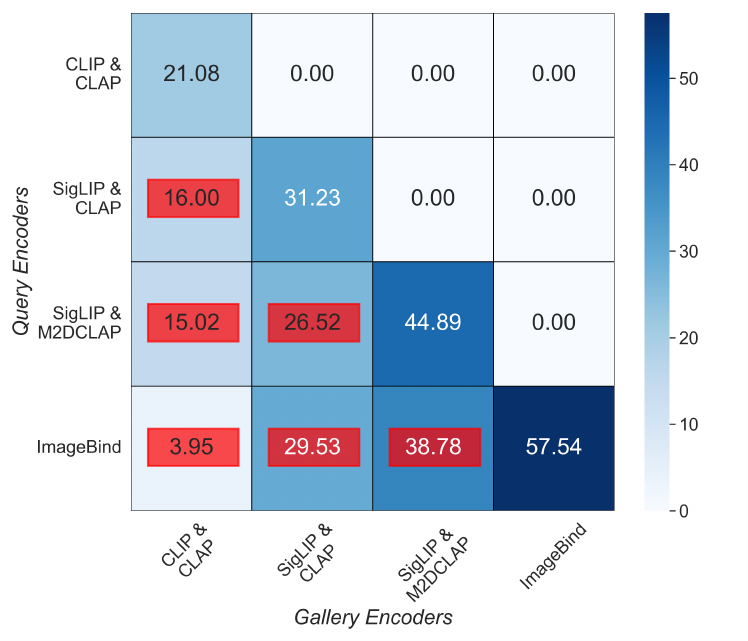}
  \caption{Audio-to-Image}
  \label{fig:pian-a2v}
\end{subfigure}%
\begin{subfigure}{.5\textwidth}
  \centering
  \includegraphics[width=0.95\linewidth]{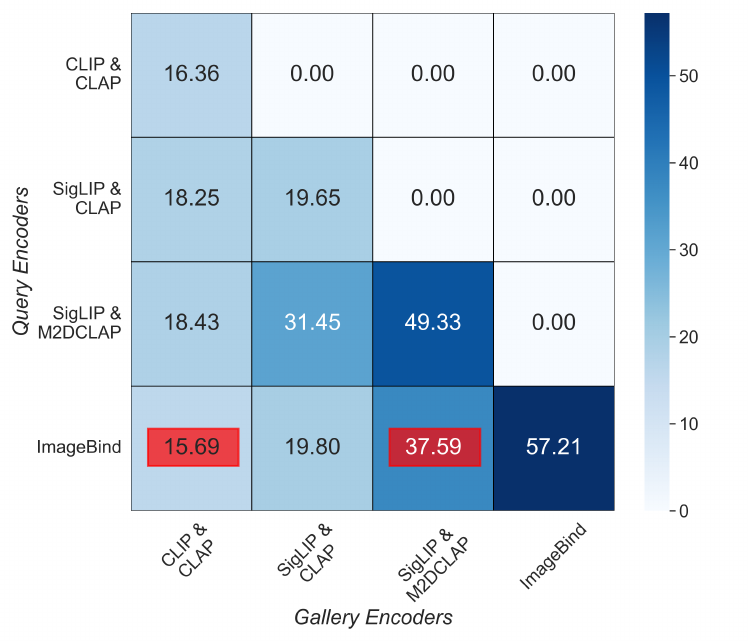}
  \caption{Image-to-Audio}
  \label{fig:pian-v2a}
\end{subfigure}
\caption{Result of \citet{pian2023audio} on AVE-CI}
\label{fig:pian-cmc}
\end{figure}

\begin{figure}[htb]
\begin{subfigure}{.5\textwidth}
  \centering
  \includegraphics[width=0.95\linewidth]{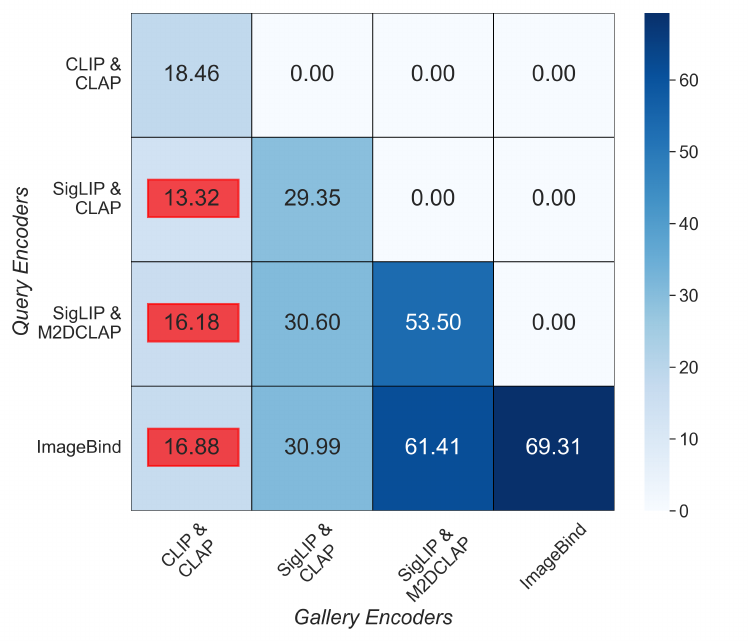}
  \caption{Audio-to-Image}
  \label{fig:ncterm-a2v}
\end{subfigure}%
\begin{subfigure}{.5\textwidth}
  \centering
  \includegraphics[width=0.95\linewidth]{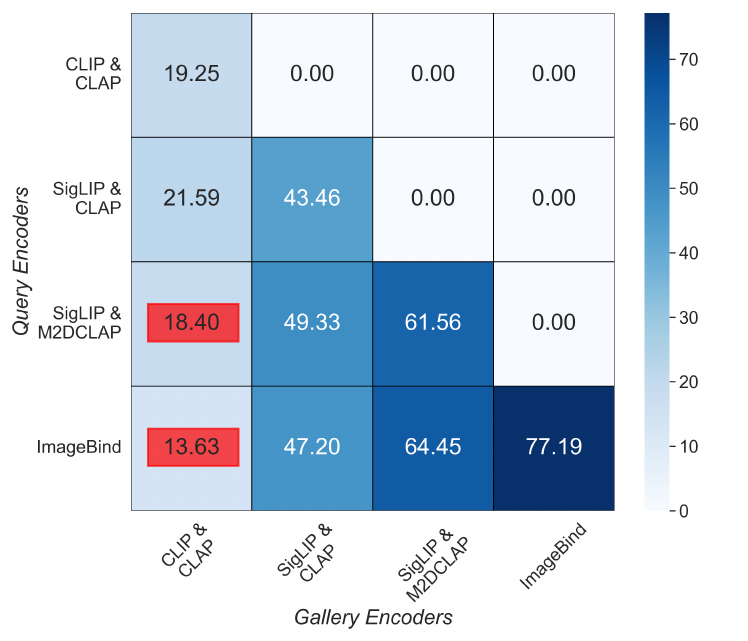}
  \caption{Image-to-Audio}
  \label{fig:ncterm-v2a}
\end{subfigure}
\caption{{Result of \citet{yang2023ncterminus} on AVE-CI}}
\label{fig:ncterm-cmc}
\end{figure}

\begin{figure}[htb]
\begin{subfigure}{.5\textwidth}
  \centering
  \includegraphics[width=0.95\linewidth]{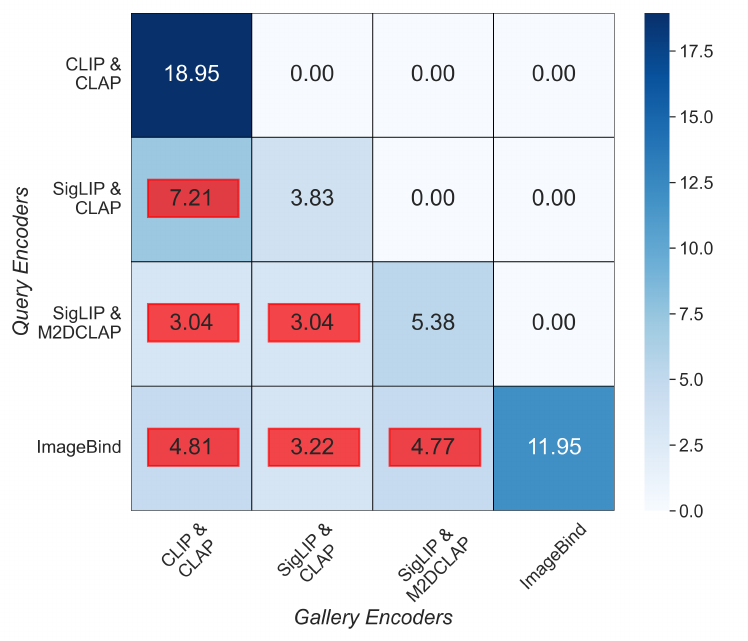}
  \caption{Audio-to-Image}
  \label{fig:mkp-a2v}
\end{subfigure}%
\begin{subfigure}{.5\textwidth}
  \centering
  \includegraphics[width=0.95\linewidth]{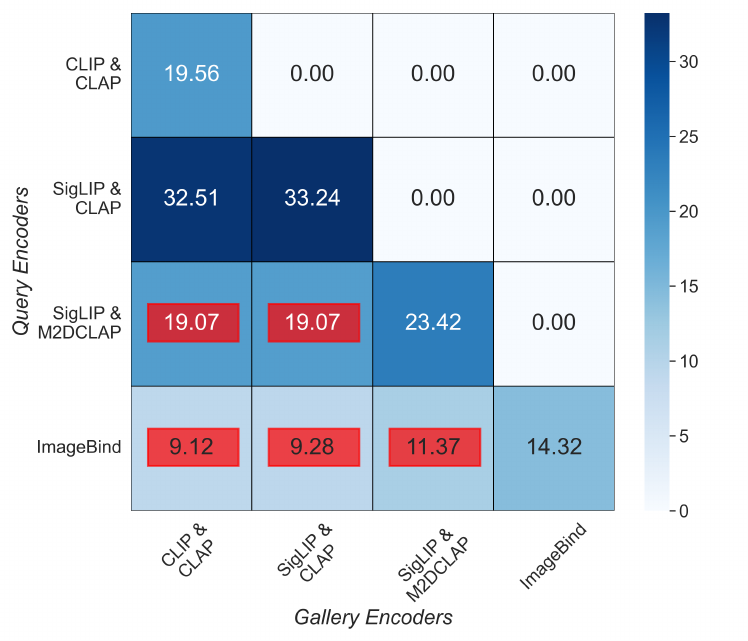}
  \caption{Image-to-Audio}
  \label{fig:mkp-v2a}
\end{subfigure}
\caption{{Result of \citet{byun2026multi} on AVE-CI}}
\label{fig:mkp-cmc}
\end{figure}

\begin{figure}[htb]
\begin{subfigure}{.5\textwidth}
  \centering
  \includegraphics[width=0.95\linewidth]{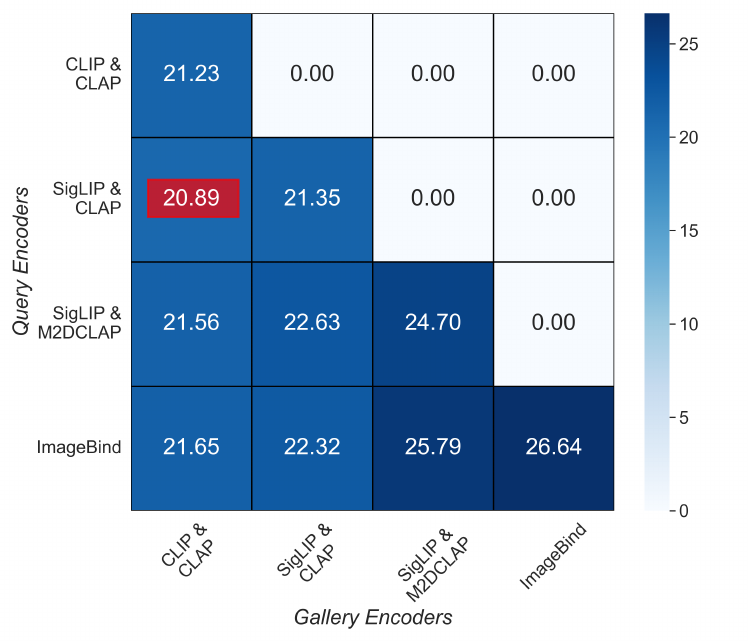}
  \caption{Audio-to-Image}
  \label{fig:iamcl2r-a2v}
\end{subfigure}%
\begin{subfigure}{.5\textwidth}
  \centering
  \includegraphics[width=0.95\linewidth]{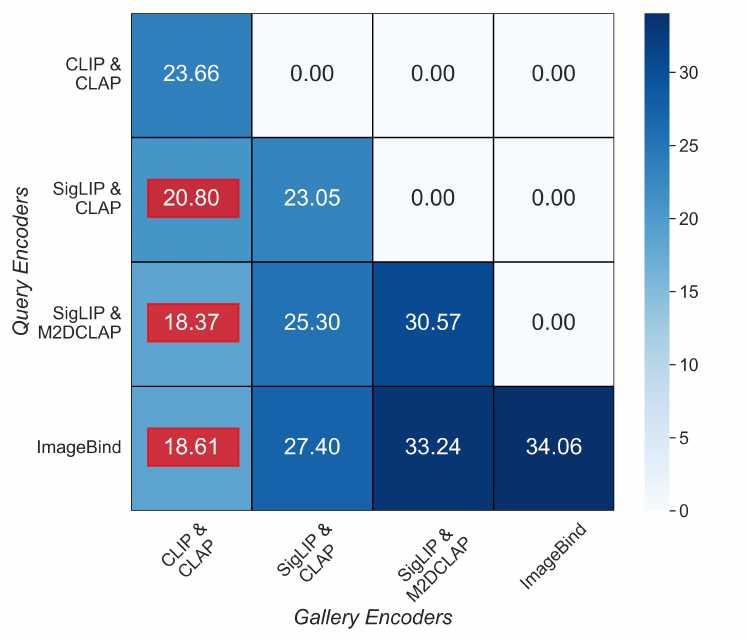}
  \caption{Image-to-Audio}
  \label{fig:iamcl2r-v2a}
\end{subfigure}
\caption{Result of \citet{biondi2024stationary,biondi2026stationary} on AVE-CI}
\label{fig:iamcl2r-cmc}
\end{figure}

\begin{figure}[htb]
\begin{subfigure}{.5\textwidth}
  \centering
  \includegraphics[width=0.95\linewidth]{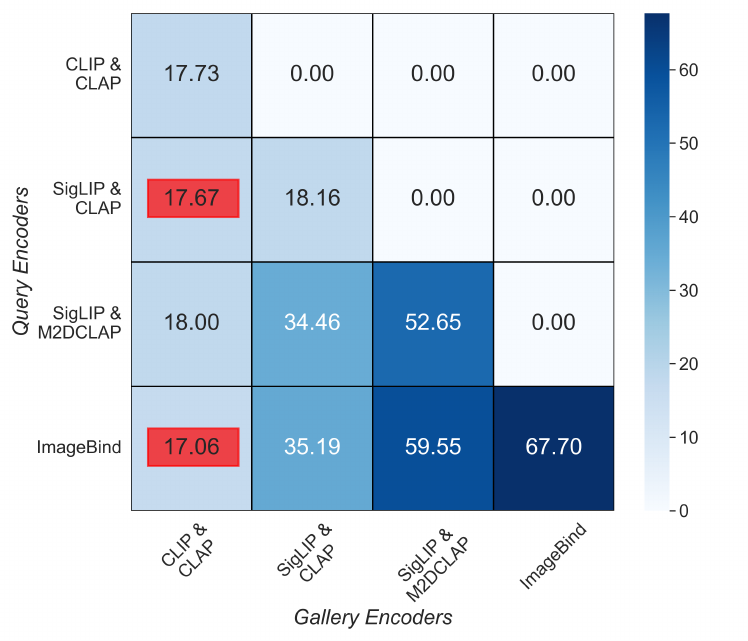}
  \caption{Audio-to-Image}
  \label{fig:npt-a2v}
\end{subfigure}%
\begin{subfigure}{.5\textwidth}
  \centering
  \includegraphics[width=0.95\linewidth]{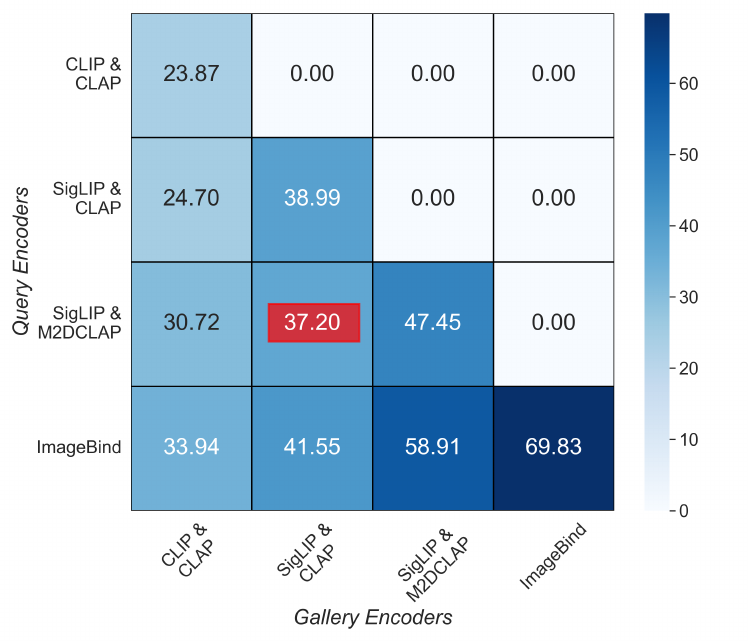}
  \caption{Image-to-Audio}
  \label{fig:npt-v2a}
\end{subfigure}
\caption{Result of \citet{zhu2023understanding} on AVE-CI}
\label{fig:npt-cmc}
\end{figure}

\begin{figure}[htb]
\begin{subfigure}{.5\textwidth}
  \centering
  \includegraphics[width=0.95\linewidth]{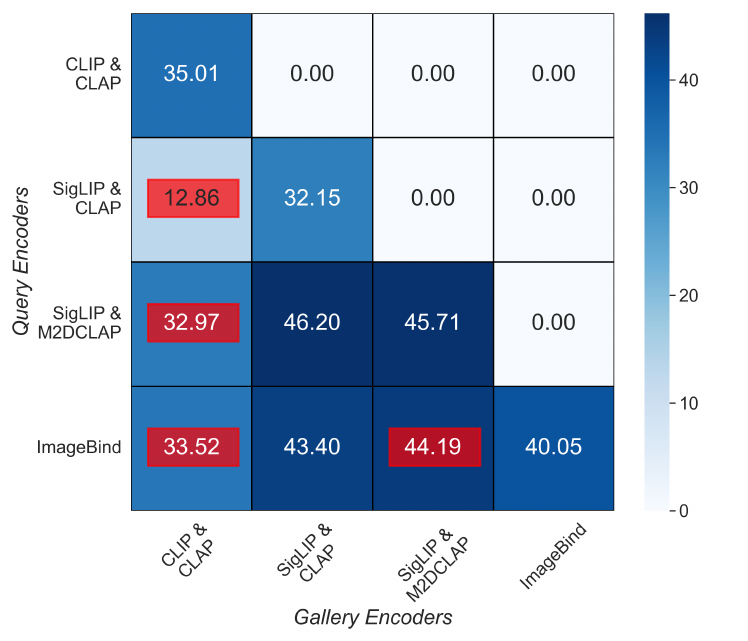}
  \caption{Audio-to-Image}
  \label{fig:omnivorous-a2v}
\end{subfigure}%
\begin{subfigure}{.5\textwidth}
  \centering
  \includegraphics[width=0.95\linewidth]{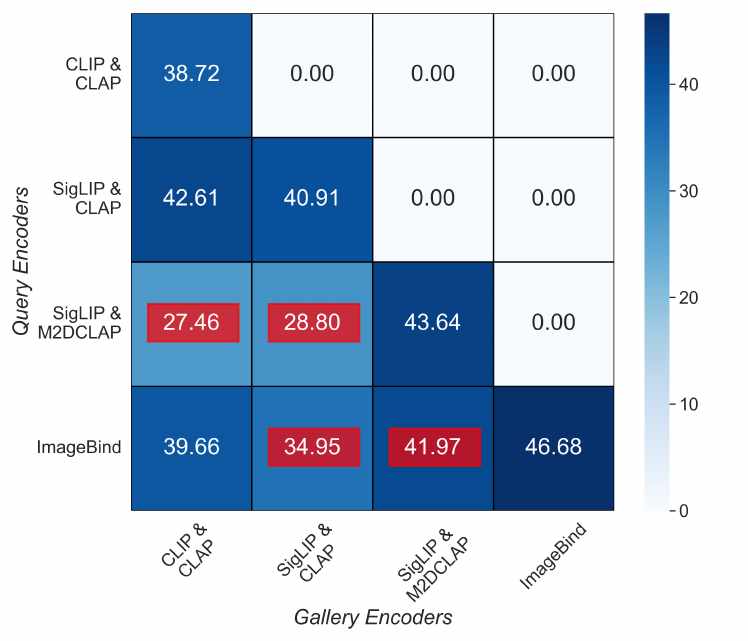}
  \caption{Image-to-Audio}
  \label{fig:omnivorous-v2a}
\end{subfigure}
\caption{Result of \citet{kabra2026mixed} on AVE-CI}
\label{fig:omnivorous-cmc}
\end{figure}

%% file: content/tables/upper-bounds-non-cil-vgg.tex
\begin{table}[htbp]
\centering
\caption{Upper bounds for non-CIL training on VGGSound} 
\label{tab:non-cil-upperbounds-vgg}
\begin{tabular}{lccc}
\toprule
Method & Retrieval & Zero-shot CMC@1 & Train CMC@1 \\
\midrule \midrule

\multirow{2}{*}{CLIP \& CLAP} 
& Audio-to-Image & 0.84 & 56.49 \\
& Image-to-Audio & 0.66 & 53.64 \\

\midrule 
\multirow{2}{*}{SigLIP \& M2D-CLAP} 
& Audio-to-Image & 1.43 & 69.00 \\
& Image-to-Audio & 1.05 & 57.84 \\

\midrule
\multirow{2}{*}{ImageBind} 
& Audio-to-Image & 40.29 & 51.99 \\
& Image-to-Audio & 49.08 & 61.62 \\

\bottomrule
\end{tabular}
\end{table}

%% file: content/chapters/supp/cmc-matrix-vgg.tex
\begin{figure}[htb]
\begin{subfigure}{.5\textwidth}
  \centering
  \includegraphics[width=0.95\linewidth]{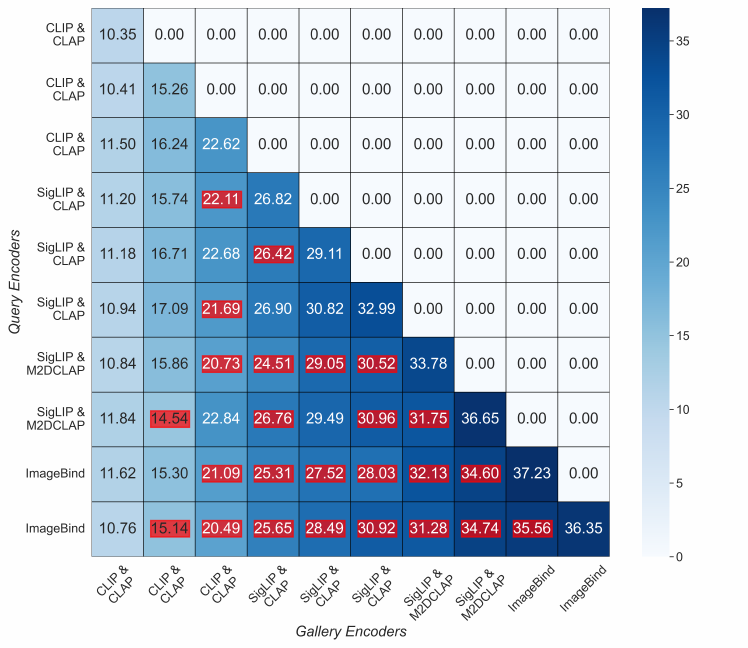}
  \caption{Audio-to-Image}
  \label{fig:cliclap-a2v-vgg}
\end{subfigure}%
\begin{subfigure}{.5\textwidth}
  \centering
  \includegraphics[width=0.95\linewidth]{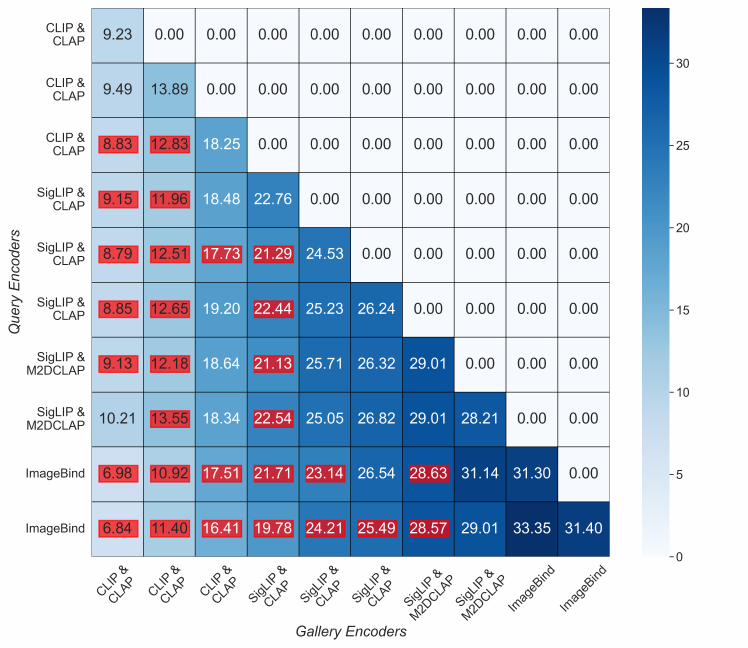}
  \caption{Image-to-Audio}
  \label{fig:clipclap-v2a-vgg}
\end{subfigure}
\caption{Reference results for CLIP and CLAP (Oracle 1) on VGGSound-CI}
\label{fig:clipclap-upperbound-vgg}
\end{figure}

\begin{figure}[htb]
\begin{subfigure}{.5\textwidth}
  \centering
  \includegraphics[width=0.95\linewidth]{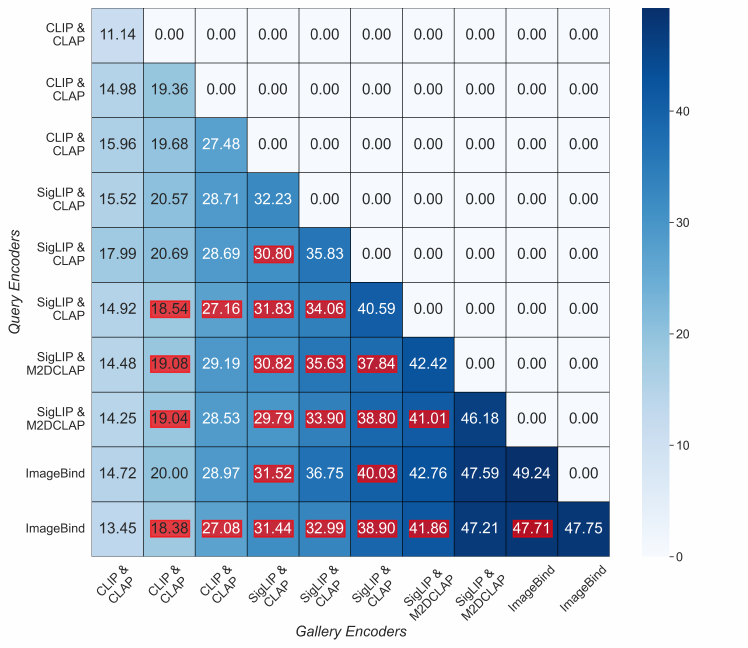}
  \caption{Audio-to-Image}
  \label{fig:m2dclapsiglip-a2v-vgg}
\end{subfigure}%
\begin{subfigure}{.5\textwidth}
  \centering
  \includegraphics[width=0.95\linewidth]{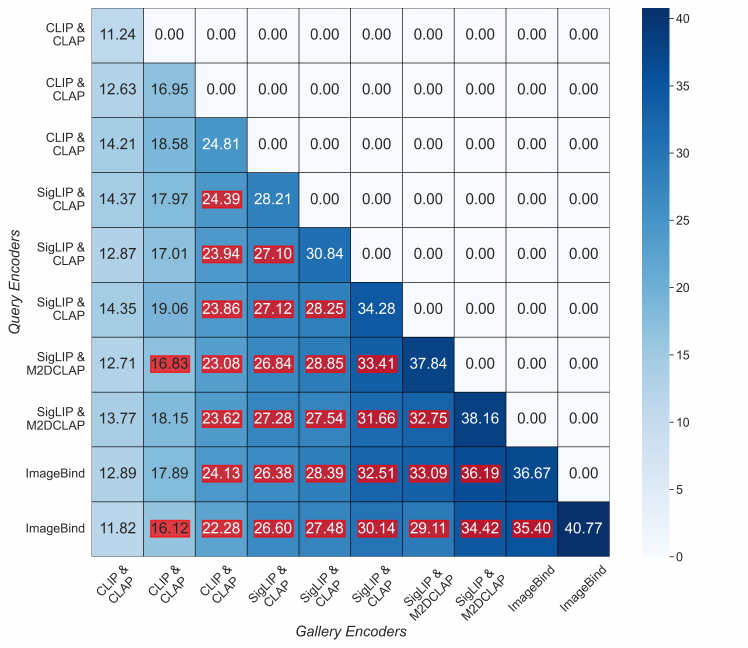}
  \caption{Image-to-Audio}
  \label{fig:m2dclapsiglip-v2a-vgg}
\end{subfigure}
\caption{Reference results for SigLIP and M2D-CLAP (Oracle 2) on VGGSound-CI}
\label{fig:m2dclapsiglip-upperbound-vgg}
\end{figure}

\begin{figure}[htb]
\begin{subfigure}{.5\textwidth}
  \centering
  \includegraphics[width=0.95\linewidth]{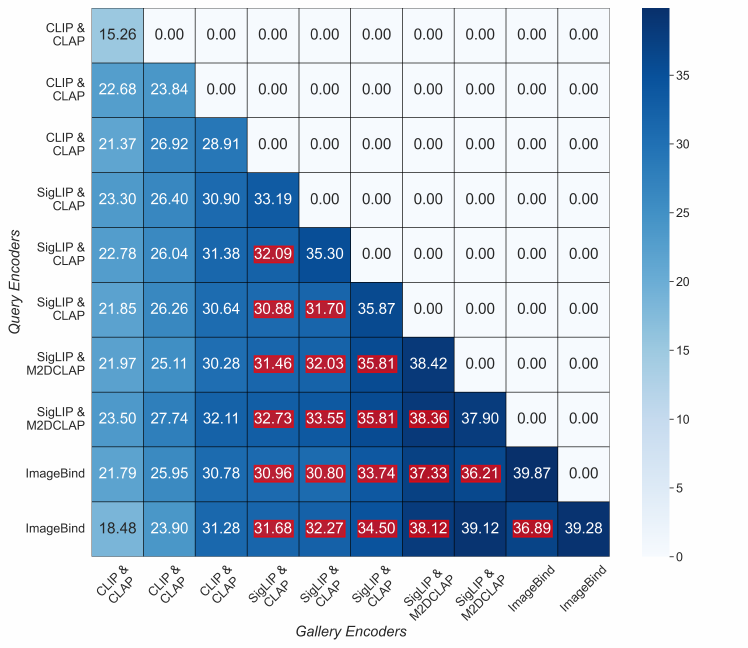}
  \caption{Audio-to-Image}
  \label{fig:imagebind-a2v-vgg}
\end{subfigure}%
\begin{subfigure}{.5\textwidth}
  \centering
  \includegraphics[width=0.95\linewidth]{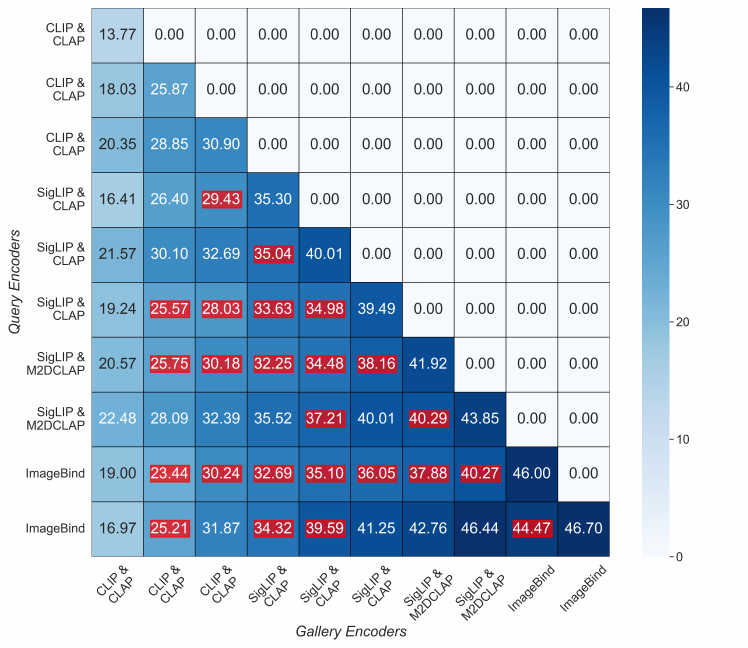}
  \caption{Image-to-Audio}
  \label{fig:imagebind-v2a-vgg}
\end{subfigure}
\caption{Reference results for ImageBind (Oracle 3) on VGGSound-CI}
\label{fig:imagebind-upperbound-vgg}
\end{figure}

\begin{figure}[htb]
\begin{subfigure}{.5\textwidth}
  \centering
  \includegraphics[width=0.95\linewidth]{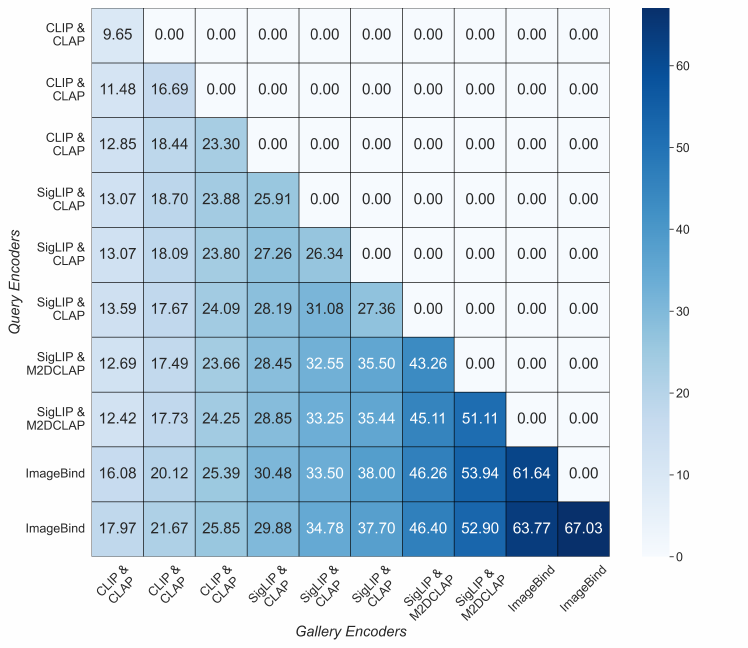}
  \caption{Audio-to-Image}
  \label{fig:swapenc-a2v-vgg}
\end{subfigure}%
\begin{subfigure}{.5\textwidth}
  \centering
  \includegraphics[width=0.95\linewidth]{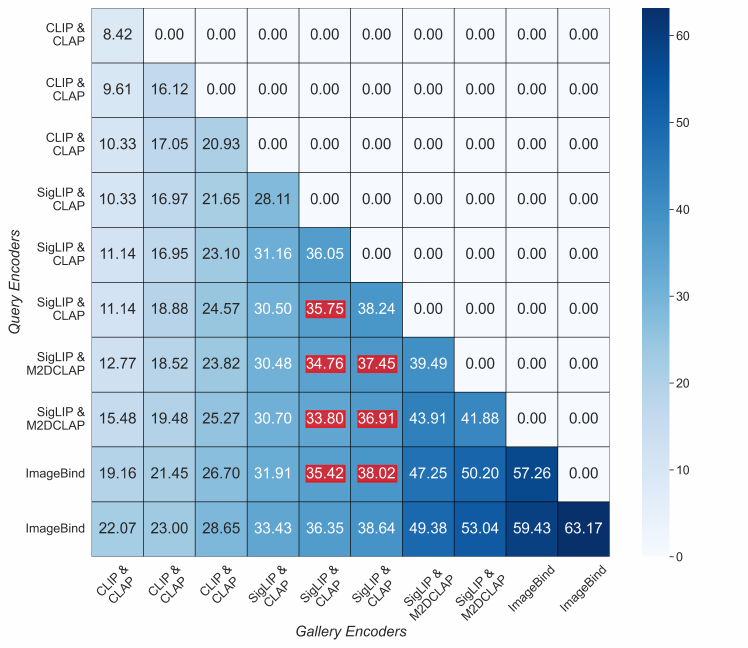}
  \caption{Image-to-Audio}
  \label{fig:swapenc-v2a-vgg}
\end{subfigure}
\caption{Result of DCAE (ours) on VGGSound-CI}
\label{fig:swapenc-cmc-vgg}
\end{figure}

\begin{figure}[htb]
\begin{subfigure}{.5\textwidth}
  \centering
  \includegraphics[width=0.95\linewidth]{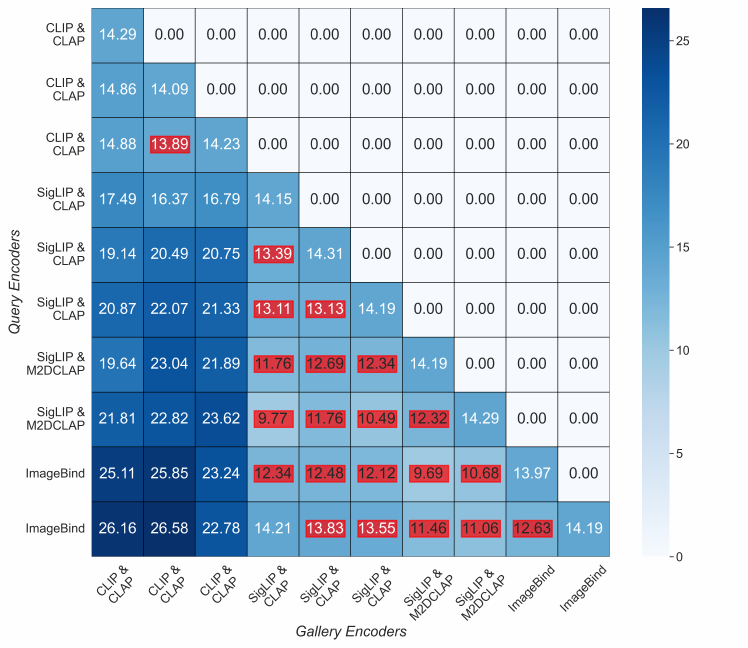}
  \caption{Audio-to-Image}
  \label{fig:gupta-a2v-vgg}
\end{subfigure}%
\begin{subfigure}{.5\textwidth}
  \centering
  \includegraphics[width=0.95\linewidth]{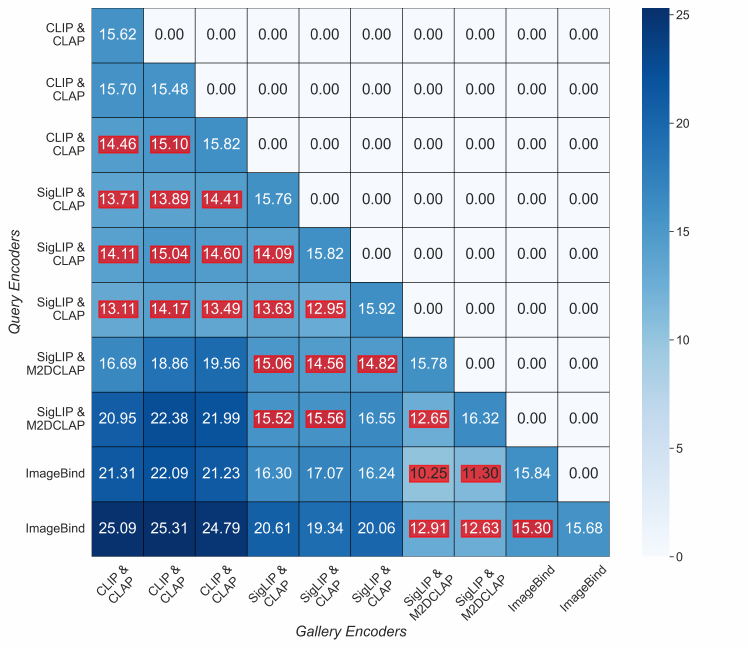}
  \caption{Image-to-Audio}
  \label{fig:gupta-v2a-vgg}
\end{subfigure}
\caption{Result of \citet{sharut2026canonicalizing} on VGGSound-CI}
\label{fig:gupta-cmc-vgg}
\end{figure}

\begin{figure}[htb]
\begin{subfigure}{.5\textwidth}
  \centering
  \includegraphics[width=0.95\linewidth]{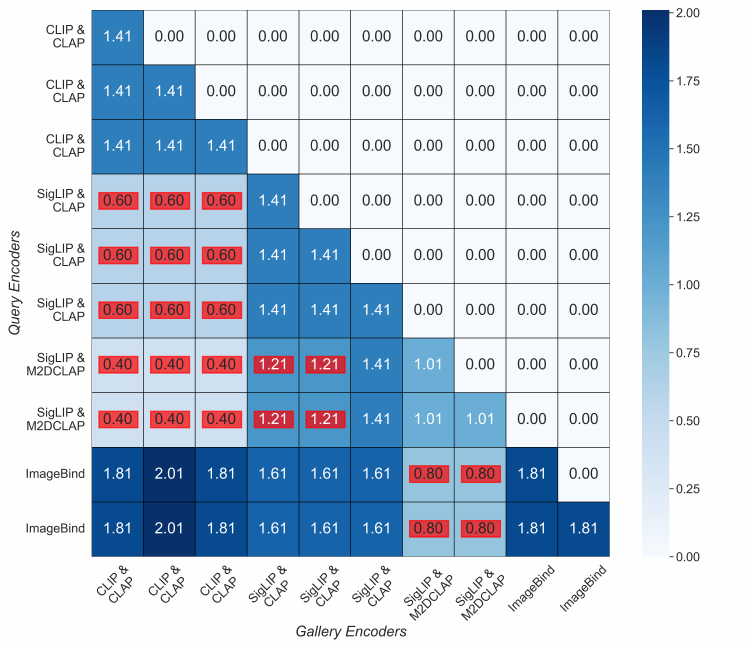}
  \caption{Audio-to-Image}
  \label{fig:jang-a2v-vgg}
\end{subfigure}%
\begin{subfigure}{.5\textwidth}
  \centering
  \includegraphics[width=0.95\linewidth]{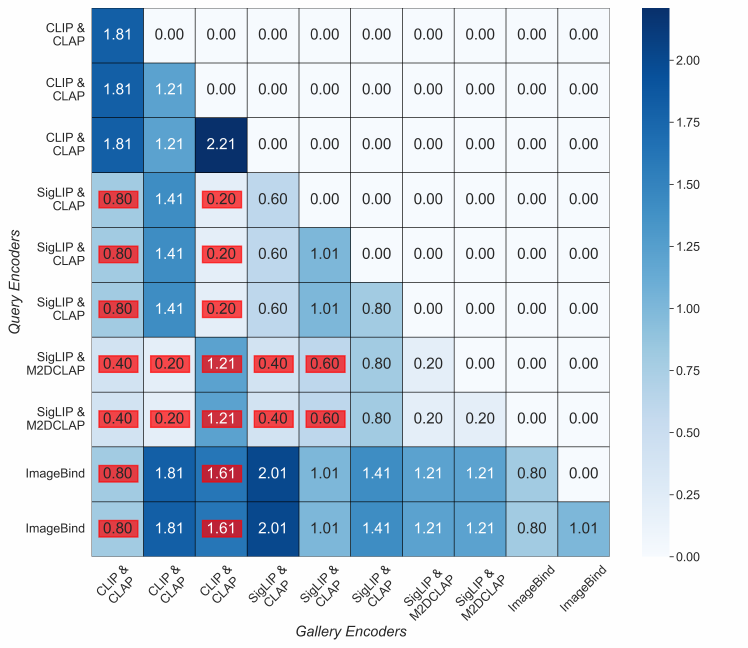}
  \caption{Image-to-Audio}
  \label{fig:jang-v2a-vgg}
\end{subfigure}
\caption{Result of \citet{jang2025cross} on VGGSound-CI}
\label{fig:jang-cmc-vgg}
\end{figure}

\begin{figure}[htb]
\begin{subfigure}{.5\textwidth}
  \centering
  \includegraphics[width=0.95\linewidth]{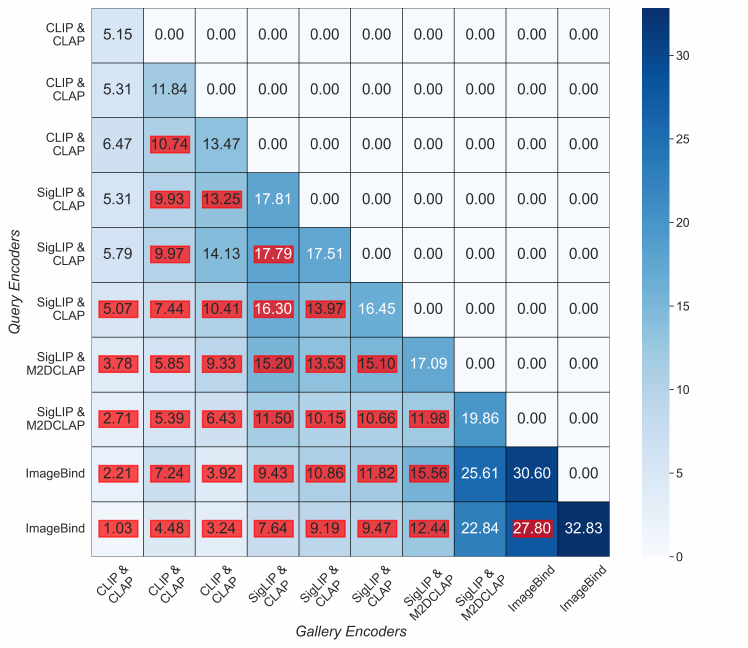}
  \caption{Audio-to-Image}
  \label{fig:pian-a2v-vgg}
\end{subfigure}%
\begin{subfigure}{.5\textwidth}
  \centering
  \includegraphics[width=0.95\linewidth]{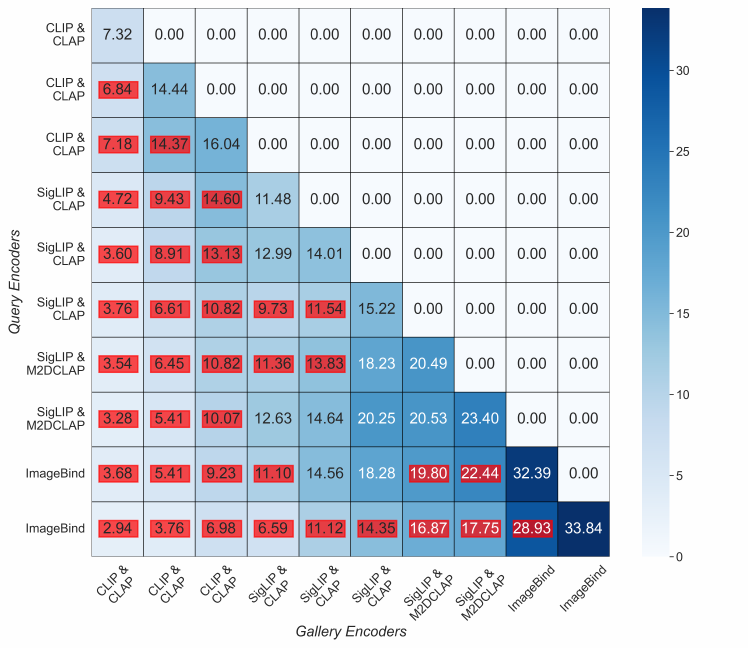}
  \caption{Image-to-Audio}
  \label{fig:pian-v2a-vgg}
\end{subfigure}
\caption{Result of \citet{pian2023audio} on VGGSound-CI}
\label{fig:pian-cmc-vgg}
\end{figure}

\begin{figure}[htb]
\begin{subfigure}{.5\textwidth}
  \centering
  \includegraphics[width=0.95\linewidth]{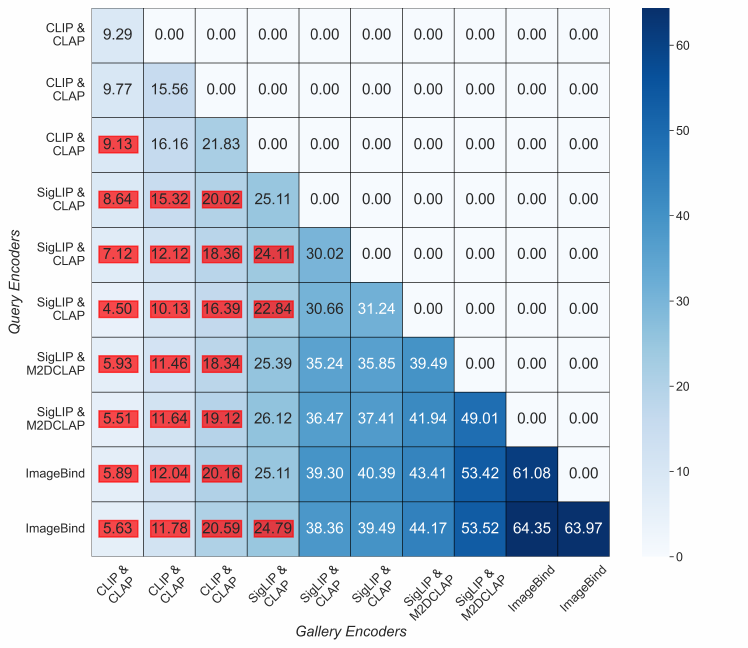}
  \caption{Audio-to-Image}
  \label{fig:ncterm-a2v-vgg}
\end{subfigure}%
\begin{subfigure}{.5\textwidth}
  \centering
  \includegraphics[width=0.95\linewidth]{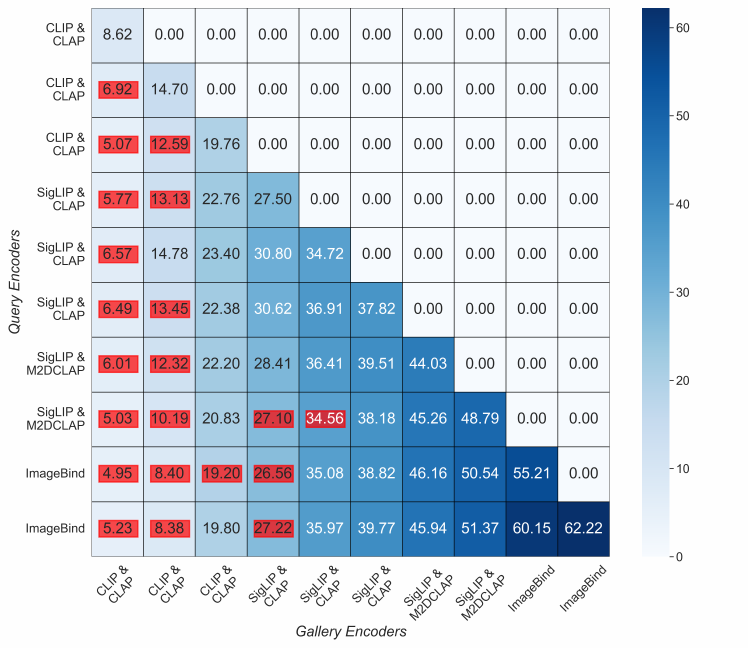}
  \caption{Image-to-Audio}
  \label{fig:ncterm-v2a-vgg}
\end{subfigure}
\caption{{Result of \citet{yang2023ncterminus} on VGGSound-CI}}
\label{fig:ncterm-cmc-vgg}
\end{figure}

\begin{figure}[htb]
\begin{subfigure}{.5\textwidth}
  \centering
  \includegraphics[width=0.95\linewidth]{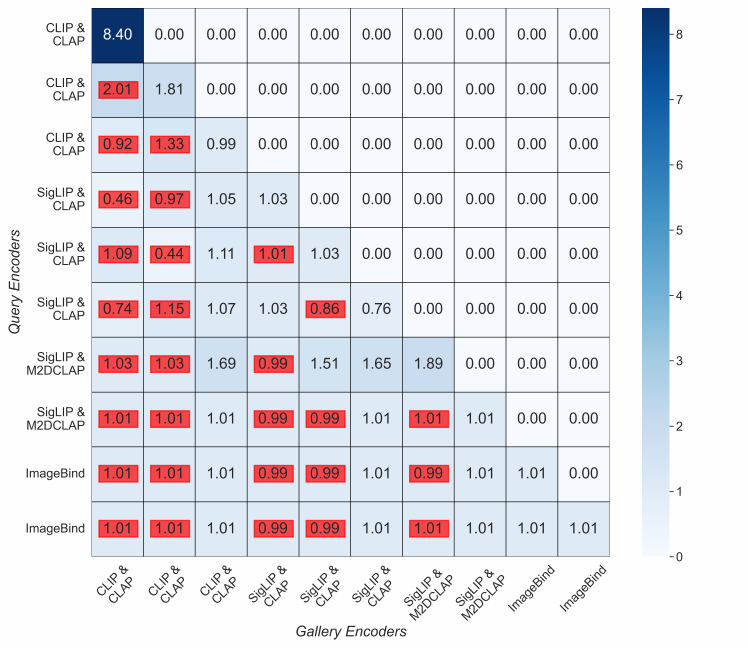}
  \caption{Audio-to-Image}
  \label{fig:mkp-a2v-vgg}
\end{subfigure}%
\begin{subfigure}{.5\textwidth}
  \centering
  \includegraphics[width=0.95\linewidth]{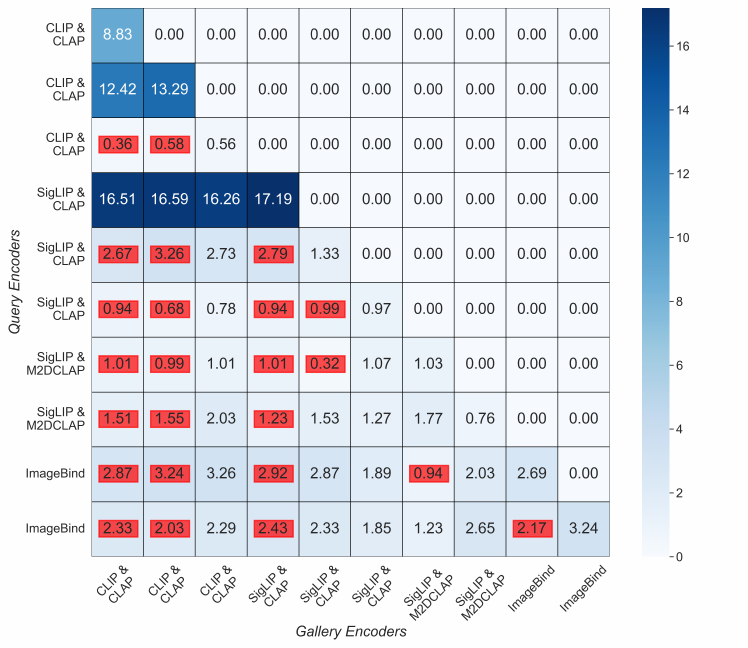}
  \caption{Image-to-Audio}
  \label{fig:mkp-v2a-vgg}
\end{subfigure}
\caption{Result of \citet{byun2026multi} on VGGSound-CI}
\label{fig:mkp-cmc-vgg}
\end{figure}

\begin{figure}[htb]
\begin{subfigure}{.5\textwidth}
  \centering
  \includegraphics[width=0.95\linewidth]{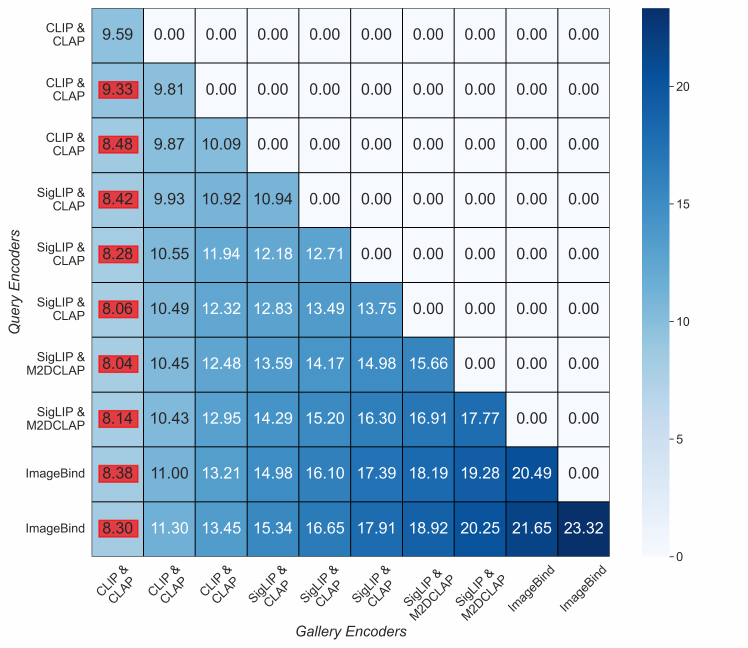}
  \caption{Audio-to-Image}
  \label{fig:iamcl2r-a2v-vgg}
\end{subfigure}%
\begin{subfigure}{.5\textwidth}
  \centering
  \includegraphics[width=0.95\linewidth]{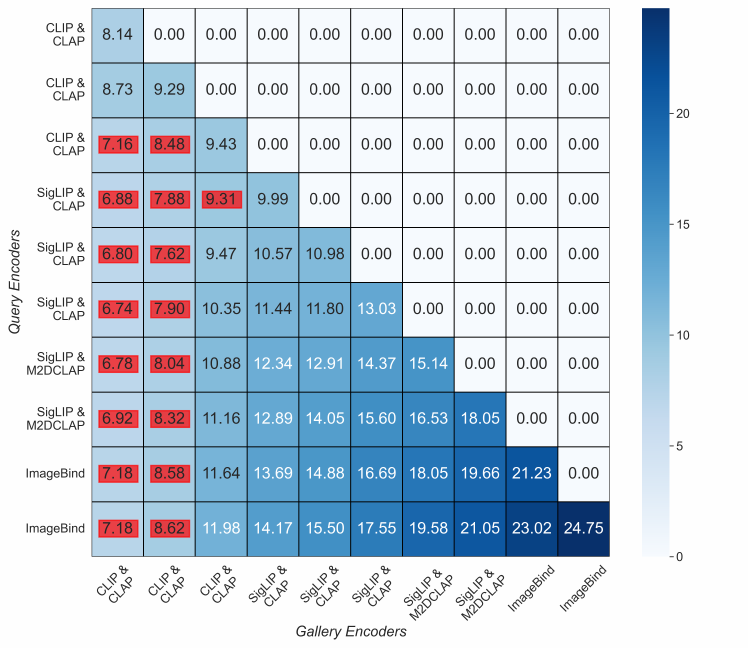}
  \caption{Image-to-Audio}
  \label{fig:iamcl2r-v2a-vgg}
\end{subfigure}
\caption{Result of \citet{biondi2024stationary,biondi2026stationary} on VGGSound-CI}
\label{fig:iamcl2r-cmc-vgg}
\end{figure}

\begin{figure}[htb]
\begin{subfigure}{.5\textwidth}
  \centering
  \includegraphics[width=0.95\linewidth]{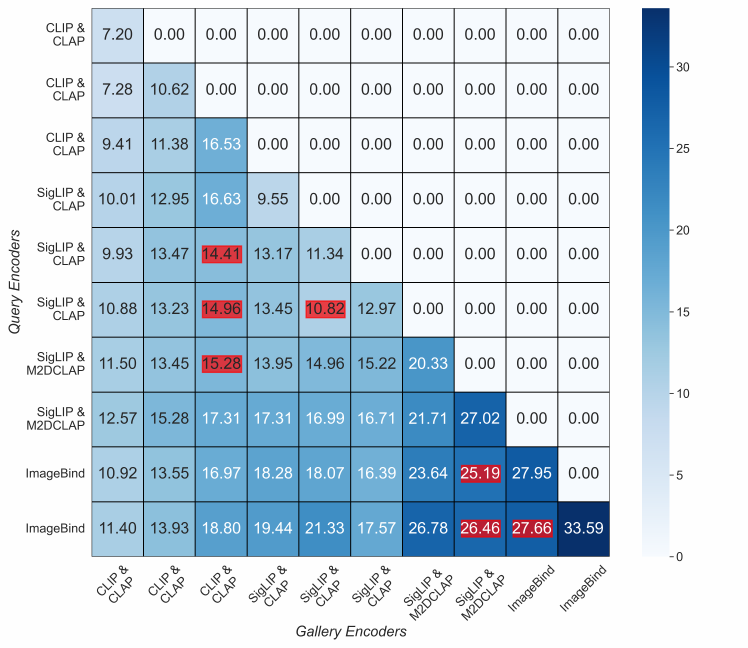}
  \caption{Audio-to-Image}
  \label{fig:npt-a2v-vgg}
\end{subfigure}%
\begin{subfigure}{.5\textwidth}
  \centering
  \includegraphics[width=0.95\linewidth]{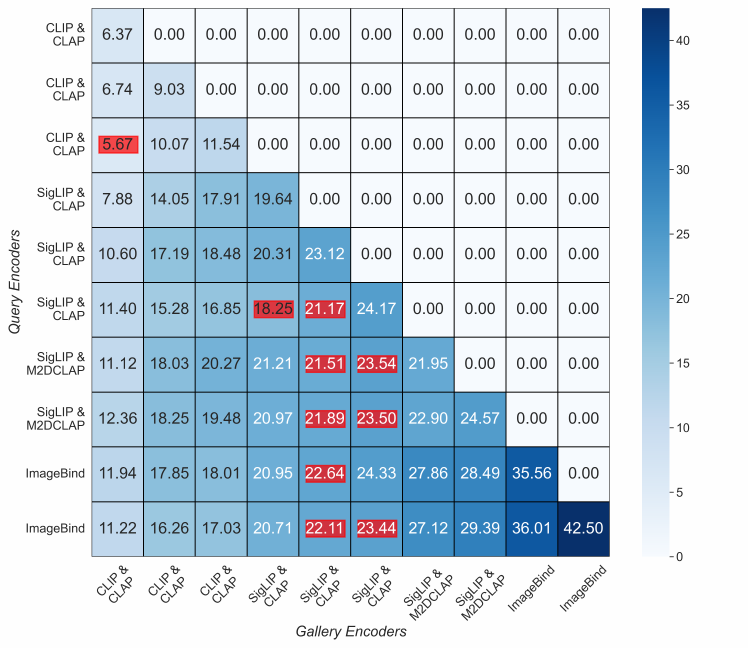}
  \caption{Image-to-Audio}
  \label{fig:npt-v2a-vgg}
\end{subfigure}
\caption{Result of \citet{zhu2023understanding} on VGGSound-CI}
\label{fig:npt-cmc-vgg}
\end{figure}

\begin{figure}[htb]
\begin{subfigure}{.5\textwidth}
  \centering
  \includegraphics[width=0.95\linewidth]{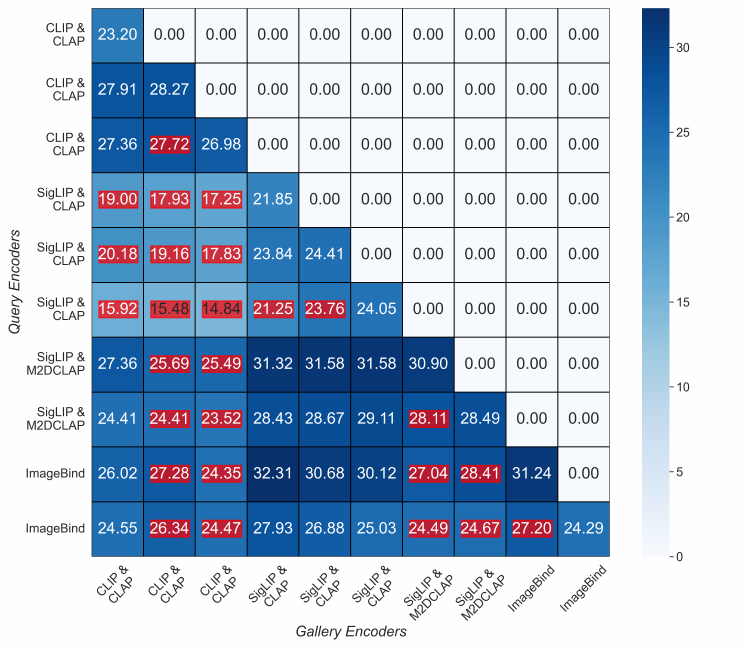}
  \caption{Audio-to-Image}
  \label{fig:omnivorous-a2v-vgg}
\end{subfigure}%
\begin{subfigure}{.5\textwidth}
  \centering
  \includegraphics[width=0.95\linewidth]{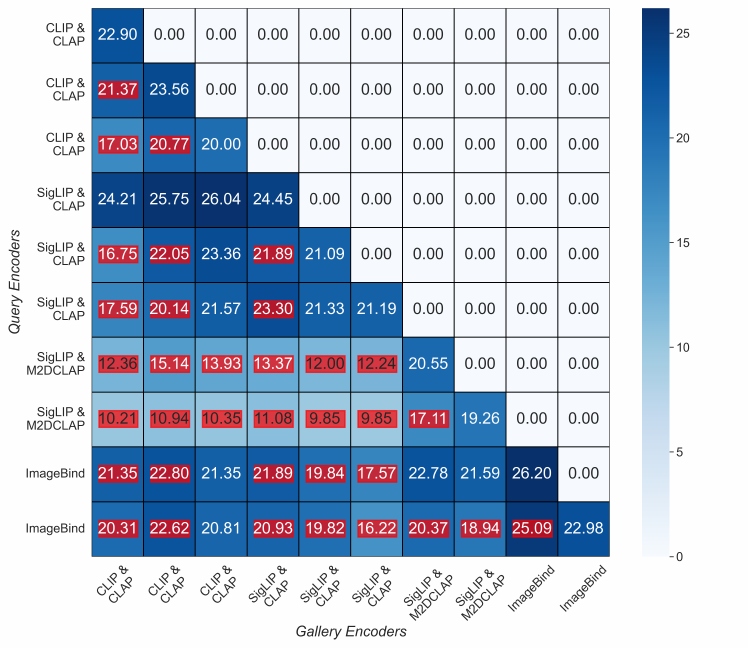}
  \caption{Image-to-Audio}
  \label{fig:omnivorous-v2a-vgg}
\end{subfigure}
\caption{Result of \citet{kabra2026mixed} on VGGSound-CI}
\label{fig:omnivorous-cmc-vgg}
\end{figure}

%% file: content/tables/upper-bound-non-cil-coco.tex
\begin{table}[htbp]
\centering
\caption{Upper bounds for non-CIL training on MSCOCO} 
\label{tab:non-cil-upperbounds-coco}
\begin{tabular}{lccc}
\toprule
Method & Retrieval & Zero-shot CMC@1 & Train CMC@1 \\
\midrule \midrule

\multirow{2}{*}{CLIP \& CLAP} 
& Text-to-Image & 3.93 & 10.50 \\
& Image-to-Text & 3.55 & 16.29 \\

\midrule
\multirow{2}{*}{ImageBind} 
& Text-to-Image & 89.88 & 91.24 \\
& Image-to-Text & 91.00 & 92.57 \\

\bottomrule
\end{tabular}
\end{table}

%% file: content/chapters/supp/cmc-matrix-coco.tex
\begin{figure}[htb]
\begin{subfigure}{.5\textwidth}
  \centering
  \includegraphics[width=0.95\linewidth]{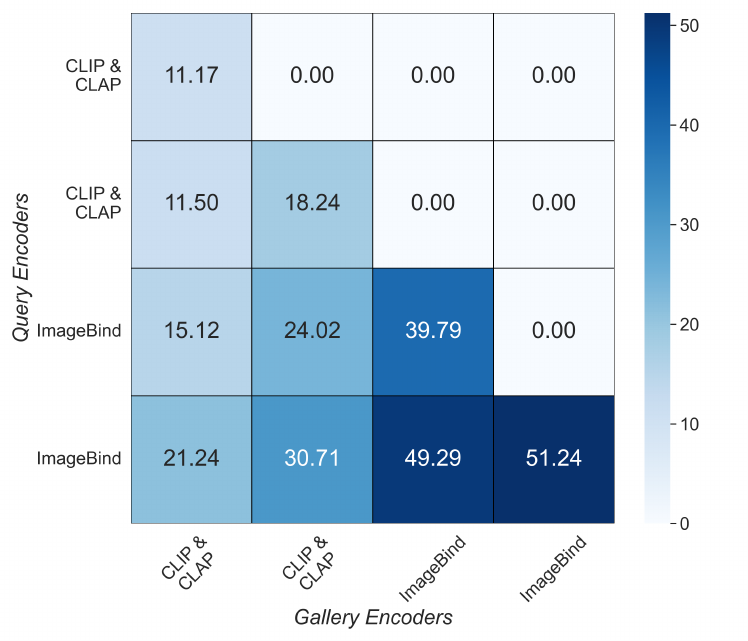}
  \caption{Text-to-Image}
  \label{fig:ours-t2v}
\end{subfigure}%
\begin{subfigure}{.5\textwidth}
  \centering
  \includegraphics[width=0.95\linewidth]{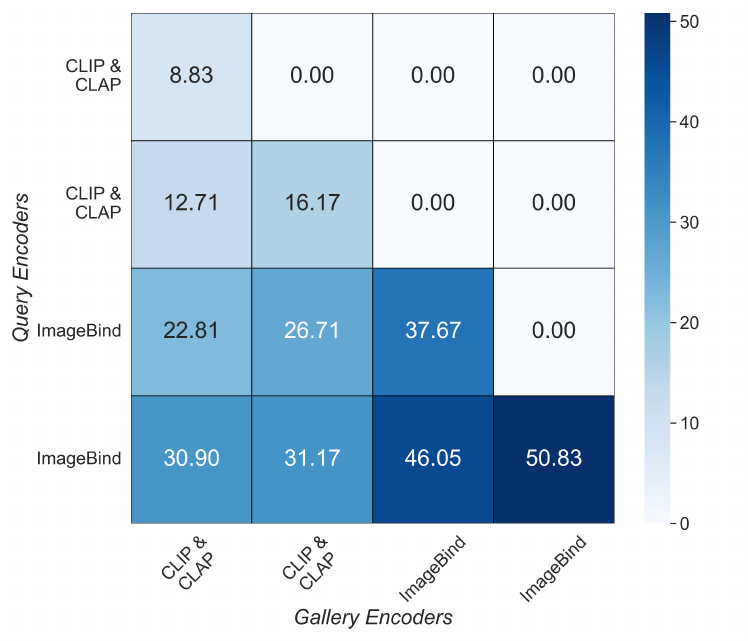}
  \caption{Image-to-Text}
  \label{fig:ours-v2t}
\end{subfigure}
\caption{Result of DCAE (ours) on MSCOCO-CI}
\label{fig:ours-cmc-coco}
\end{figure}

\begin{figure}[htb]
\begin{subfigure}{.5\textwidth}
  \centering
  \includegraphics[width=0.95\linewidth]{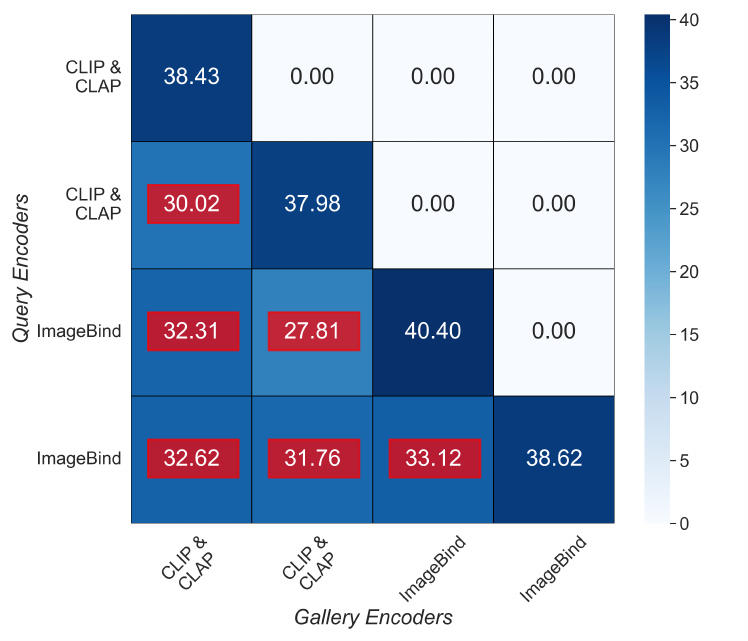}
  \caption{Text-to-Image}
  \label{fig:gupta-t2v}
\end{subfigure}%
\begin{subfigure}{.5\textwidth}
  \centering
  \includegraphics[width=0.95\linewidth]{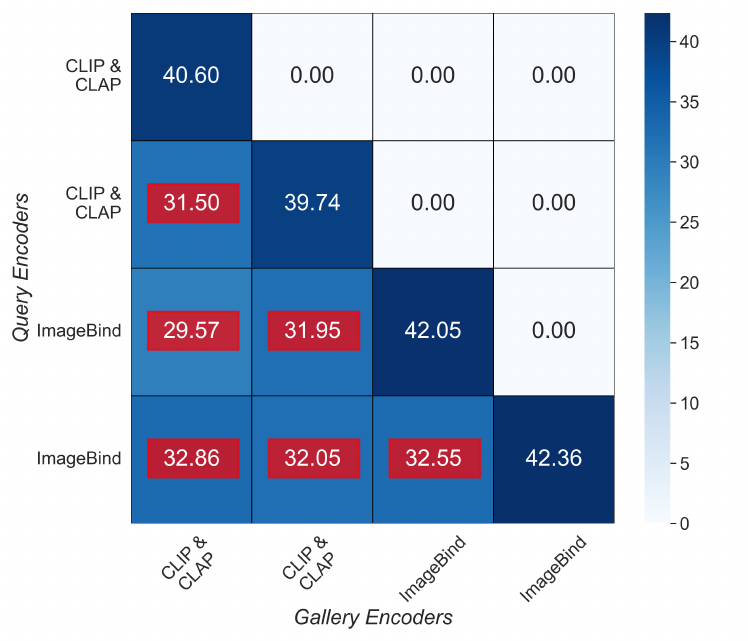}
  \caption{Image-to-Text}
  \label{fig:gupta-v2t}
\end{subfigure}
\caption{Result of \citet{sharut2026canonicalizing} on MSCOCO-CI}
\label{fig:gupta-cmc-coco}
\end{figure}

\begin{figure}[htb]
\begin{subfigure}{.5\textwidth}
  \centering
  \includegraphics[width=0.95\linewidth]{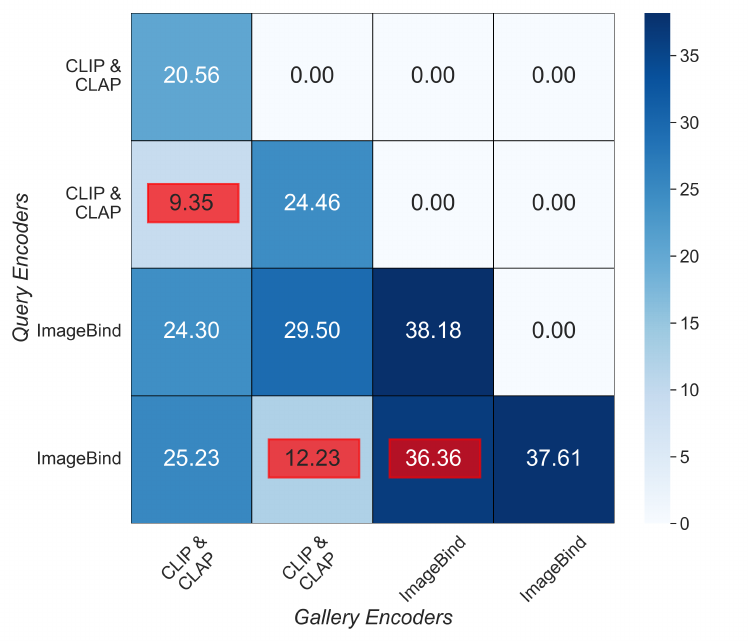}
  \caption{Text-to-Image}
  \label{fig:jang-t2v}
\end{subfigure}%
\begin{subfigure}{.5\textwidth}
  \centering
  \includegraphics[width=0.95\linewidth]{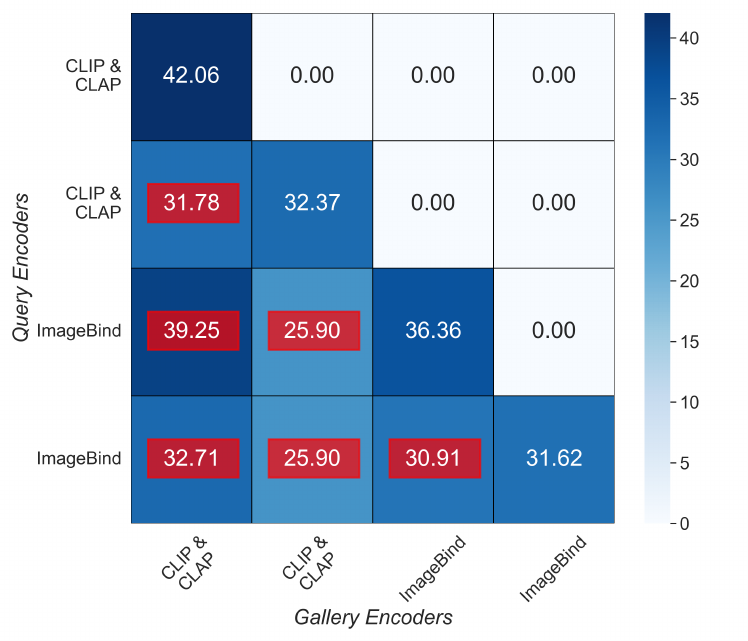}
  \caption{Image-to-Text}
  \label{fig:jang-v2t}
\end{subfigure}
\caption{Result of \citet{jang2025cross} on MSCOCO-CI}
\label{fig:jang-cmc-coco}
\end{figure}

\begin{figure}[htb]
\begin{subfigure}{.5\textwidth}
  \centering
  \includegraphics[width=0.95\linewidth]{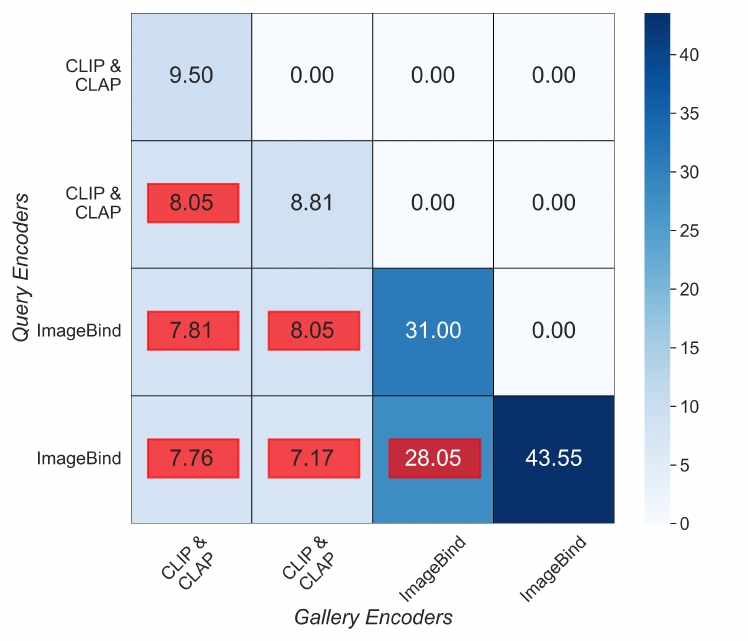}
  \caption{Text-to-Image}
  \label{fig:pian-t2v}
\end{subfigure}%
\begin{subfigure}{.5\textwidth}
  \centering
  \includegraphics[width=0.95\linewidth]{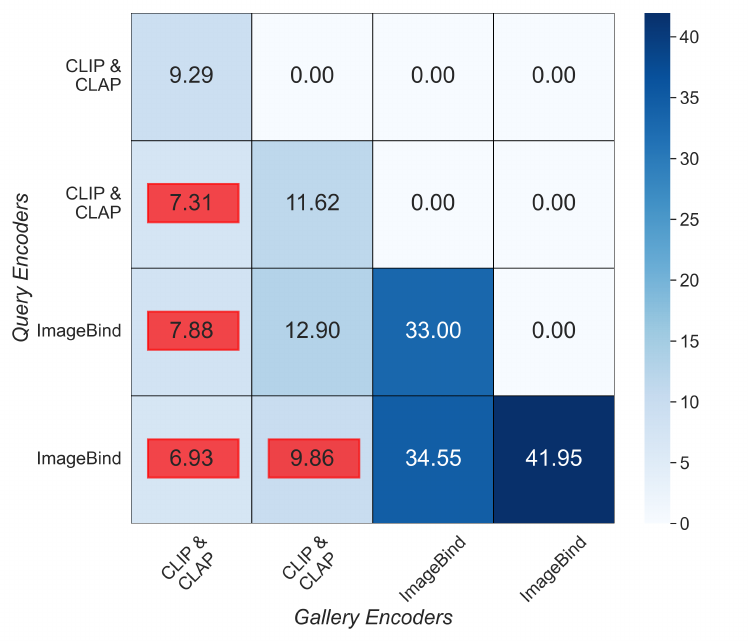}
  \caption{Image-to-Text}
  \label{fig:pian-v2t}
\end{subfigure}
\caption{Result of \citet{pian2023audio} on MSCOCO-CI}
\label{fig:pian-cmc-coco}
\end{figure}

\begin{figure}[htb]
\begin{subfigure}{.5\textwidth}
  \centering
  \includegraphics[width=0.95\linewidth]{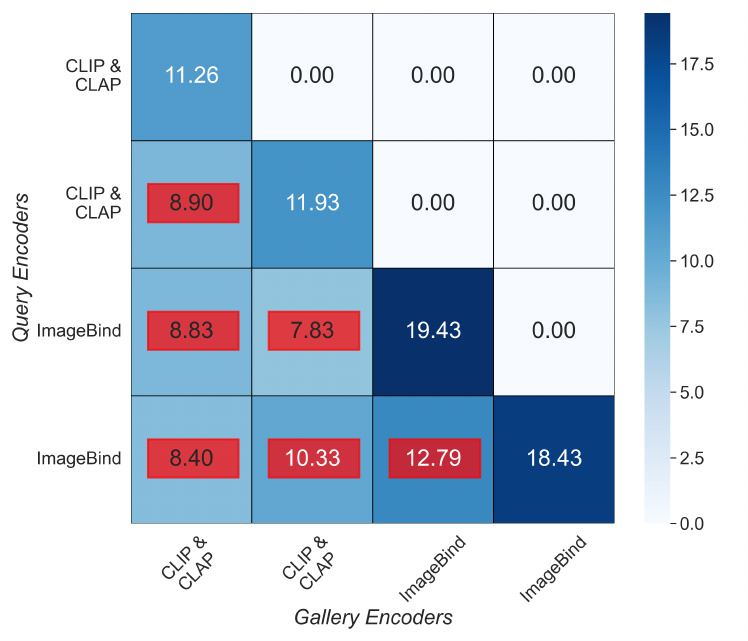}
  \caption{Text-to-Image}
  \label{fig:ncterm-t2v}
\end{subfigure}%
\begin{subfigure}{.5\textwidth}
  \centering
  \includegraphics[width=0.95\linewidth]{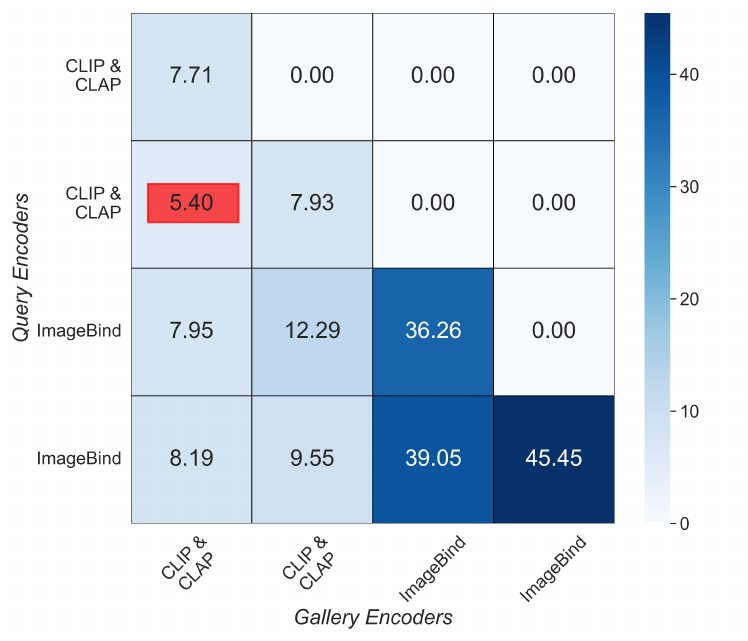}
  \caption{Image-to-Text}
  \label{fig:ncterm-v2t}
\end{subfigure}
\caption{Result of \citet{yang2023ncterminus} on MSCOCO-CI}
\label{fig:ncterm-cmc-coco}
\end{figure}

\begin{figure}[htb]
\begin{subfigure}{.5\textwidth}
  \centering
  \includegraphics[width=0.95\linewidth]{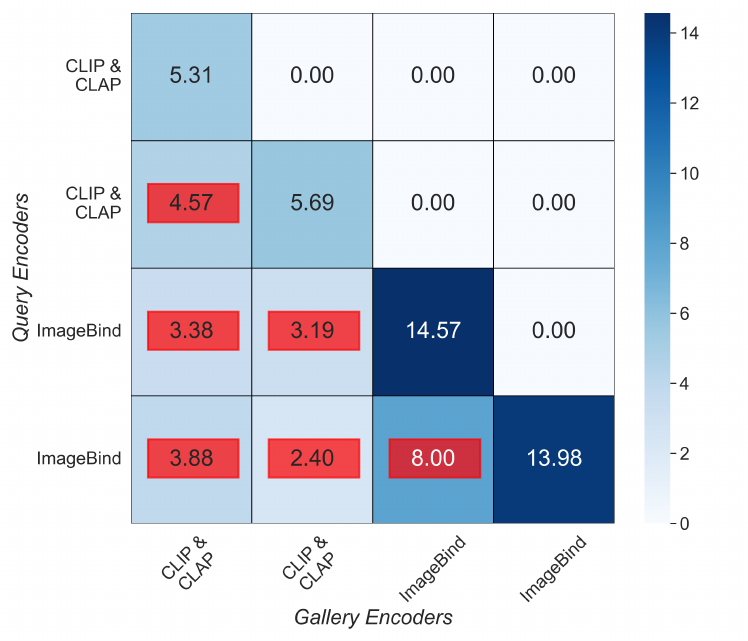}
  \caption{Text-to-Image}
  \label{fig:mkp-t2v}
\end{subfigure}%
\begin{subfigure}{.5\textwidth}
  \centering
  \includegraphics[width=0.95\linewidth]{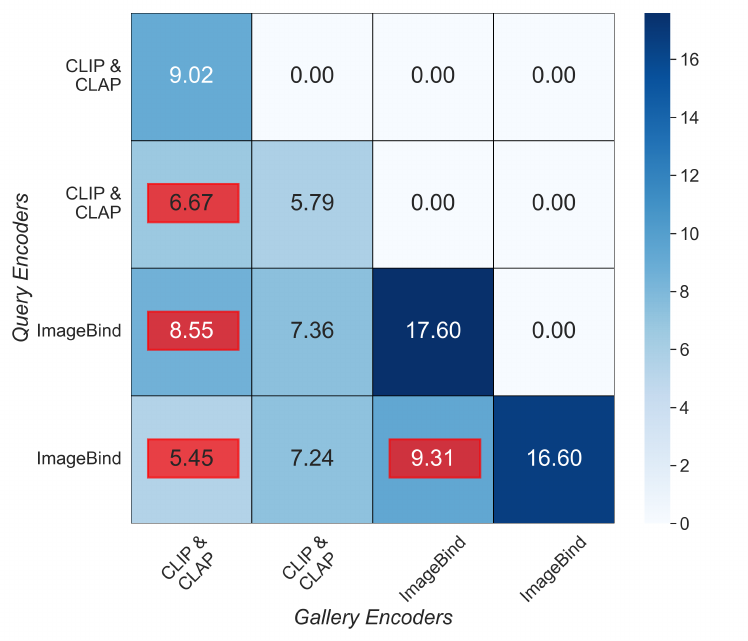}
  \caption{Image-to-Text}
  \label{fig:mkp-v2t}
\end{subfigure}
\caption{Result of \citet{byun2026multi} on MSCOCO-CI}
\label{fig:mkp-cmc-coco}
\end{figure}

\begin{figure}[htb]
\begin{subfigure}{.5\textwidth}
  \centering
  \includegraphics[width=0.95\linewidth]{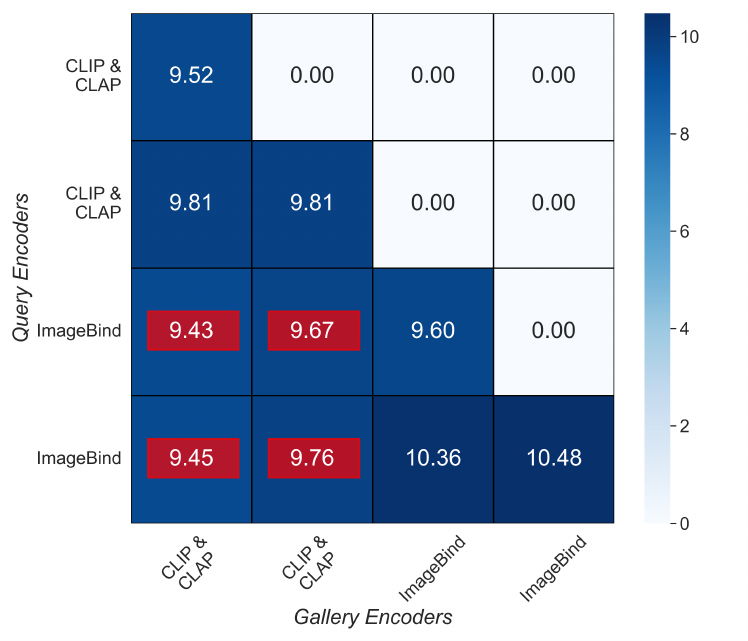}
  \caption{Text-to-Image}
  \label{fig:iamcl2r-t2v}
\end{subfigure}%
\begin{subfigure}{.5\textwidth}
  \centering
  \includegraphics[width=0.95\linewidth]{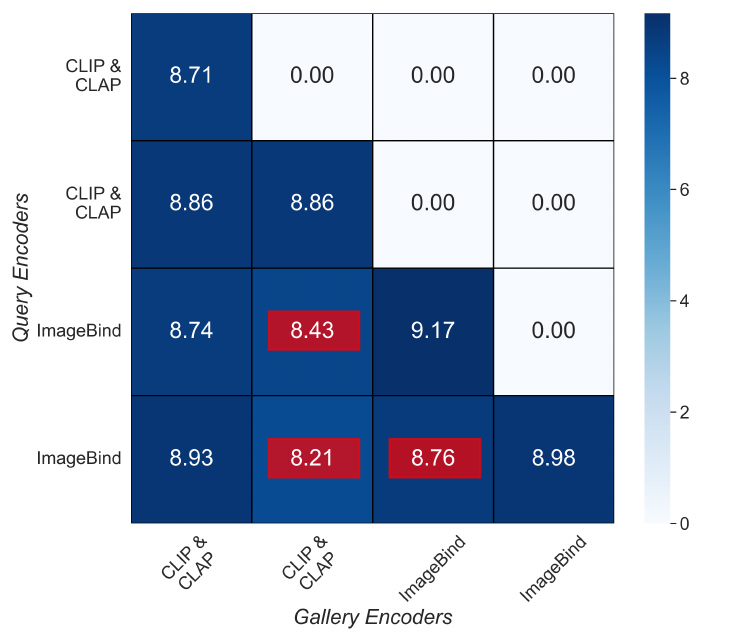}
  \caption{Image-to-Text}
  \label{fig:iamcl2r-v2t}
\end{subfigure}
\caption{Result of \citet{biondi2024stationary,biondi2026stationary} on MSCOCO-CI}
\label{fig:iamcl2r-cmc-coco}
\end{figure}

\begin{figure}[htb]
\begin{subfigure}{.5\textwidth}
  \centering
  \includegraphics[width=0.95\linewidth]{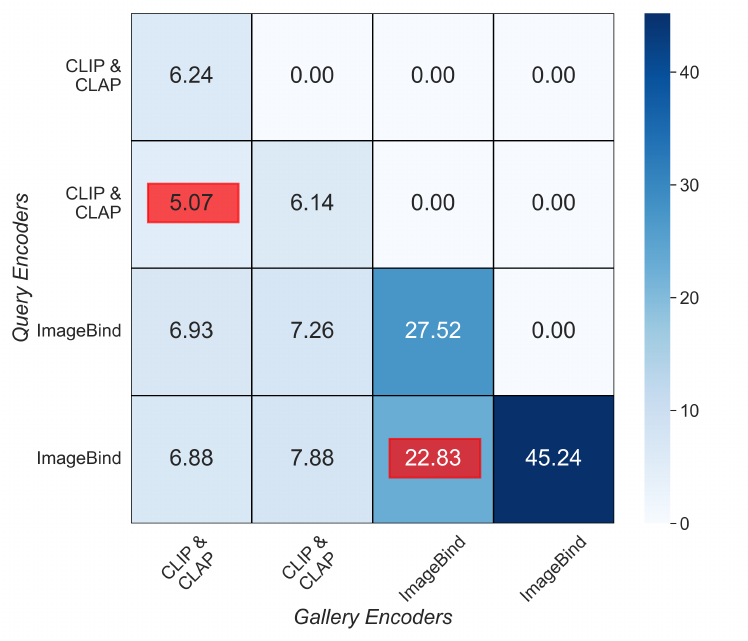}
  \caption{Text-to-Image}
  \label{fig:npt-t2v}
\end{subfigure}%
\begin{subfigure}{.5\textwidth}
  \centering
  \includegraphics[width=0.95\linewidth]{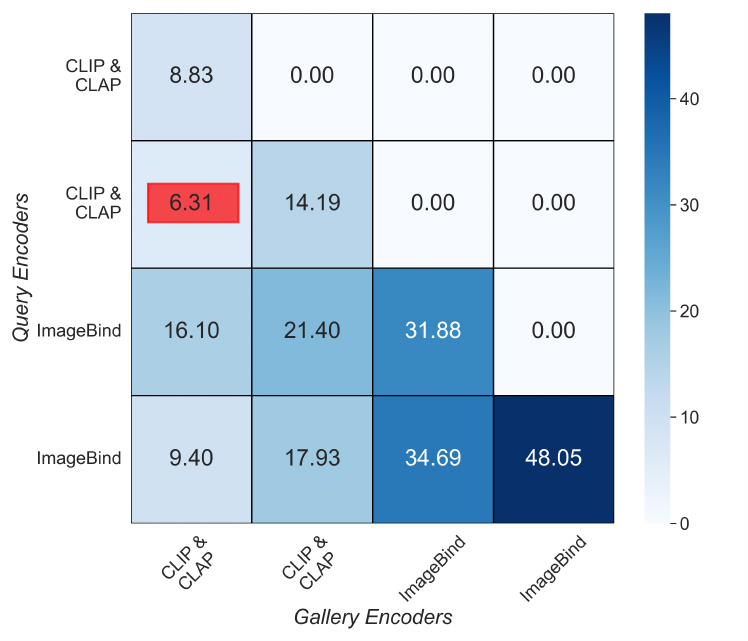}
  \caption{Image-to-Text}
  \label{fig:npt-v2t}
\end{subfigure}
\caption{Result of \citet{zhu2023understanding} on MSCOCO-CI}
\label{fig:npt-cmc-coco}
\end{figure}

\begin{figure}[htb]
\begin{subfigure}{.5\textwidth}
  \centering
  \includegraphics[width=0.95\linewidth]{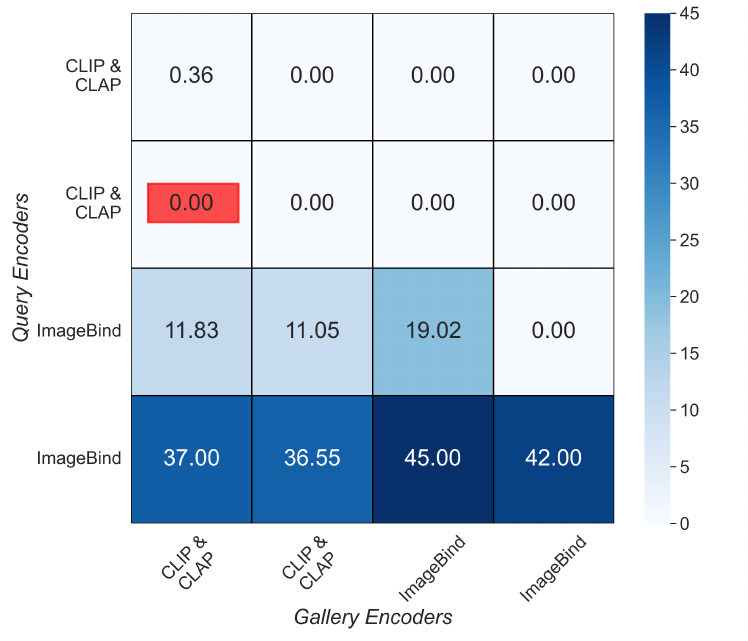}
  \caption{Text-to-Image}
  \label{fig:omnivorous-t2v}
\end{subfigure}%
\begin{subfigure}{.5\textwidth}
  \centering
  \includegraphics[width=0.95\linewidth]{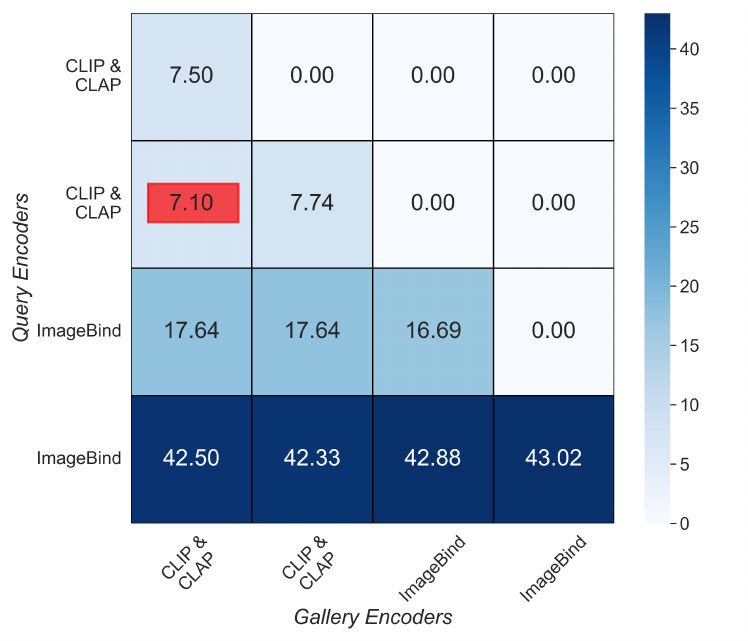}
  \caption{Image-to-Text}
  \label{fig:omnivorous-v2t}
\end{subfigure}
\caption{Result of \citet{kabra2026mixed} on MSCOCO-CI}
\label{fig:omnivorous-cmc-coco}
\end{figure}